\documentclass[letterpaper]{article} 
\usepackage{aaai2027}  
\usepackage[hyphens]{url}  
\usepackage{graphicx} 
\usepackage{natbib}  
\usepackage{caption} 
\usepackage{algorithm}
\usepackage{algorithmic}
\usepackage{svg}
\usepackage{amsmath}

\usepackage{subcaption}
\usepackage{amsthm}

\newtheorem{definition}{Definition}

\usepackage{multirow}
\usepackage{soul}
\usepackage{url}
\usepackage[utf8]{inputenc}
\usepackage[table]{xcolor}
\usepackage{amssymb}
\usepackage{amsmath}
\usepackage{amsthm}
\usepackage{booktabs}
\usepackage{makecell}

\usepackage{newfloat}
\usepackage{listings}
\DeclareCaptionStyle{ruled}{labelfont=normalfont,labelsep=colon,strut=off} 
\floatstyle{ruled}
\newfloat{listing}{tb}{lst}{}
\floatname{listing}{Listing}

\title{DROVER: \underline{D}iffusion-Based \underline{Ro}uting with \underline{Ver}bal Preferences}
\author{
    Jesse van Remmerden,
    Yaoxin Wu\corresponding,
    Yingqian Zhang,
    Zaharah Bukhsh
}
\affiliations{
  
    Eindhoven University of Technology, The Netherlands\\

    \{j.v.remmerden, y.wu2, yqzhang, z.bukhsh\}@tue.nl
}

\begin{document}

\maketitle

\begin{abstract}
Real-world vehicle routing problems (VRPs) carry context-dependent preferences, such as preferred visit orders or customers to group together. These preferences are difficult to encode in fixed parameters and handcrafted constraints used by existing solvers, including diffusion-based solvers that address only simple, pre-encoded VRP constraints. We formalize this setting as \textbf{Preference-Conditioned Combinatorial Optimization} (PCond-CO), where a per-instance natural-language preference restricts the structurally feasible solution set. We propose  \textbf{DROVER} (\underline{D}iffusion-Based \underline{Ro}uting with \underline{Ver}bal Preferences), a discrete-diffusion solver that uses \emph{combinatorial reference guidance} (CRG) to internalize preferences in the learned denoising dynamics, enabling end-to-end generation without checking preference satisfaction during construction. First, CRG trains the model's null-conditioned predictions on \emph{preference-free} instances, so guidance follows a preference's \emph{content} rather than its mere presence. Second, an encoder-decoder architecture amortizes joint graph--text attention over all denoising steps, reducing computational cost. Across ten TSP and nine CVRP condition types, DROVER achieves 98\%--100\% and 80\%--96\% success rates (producing preference-feasible solutions), largely outperforming current diffusion-based and LLM-based solvers, while having a similar runtime to diffusion-based approaches and running orders of magnitude ($70\times$--$5{,}000\times$) faster than LLM-based solvers. On four TSP condition types unseen in training, it still achieves an 87\%--90\% success rate, whereas every diffusion baseline scores 0\% and the best LLM baseline achieves 56\%--63\%. 
\end{abstract}
\begin{links}
    \link{Code}{https://github.com/jesserem/DROVER}
\end{links}
\section{Introduction}

The Traveling Salesman Problem (TSP) and the Capacitated Vehicle Routing Problem (CVRP) are canonical NP-hard problems, addressed by solvers ranging from the Lin--Kernighan heuristic (LKH)~\cite{helsgaunEffectiveImplementationLin2000} and Hybrid Genetic Search (HGS)~\citep{vidalHybridGeneticSearch2022} to neural combinatorial optimization (NCO) models, both autoregressive~\citep{koolAttentionLearnSolve2018, 
drakulicBQNCOBisimulationQuotienting2023,pmlr-v267-li25bi} and diffusion-based~\cite{sunDIFUSCOGraphbasedDiffusion2023a,liT2TDistributionLearning2023,liFastT2TOptimization2024,maCOExpanderAdaptiveSolution2025,liGenerationSearchOperator2025,chenMaskCOMaskedGeneration2025,wang2026nexco}. Most recent work pushes toward cross-variant generality: one model handles VRPs with capacity, time windows, and pickup-and-delivery constraints, without per-variant training~\citep{bertoRouteFinderFoundationModels2025,gohSHIELDMultitaskMultidistribution2025,zhouURSUnifiedNeural2025}.
 
Despite this progress, existing NCO models generally assume a predefined schema of attributes and constraints: the capacity, time-window and other constraints with their parameters must be encoded into the model before training. Real-world routing preferences often fall outside of this vocabulary. A dispatcher may want a group of customers kept on one route, one stop visited before another, or a delivery sequence in a certain order---requirements that are instance-specific and most naturally expressed in language rather than encoded as handcrafted constraints or parameters. Existing NCO models, while spanning different VRP variants, cannot accommodate these requirements, especially for diffusion-based solvers that can address only standard CO problems, such as TSP, CVRP or MIS.

We target exactly this gap: \textit{enabling a diffusion model to satisfy instance-level, natural-language preferences without constraint-specific model redesign}. A natural alternative is to delegate the problem to a large language model (LLM), either as an end-to-end CO solver~\cite{jiangLargeLanguageModels2025a} or as a code and heuristic generator~\citep{iklassovSelfGuidingExplorationCombinatorial2024,yeReEvoLargeLanguage2024,jiangDRoCElevatingLarge2025,hottungVRPAgentLLMDrivenDiscovery2026,DBLP:conf/iclr/ZhangCZZO26}. Yet end-to-end LLM solvers must reconstruct graph topology from long linearized token sequences and maintain global structural feasibility autoregressively, degrading rapidly with scale~\citep{caoGraphInsightUnlockingInsights2025}, whereas per-instance code/heuristic synthesis incurs heavy LLM and solver latency per instance and often mis-encodes relational routing preferences without a verifier. Instead, we ask: \textbf{can the language understanding of an LLM be combined with the geometric inductive bias of a diffusion-based model such that language \emph{steers} rather than directly performs combinatorial search?} This offers two benefits: (1) the same preference can be phrased in different ways, enabling the model to handle unseen preferences with similar semantics in a zero-shot manner; and (2) the search remains in the graph domain, retaining the inductive biases and scalability of diffusion models. 

\begin{figure*}[t]
    \centering
    \includegraphics[width=0.85\linewidth]{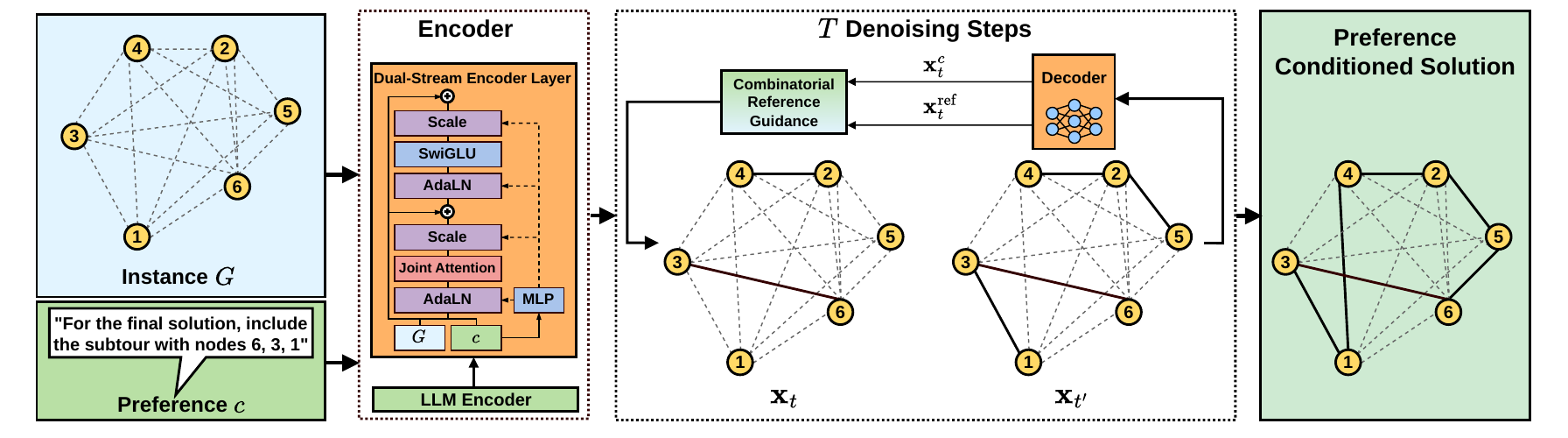}
    \caption{\textbf{DROVER overview.} Given a graph instance $G$ and a natural-language preference $c$ (embedded by a frozen LLM), the encoder processes $G$ twice, without and with $c$, yielding node embeddings $\mathbf{H}_\mathrm{ref}$ and $\mathbf{H}_c$. At each of the $T$ denoising steps, the decoder maps each embedding and the current partial solution $\mathbf{x}_t$ to $\mathbf{x}_t^\mathrm{ref}$ and $\mathbf{x}_t^c$, combined via \emph{Combinatorial Reference Guidance} (CRG).}
    \label{fig:overview_drover}
\end{figure*}

To this end, we propose \textbf{DROVER} (\underline{D}iffusion-Based \underline{Ro}uting with \underline{Ver}bal Preferences), a discrete-diffusion solver that enforces structural feasibility by projection while satisfying verbal preferences through guided denoising alone---avoiding hand-crafted preference-feasibility masks or verifiers, which require decidable predicates and preclude zero-shot generalization to unseen preferences. Rather than standard classifier-free guidance (CFG)~\citep{hoClassifierFreeDiffusionGuidance2021}, whose conditional dropout anchors sampling to a preference-averaged mixture, we introduce \emph{combinatorial reference guidance} (CRG): the unconditioned branch is trained directly on preference-free CO solutions, anchoring guidance to standard CO so denoising follows how a preference displaces the standard solution.

We make three contributions. (1) We formalize \emph{Preference-Conditioned Combinatorial Optimization} (PCond-CO), where a per-instance natural-language preference restricts a CO problem's solution set. (2) We introduce DROVER, a discrete-diffusion solver using \emph{combinatorial reference guidance} to anchor denoising at the standard CO distribution. (3) DROVER achieves 98--99\% (up to 100\% per condition) success rate on PCond-TSP, 80--96\% on PCond-CVRP, and 92--96\% on PCond-MIS, outperforming diffusion and LLM baselines on routing ($2.4\times$--$6.8\times$ faster at $N{=}1000$; $70\times$--$5{,}000\times$ faster than LLM solvers), matching or slightly trailing constraint-writing LLM baselines on MIS at $170\times$--$6{,}000\times$ lower runtime, and reaching 87--90\% zero-shot success rate on four unseen TSP conditions (vs.\ 0\% for diffusion and 56--63\% for the LLM baseline). Related work is in App.~\ref{app:related_work}.

 
\section{Preliminaries}
\paragraph{Preference-Conditioned Combinatorial Optimization.} 
We extend the standard CO formulation~\citep{sunDIFUSCOGraphbasedDiffusion2023a,liT2TDistributionLearning2023} to \textbf{Preference-Conditioned Combinatorial Optimization (PCond-CO)}. An instance is a graph $G=(V,E)$ and a solution a binary vector $\mathbf{x}\in\{0,1\}^m$: for node-selection problems, $m=|V|$ and $\mathbf{x}_i=1$ selects node $i$; for edge-selection problems, $m=|V|^2$ and $\mathbf{x}_{i,j}=1$ selects edge $(i,j)$. The \textbf{structurally feasible} set $\Omega(G)\subseteq\{0,1\}^m$ encodes the hard structural constraints of the base CO problem (Hamiltonian cycle in TSP, customer-covering capacity-feasible routes in CVRP, independent set in MIS); a solution $\mathbf{x}\in\Omega(G)$ is \emph{structurally feasible}. PCond-CO additionally supplies a natural-language \textbf{preference} $c\in\mathcal{C}$ that restricts $\Omega(G)$ further.

\begin{definition}[PCond-CO]\label{def:pcondco}
For an instance--preference pair $(G,c)$, let the nonempty \textbf{preference-feasible} set $\Omega_c(G)\subseteq\Omega(G)$ consist of all structurally feasible solutions $\mathbf{x}\in\Omega(G)$ satisfying $c$. The null preference $\varnothing$ imposes no additional restriction, so $\Omega_{\varnothing}(G)=\Omega(G)$. PCond-CO seeks
\begin{equation}\label{eq:objective_def}
    \min_{\mathbf{x}\in\Omega_c(G)} l(\mathbf{x},G),
\end{equation}
where $l(\cdot, G):\{0,1\}^{m} \rightarrow \mathbb{R}_{\geq0}$ is the objective to minimize. For $c=\varnothing$, Eq.~\ref{eq:objective_def} therefore recovers standard CO. The solver knows $l(\cdot,G)$ and the structural constraints $\Omega(G)$ and observes $(G,c)$, but has no membership oracle for $\Omega_c(G)$.
\end{definition}

Without a membership oracle for $\Omega_c(G)$---which would require hand-engineered decidable predicates and preclude zero-shot preferences---preference satisfaction must emerge from optimization rather than preference masks or verification. We instantiate PCond-CO on TSP, CVRP, and, beyond VRPs, the Maximum Independent Set (MIS).
\paragraph{Diffusion Solver for Combinatorial Optimization.}
Diffusion defines a forward \emph{noising} process $q(\mathbf{x}_{t}\mid\mathbf{x}_{s})$ for $s<t$, and a learned reverse \emph{denoising} step $p_\theta(\mathbf{x}_{s}\mid\mathbf{x}_{t})$. For binary CO problems this forward process is a symmetric flip of the decision variables~\citep{sunDIFUSCOGraphbasedDiffusion2023a,
liFastT2TOptimization2024,maCOExpanderAdaptiveSolution2025,liGenerationSearchOperator2025}. Masked diffusion instead corrupts towards an \emph{absorbing} state~\citep{sahooSimpleEffectiveMasked2024,nieScalingMaskedDiffusion2025}, 
 which recent diffusion solvers for CO represent by $\mathbf{x}_{t,i}=0$ rather than a dedicated \emph{mask} token~\citep{chenMaskCOMaskedGeneration2025,wang2026nexco}:
\begin{equation}\label{eq:noising_nex}
    q(\mathbf{x}_t \mid \mathbf{x}_0)=\textstyle\prod_{i=1}^{m}
    \mathrm{Bern}\big(x_{t,i};\,(1-t)\,x_{0,i}\big),\quad t\in[0,1],
\end{equation}
so each variable is independently retained with probability $1-t$ and set to $0$ otherwise. Corruption is one-directional---a $0$ is never flipped back to $1$---so $\mathbf{x}_t$ is a sub-solution of $\mathbf{x}_0$.
\paragraph{Classifier-Free Guidance (CFG).}
CFG~\citep{hoClassifierFreeDiffusionGuidance2021} strengthens the effect of conditioning in diffusion models without requiring an external classifier, and has become standard in conditional image and text generation. CFG modifies the sampling distribution by contrasting the model's prediction with and without the condition $c$: $p^{(w)}(x)\propto p^{w}(x\mid c)\,p^{1-w}(x)$, 
where $w$ is the guidance strength: $w=0$ recovers the unconditional distribution, $w=1$ the conditional one, and $w>1$ extrapolates beyond the conditional distribution, thereby pushing it further from the unconditional one and amplifying the influence of $c$. In practice $w\gg 1$ is common, and the unconditional model $p(x)$ is trained on the same examples as $p(x\mid c)$ by randomly dropping the condition $c$ during training. More recent work views CFG as balancing a \emph{target distribution} $p$ against a \emph{guiding distribution} $\tilde{p}$~\citep{DBLP:conf/nips/KarrasAKLAL24,rojasImprovingClassifierFreeGuidance2025}: $p^{(w)}(x)\propto p^{w}(x)\,\tilde{p}^{1-w}(x)$, which recovers standard CFG when the target is the conditional model and the guide is the unconditional one.

\section{Language-Guided Preference Diffusion}
\label{sec:method}
DROVER instantiates PCond-CO (Def.~\ref{def:pcondco}) as a conditional discrete-diffusion model $f_\theta(\mathbf{x}_t, G, c)$ over the masked forward process of Eq.~\ref{eq:noising_nex}, completing a partial sub-solution $\mathbf{x}_t$. At each step, DROVER enforces structural feasibility ($\Omega(G)$) via projection without checking $c$, so preference satisfaction arises purely from guided denoising. Below, we introduce \emph{combinatorial reference guidance} (CRG) to anchor $\tilde{p}$ at standard CO solutions, followed by a dual-stream encoder and light decoder (Fig.~\ref{fig:overview_drover}) that amortize graph--text conditioning across denoising steps.
 
\paragraph{Defective Conditional Dropout.}
Conditional dropout in CFG trains the unconditional distribution to match the marginal of the preference-conditioned target (i.e., solution) distribution, $\mathbb{E}_{c\sim p(c\mid G)} \left[p(\mathbf{x}_0\mid G,c)\right]$. In PCond-CO, every target in this mixture is optimized under some preference, so the marginal generally differs from the preference-free solution distribution $p_{\mathrm{ref}}(\mathbf{x}_0\mid G)$. The resulting anchor represents the average training preference rather than the standard CO task. Our CRG resolves this mismatch by training the unconditional distribution directly on preference-free solutions, thus anchoring guidance at the standard solution distribution.
\begin{figure}[t]
    \centering
    \includegraphics[width=0.825\linewidth]{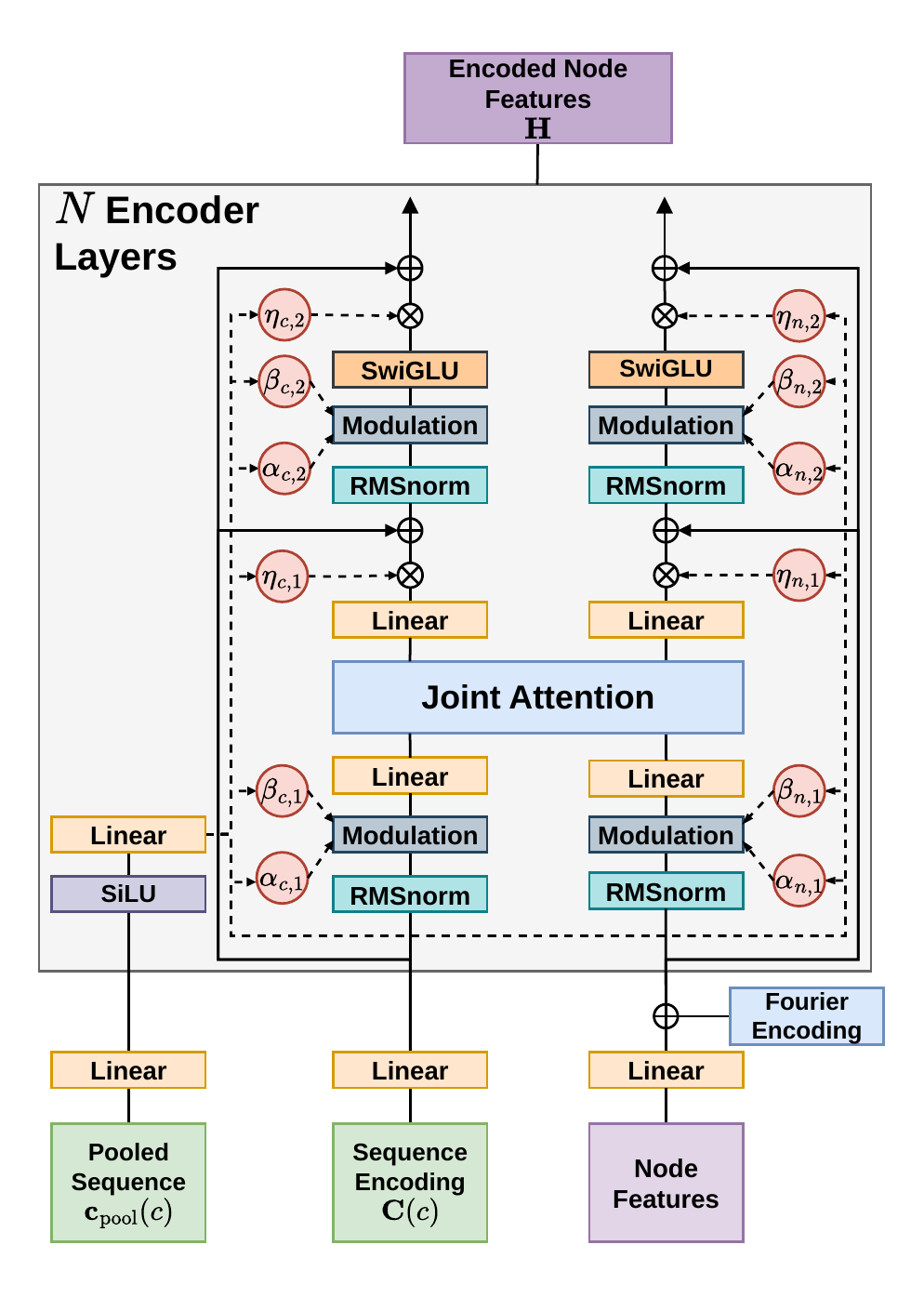}
    \caption{\textbf{Dual-Stream Encoder}: \emph{Dual-Stream Joint Attention} updates both the node and text representation through within- and cross-stream interaction. \emph{AdaLN-Zero} conditions each layer using learned scale and shift parameters, $\operatorname{Modulation}(x,\alpha,\beta)=(1+\alpha)x+\beta$, while $\eta$ controls the strength ($\otimes$) of each residual operation ($\oplus$).}
    \label{fig:encoder_design}
\end{figure}
\paragraph{Combinatorial Reference Guidance (CRG).}
Because $c=\varnothing$ recovers standard CO, the standard solution distribution is the natural anchor, the reference against which a preference is measured. 
CRG trains the guide there directly by drawing targets from two sources: preference-free instances $(G,\mathbf{x}_0^{\mathrm{ref}})\sim\mathcal{D}_{\mathrm{ref}}$ when $c=\varnothing$, and preference-conditioned examples $(G,c,\mathbf{x}_0^{c})\sim\mathcal{D}_{c}$ otherwise. Guidance then follows the \emph{content} of a preference, i.e., how $c$ displaces the standard solution, rather than the mere \emph{presence} of conditioning:
{\small\begin{equation}\label{eq:crg_eq}
    p^{(w)}_{\mathrm{CRG}}(\mathbf{x}_0\mid \mathbf{x}_t,G,c)\propto
    p_{c}^{w}(\mathbf{x}_0\mid \mathbf{x}_t,G,c)\,
    p_{\mathrm{ref}}^{1-w}(\mathbf{x}_0\mid \mathbf{x}_t,G).
\end{equation}}

Using a shared network, the conditional logits $\mathbf{z}_{c}=f_\theta(\mathbf{x}_t,G,c)$ and reference logits $\mathbf{z}_{\mathrm{ref}}=f_\theta(\mathbf{x}_t,G,\varnothing)$ are supervised against the preference-feasible target $\mathbf{x}_0^{c}\in\Omega_c(G)$ and the structurally feasible, preference-free target $\mathbf{x}_0^{\mathrm{ref}}\in\Omega(G)$, respectively. Eq.~\ref{eq:crg_eq} combines them as:
\begin{equation}\label{eq:cfg}
    \mathbf{z}_\mathrm{CRG}
    =
    \mathbf{z}_{\mathrm{ref}}
    +
    w\left(\mathbf{z}_{c}-\mathbf{z}_{\mathrm{ref}}\right),
    \quad
    \mathbf{p}_\mathrm{CRG}=\sigma\!\left(\mathbf{z}_{\mathrm{CRG}}\right),
\end{equation}
where $\sigma(\cdot)$ is a sigmoid function. Each denoising step $t\to s$ passes $\mathbf{p}_\mathrm{CRG}$ to the problem-specific projection~\citep{wang2026nexco,basson2026leveraging} to construct the partial solution $\mathbf{x}_s$, enforcing the structural feasibility constraints of $\Omega(G)$ (degree ${\le}2$ paths in TSP, capacity-feasible partial routes in CVRP, independent sets in MIS) so the final output lies in $\Omega(G)$ while leaving $c$ unchecked.

\paragraph{Training Objective.}
Learning the conditional and reference examples requires neither two models nor two losses. Each training example is drawn from $\mathcal{D}_{c}$ with probability $\eta$ and from $\mathcal{D}_{\mathrm{ref}}$ otherwise, with $c=\varnothing$ in the latter case. Following~\citet{wang2026nexco} we use a time-agnostic consistency loss, which enables few-step diffusion~\citep{liFastT2TOptimization2024}: $f_\theta$ receives no timestep and must recover $\mathbf{x}_0$ from any corruption level, which we supervise by drawing two timesteps $t<t'$ per instance and reconstructing from both, $\mathcal{L}(\theta)\;=\;\mathbb{E}_{t<t'}\!\Bigl[\textstyle\sum_{s\in\{t,t'\}} d\bigl(f_\theta(\mathbf{x}_s,G,c),\mathbf{x}_0\bigr)\Bigr],$ with $\mathbf{x}_{t},\mathbf{x}_{t'}\sim q(\cdot\mid\mathbf{x}_0)$ (Eq.~\ref{eq:noising_nex}), and $d$ represents the per-variable binary cross-entropy.

\paragraph{Dual-Stream Encoder-Decoder.}
CRG inference requires \emph{two} forward passes per denoising step, the conditional $f_\theta(\mathbf{x}_t,G,c)$ and the unconditional $f_\theta(\mathbf{x}_t,G,\varnothing)$, repeated over $T$ steps. Combined with the extra cost of attending to a language token sequence, a naive instantiation is prohibitively expensive. We therefore split the model into an encoder that is evaluated once, $\mathbf{H}=f_\theta^{\mathrm{enc}}(G,c)\in\mathbb{R}^{|V|\times D}$, and a light decoder that is evaluated every step with minimal overhead, $\hat{\mathbf{x}}_0=f_\theta^{\mathrm{dec}}(\mathbf{H},\mathbf{x}_t)$. The diffusion time $t$ is not explicitly passed on to the decoder; it is implicitly determined by $\mathbf{x}_t$.
 
The encoder utilizes both the instance $G$ and the preference $c$. The preference is first embedded by a \emph{frozen} pretrained language model $\tau_\phi(c)=(\mathbf{C}(c),\mathbf{c}_{\text{pool}}(c))$, with $\mathbf{C}(c)\in\mathbb{R}^{L_c\times D_\phi}$ and $\mathbf{c}_{\text{pool}}(c)\in\mathbb{R}^{D_\phi}$, where $L_c$ and $D_\phi$ denote the number of tokens and the LLM hidden dimension, respectively. Following~\citet{wangComprehensiveStudyDecoderOnly2025}, we layer-normalize the token representations at each transformer layer, average them across layers to obtain $\mathbf{C}(c)$, and use the resulting final-token representation as $\mathbf{c}_{\mathrm{pool}}(c)$.

To align node identifiers mentioned in $c$ with graph nodes, we use $\mathbf{h}_i=\operatorname{Linear}(V_i)+\varphi(j_i)$ where $\varphi$ is a Fourier encoding of node identifier $j_i$. Since $j_i$ is a node feature rather than its input position, this preserves permutation equivariance.

Attention is utilized by many neural routing solvers~\cite{kwonPOMOPolicyOptimization2020, luoBoostingNeuralCombinatorial2024,bertoRouteFinderFoundationModels2025,chenMaskCOMaskedGeneration2025}, yet it is typically applied only over graph nodes. We extend the standard node stream with a parallel text stream over $\mathbf{C}(c)$, as shown in Fig.~\ref{fig:encoder_design}. In each encoder layer these streams exist separately, except for the joint attention, defined as
\begin{multline}\label{eq:joint_attention}
    \operatorname{JointAttn}(Q_n,Q_c,K_n,K_c,V_n,V_c)\;=\;\\
    \operatorname{softmax}\!\left(\frac{[Q_n\,\|\,Q_c]\,[K_n\,\|\,K_c]^{\mathsf{T}}}{\sqrt{d_k}}\right)\,[V_n\,\|\,V_c],
\end{multline}
where $Q$, $K$, $V$ denote the query, key, and value projections of node ($n$) and text ($c$) streams, and $\|$ denotes concatenation. Joint attention updates both representations by allowing node and text tokens to attend within and across streams. By contrast, node-query/text-key-value cross-attention updates only the node representations using the text stream. Both streams are further modulated by AdaLN-Zero~\citep{peeblesScalableDiffusionModels2023}, which uses the pooled instruction representation $\mathbf{c}_{\mathrm{pool}}(c)$ to produce condition-dependent scale, shift, and residual-gating parameters. These parameters, $\alpha$, $\beta$, and $\eta$, are zero-initialized, so each block initially approximates an identity mapping and learns condition-dependent residual updates during training. We use SwiGLU~\citep{DBLP:journals/corr/abs-2002-05202} for the feedforward network.
The decoder retains the single-stream design of prior work~\citep{liGenerationSearchOperator2025,chenMaskCOMaskedGeneration2025}, taking the precomputed node embeddings $\mathbf{H}$ together with the current $\mathbf{x}_t$, which is injected as an additive attention bias. Other diffusion CO solvers instead predict directly on edge features with anisotropic GNNs~\cite{sunDIFUSCOGraphbasedDiffusion2023a,liT2TDistributionLearning2023,liFastT2TOptimization2024,wangEfficientDiffusionbasedNonAutoregressive2025,wang2026nexco}, whose complexity scales with the number of edges and therefore forces edge predictions to be restricted to $K$-NN neighborhoods at the largest instance sizes. Such sparsification is incompatible with our CRG setup: a preference $c$ may demand an edge between nodes that are not mutual nearest neighbors, and dropping it from the support would render $\Omega_c(G)$ unreachable by construction. For node problems, we can just use the output of the network. For edge-decision problems, we calculate the dot product between them $\mathbf{h}_i^{\mathsf{T}}\mathbf{h}_j \in \mathbb{R}^{|V|\times |V|}$. App.~\ref{app:decoder} includes a detailed description of the decoder.

\section{Experiments}
\begin{table*}[t]
\centering
\setlength{\tabcolsep}{1pt}
\caption{PCond-TSP results (\emph{Overall}: mean; SR: success rate $\uparrow$; Gap: penalized gap (\%) $\downarrow$). \textbf{Bold}: best diffusion; \underline{underlined}: best SR/Gap.}
{\small
\begin{tabular}{@{}c l ccc *{10}{cc}@{}}
\toprule
& \textbf{Method} & \multicolumn{3}{c}{\textbf{Overall}} & \multicolumn{2}{c}{\textbf{Enf.}} & \multicolumn{2}{c}{\textbf{Forb.}} & \multicolumn{2}{c}{\textbf{Sub.}} & \multicolumn{2}{c}{\textbf{N-Sub.}} & \multicolumn{2}{c}{\textbf{Clus.}} & \multicolumn{2}{c}{\textbf{N-Clus.}} & \multicolumn{2}{c}{\textbf{Multi}} & \multicolumn{2}{c}{\textbf{Or}} & \multicolumn{2}{c}{\textbf{Subset}} & \multicolumn{2}{c}{\textbf{Comp.}} \\
\cmidrule(lr){3-5} \cmidrule(lr){6-7} \cmidrule(lr){8-9} \cmidrule(lr){10-11} \cmidrule(lr){12-13} \cmidrule(lr){14-15} \cmidrule(lr){16-17} \cmidrule(lr){18-19} \cmidrule(lr){20-21} \cmidrule(lr){22-23} \cmidrule(lr){24-25}
& & SR & Gap & Time & SR & Gap & SR & Gap & SR & Gap & SR & Gap & SR & Gap & SR & Gap & SR & Gap & SR & Gap & SR & Gap & SR & Gap \\
\midrule
& ParseLLM & .64 & 36.7 & 59s & .39 & 60.7 & \underline{1} & \underline{0.00} & .28 & 71.9 & \underline{1} & \underline{0.00} & .79 & 22.6 & \underline{1} & 0.08 & .69 & 27.9 & .37 & 63.7 & .22 & 80.7 & .62 & 39.3 \\
& AFL & .62 & 47.6 & 660s & .70 & 42 & .85 & 23 & .36 & 70.5 & .87 & 21.5 & .65 & 43.6 & .77 & 35.2 & .53 & 52.9 & .73 & 33.8 & .20 & 89.7 & .58 & 63.7 \\
& LLMCO & .88 & 15.5 & 15s & .82 & 22.7 & .89 & 12.8 & .90 & 13.2 & .93 & 8.6 & .88 & 16.1 & .96 & 6.6 & .82 & 26.6 & .87 & 16.8 & .87 & 16.7 & .88 & 15.1 \\
& DIFUSCO ($T_s=50$) & .31 & 68.6 & 0.39s & .00 & 100 & .85 & 15.2 & .00 & 100 & \underline{\textbf{1}} & 0.83 & .01 & 99.2 & \underline{\textbf{1}} & -0.16 & .01 & 99.1 & .09 & 91.5 & .00 & 100 & .20 & 80.4 \\
& Fast-T2T ($T_s=5,T_g=5$) & .31 & 68.7 & 0.04s & .00 & 100 & .84 & 16.4 & .00 & 100 & \underline{\textbf{1}} & 0.07 & .01 & 99.2 & \underline{\textbf{1}} & -0.69 & .01 & 99.1 & .08 & 92.2 & .00 & 100 & .20 & 80.4 \\
& COExpander ($D_s=3,T_s=5$) & .31 & 68.7 & 0.12s & .00 & 100 & .84 & 16.4 & .00 & 100 & \underline{\textbf{1}} & \textbf{0.02} & .01 & 99.2 & \underline{\textbf{1}} & \underline{\textbf{-0.75}} & .01 & 99.1 & .08 & 92.2 & .00 & 100 & .20 & 80.4 \\
\rowcolor{gray!15} \cellcolor{white}& DROVER ($T_s=5$) & \underline{\textbf{.99}} & 1.5 & \textbf{0.03s} & \underline{\textbf{1}} & 1.2 & \textbf{.99} & 0.89 & \underline{\textbf{1}} & 0.17 & \underline{\textbf{1}} & 0.05 & \underline{\textbf{1}} & 0.47 & \underline{\textbf{1}} & 0.1 & \underline{\textbf{.96}} & 8.4 & .98 & 2.6 & \underline{\textbf{1}} & 0.15 & \underline{\textbf{.99}} & 1.2 \\
\rowcolor{gray!15} \cellcolor{white}\multirow{-8}{*}{\rotatebox[origin=c]{90}{$N{=}50$}} & DROVER ($T_s=25$) & \underline{\textbf{.99}} & \underline{\textbf{1.1}} & 0.12s & \underline{\textbf{1}} & \underline{\textbf{0.71}} & \textbf{.99} & \textbf{0.84} & \underline{\textbf{1}} & \underline{\textbf{0.05}} & \underline{\textbf{1}} & 0.03 & \underline{\textbf{1}} & \underline{\textbf{0.29}} & \underline{\textbf{1}} & 0.05 & \underline{\textbf{.96}} & \underline{\textbf{7.7}} & \underline{\textbf{1}} & \underline{\textbf{0.14}} & \underline{\textbf{1}} & \underline{\textbf{0.06}} & \underline{\textbf{.99}} & \underline{\textbf{1}} \\
\midrule
& ParseLLM & .61 & 39.1 & 60s & .44 & 55.7 & \underline{1} & \underline{0.00} & .29 & 71.1 & \underline{1} & \underline{0.02} & .71 & 30 & \underline{1} & 0.00 & .53 & 46.9 & .34 & 66.8 & .21 & 80.2 & .60 & 40.3 \\
& AFL & .59 & 61.4 & 702s & .61 & 76.5 & .79 & 36 & .38 & 73.8 & .85 & 36.9 & .66 & 47.9 & .77 & 44.7 & .48 & 72.9 & .70 & 53.6 & .21 & 86 & .50 & 85.4 \\
& LLMCO & .73 & 30.6 & 29s & .62 & 42.1 & .86 & 17.4 & .70 & 32.1 & .87 & 16.3 & .67 & 36.4 & .88 & 15.1 & .59 & 46.8 & .70 & 34.1 & .73 & 30.4 & .68 & 35.2 \\
& DIFUSCO ($T_s=50$) & .32 & 68 & 0.40s & .01 & 99.2 & .96 & 5.2 & .01 & 99.2 & \underline{\textbf{1}} & 1.5 & .00 & 100 & \underline{\textbf{1}} & 1.1 & .01 & 99.2 & .04 & 96.2 & .00 & 100 & .22 & 78.5 \\
& Fast-T2T ($T_s=5,T_g=5$) & .32 & 67.7 & \textbf{0.04s} & .01 & 99.2 & .96 & 4.3 & .01 & 99.2 & \underline{\textbf{1}} & 0.35 & .00 & 100 & \underline{\textbf{1}} & 0.14 & .01 & 99.2 & .04 & 96.1 & .00 & 100 & .22 & 78.2 \\
& COExpander ($D_s=3,T_s=5$) & .32 & 67.6 & 0.12s & .01 & 99.2 & .96 & 4 & .01 & 99.2 & \underline{\textbf{1}} & \textbf{0.04} & .00 & 100 & \underline{\textbf{1}} & \underline{\textbf{-0.17}} & .01 & 99.2 & .04 & 96.1 & .00 & 100 & .22 & 78.1 \\
\rowcolor{gray!15} \cellcolor{white}& DROVER ($T_s=5$) & \underline{\textbf{.99}} & 1.9 & 0.05s & \underline{\textbf{.99}} & 2.8 & \underline{\textbf{1}} & 0.37 & \underline{\textbf{1}} & 0.78 & \underline{\textbf{1}} & 0.39 & \underline{\textbf{1}} & \underline{\textbf{0.79}} & \underline{\textbf{1}} & 0.25 & \underline{\textbf{.97}} & 9.3 & .99 & 1.9 & \underline{\textbf{1}} & 0.71 & .99 & 1.9 \\
\rowcolor{gray!15} \cellcolor{white}\multirow{-8}{*}{\rotatebox[origin=c]{90}{$N{=}100$}} & DROVER ($T_s=25$) & \underline{\textbf{.99}} & \underline{\textbf{1.4}} & 0.17s & \underline{\textbf{.99}} & \underline{\textbf{1.8}} & \underline{\textbf{1}} & \textbf{0.19} & \underline{\textbf{1}} & \underline{\textbf{0.2}} & \underline{\textbf{1}} & 0.12 & .99 & 1.3 & \underline{\textbf{1}} & 0.11 & .96 & \underline{\textbf{9.1}} & \underline{\textbf{1}} & \underline{\textbf{0.33}} & \underline{\textbf{1}} & \underline{\textbf{0.21}} & \underline{\textbf{1}} & \underline{\textbf{0.54}} \\
\midrule
& ParseLLM & .64 & 36.4 & 65s & .47 & 52.7 & \underline{1} & \underline{-0.14} & .31 & 68.8 & .98 & \underline{1.5} & .78 & 23 & \underline{1} & \underline{-0.12} & .58 & 42.9 & .30 & 69.6 & .33 & 67.9 & .63 & 38.3 \\
& AFL & .55 & 77.4 & 972s & .60 & 92.2 & .79 & 48.7 & .29 & 102 & .58 & 60.2 & .56 & 83.9 & .63 & 67.7 & .44 & 78.5 & .59 & 71.4 & .58 & 72.7 & .41 & 96 \\
& DIFUSCO ($T_s=50$) & .32 & 71.8 & 1.37s & .00 & 100 & \textbf{.98} & 12.3 & .00 & 100 & \underline{\textbf{1}} & 11.4 & .00 & 100 & \underline{\textbf{1}} & 12 & .00 & 100 & .02 & 97.8 & .00 & 100 & .17 & 84.2 \\
& Fast-T2T ($T_s=5,T_g=5$) & .32 & 70.4 & 0.19s & .00 & 100 & \textbf{.98} & 7.8 & .00 & 100 & \underline{\textbf{1}} & 7.4 & .00 & 100 & \underline{\textbf{1}} & 6.9 & .00 & 100 & .02 & 97.8 & .00 & 100 & .17 & 84 \\
& COExpander ($D_s=3,T_s=5$) & .32 & 69.5 & 0.43s & .00 & 100 & \textbf{.98} & 5.2 & .00 & 100 & \underline{\textbf{1}} & 4.1 & .00 & 100 & \underline{\textbf{1}} & 4 & .00 & 100 & .02 & 97.7 & .00 & 100 & .17 & 83.5 \\
\rowcolor{gray!15} \cellcolor{white}& DROVER ($T_s=5$) & \underline{\textbf{.98}} & 7.4 & \textbf{0.08s} & .99 & 6.6 & \textbf{.98} & 7.7 & \underline{\textbf{1}} & 5.3 & \underline{\textbf{1}} & 4.9 & \underline{\textbf{.95}} & 10.7 & \underline{\textbf{1}} & 5.7 & \underline{\textbf{.96}} & 11.9 & \underline{\textbf{.97}} & 8.9 & .98 & 6.3 & \underline{\textbf{.99}} & 6.2 \\
\rowcolor{gray!15} \cellcolor{white}\multirow{-7}{*}{\rotatebox[origin=c]{90}{$N{=}500$}} & DROVER ($T_s=25$) & \underline{\textbf{.98}} & \underline{\textbf{5}} & 0.22s & \underline{\textbf{1}} & \underline{\textbf{4.3}} & \textbf{.98} & \textbf{3.9} & .99 & \underline{\textbf{4.4}} & \underline{\textbf{1}} & \textbf{2.3} & \underline{\textbf{.95}} & \underline{\textbf{9.4}} & \underline{\textbf{1}} & \textbf{2.3} & \underline{\textbf{.96}} & \underline{\textbf{10.1}} & \underline{\textbf{.97}} & \underline{\textbf{6}} & \underline{\textbf{.99}} & \underline{\textbf{3.3}} & \underline{\textbf{.99}} & \underline{\textbf{4}} \\
\midrule
& ParseLLM & .61 & 41 & 70s & .48 & 51.4 & \underline{1} & \underline{-0.35} & .26 & 74.2 & .98 & 17.9 & .73 & 27.2 & \underline{1} & \underline{-0.32} & .51 & 49.6 & .28 & 72 & .26 & 74.4 & .56 & 44 \\
& AFL & .47 & 105 & 1194s & .55 & 71.1 & .75 & 61.6 & .33 & 190 & .31 & 110 & .51 & 122 & .63 & 113 & .34 & 135 & .59 & 48.5 & .43 & 105 & .30 & 94.6 \\
& DIFUSCO ($T_s=50$) & .32 & 71.9 & 4.08s & .00 & 100 & \underline{\textbf{1}} & 11.8 & .00 & 100 & \underline{\textbf{1}} & 11.9 & .00 & 100 & \underline{\textbf{1}} & 12.2 & .00 & 100 & .02 & 98.6 & .00 & 100 & .18 & 84.3 \\
& Fast-T2T ($T_s=5,T_g=5$) & .32 & 70.2 & 0.61s & .00 & 100 & \underline{\textbf{1}} & 6.9 & .00 & 100 & \underline{\textbf{1}} & 6.8 & .00 & 100 & \underline{\textbf{1}} & 6.5 & .00 & 100 & .02 & 98.5 & .00 & 100 & .18 & 83.2 \\
& COExpander ($D_s=3,T_s=5$) & .32 & 70.5 & 0.84s & .00 & 100 & \underline{\textbf{1}} & 7.5 & .00 & 100 & \underline{\textbf{1}} & 7.6 & .00 & 100 & \underline{\textbf{1}} & 7.6 & .00 & 100 & .02 & 98.6 & .00 & 100 & .18 & 83.4 \\
\rowcolor{gray!15} \cellcolor{white}& DROVER ($T_s=5$) & .98 & 9.9 & \textbf{0.09s} & \underline{\textbf{1}} & 8.4 & \underline{\textbf{1}} & 8.1 & \underline{\textbf{1}} & 7.9 & \underline{\textbf{1}} & 8.2 & \underline{\textbf{.97}} & 10.9 & \underline{\textbf{1}} & 8.3 & .93 & 15.8 & .99 & 9.4 & .94 & 13.4 & \underline{\textbf{1}} & 8.3 \\
\rowcolor{gray!15} \cellcolor{white}\multirow{-7}{*}{\rotatebox[origin=c]{90}{$N{=}1000$}} & DROVER ($T_s=25$) & \underline{\textbf{.99}} & \underline{\textbf{6.1}} & 0.25s & \underline{\textbf{1}} & \underline{\textbf{5.5}} & \underline{\textbf{1}} & \textbf{4} & \underline{\textbf{1}} & \underline{\textbf{4.6}} & \underline{\textbf{1}} & \underline{\textbf{4.5}} & .96 & \underline{\textbf{8.5}} & \underline{\textbf{1}} & \textbf{4.6} & \underline{\textbf{.96}} & \underline{\textbf{9.7}} & \underline{\textbf{1}} & \underline{\textbf{4.8}} & \underline{\textbf{.95}} & \underline{\textbf{9.7}} & \underline{\textbf{1}} & \underline{\textbf{4.9}} \\
\bottomrule
\end{tabular}
}

\label{tab:tsp-conditional}
\end{table*}

\begin{table*}[t]
\centering
\caption{Zero-shot PCond-TSP results (\emph{Overall}: mean; SR$\uparrow$, Gap (\%)$\downarrow$). \textbf{Bold}: best diffusion; \underline{underlined}: best SR/Gap.}
{\small
\setlength{\tabcolsep}{4pt}
\begin{tabular}{@{}c l ccc *{4}{cc}@{}}
\toprule
& \textbf{Method} & \multicolumn{3}{c}{\textbf{Overall}} & \multicolumn{2}{c}{\textbf{Edge-2CNF}} & \multicolumn{2}{c}{\textbf{K-of-M}} & \multicolumn{2}{c}{\textbf{Bundles}} & \multicolumn{2}{c}{\textbf{Disj.\ Subtour}} \\
\cmidrule(lr){3-5} \cmidrule(lr){6-7} \cmidrule(lr){8-9} \cmidrule(lr){10-11} \cmidrule(lr){12-13}
& & SR & Gap & Time & SR & Gap & SR & Gap & SR & Gap & SR & Gap \\
\midrule
& ParseLLM & .26 & 73.9 & 58s & .23 & 77.4 & .27 & 73.3 & .29 & 70.9 & .27 & 74 \\
& AFL & .63 & 54.5 & 750s & .49 & 69.9 & .75 & 42.7 & .54 & 59.9 & .72 & 45.3 \\
& LLMCO & .18 & 83.8 & 12s & .03 & 97.1 & .38 & 66.5 & .13 & 88 & .20 & 83.6 \\
& DIFUSCO ($T_s=50$) & .00 & 100 & 0.4s & .00 & 100 & .00 & 100 & .00 & 100 & .00 & 100 \\
& Fast-T2T ($T_s=5,T_g=5$) & .00 & 100 & 0.05s & .00 & 100 & .00 & 100 & .00 & 100 & .00 & 100 \\
& COExpander ($D_s=3,T_s=5$) & .00 & 100 & \textbf{0.03s} & .00 & 100 & .00 & 100 & .00 & 100 & .00 & 100 \\
\rowcolor{gray!15} \cellcolor{white}& DROVER ($T_s=5$) & .87 & 26 & 0.04s & \underline{\textbf{.79}} & 36.6 & \underline{\textbf{.96}} & 16.3 & .79 & 35.4 & .93 & 15.5 \\
\rowcolor{gray!15} \cellcolor{white}\multirow{-8}{*}{\rotatebox[origin=c]{90}{$N{=}50$}} & DROVER ($T_s=25$) & \underline{\textbf{.89}} & \underline{\textbf{23.8}} & 0.17s & \underline{\textbf{.79}} & \underline{\textbf{35.9}} & \underline{\textbf{.96}} & \underline{\textbf{15.2}} & \underline{\textbf{.81}} & \underline{\textbf{33.8}} & \underline{\textbf{.98}} & \underline{\textbf{10.3}} \\
\midrule
& ParseLLM & .21 & 79.7 & 59s & .17 & 83 & .24 & 75.8 & .16 & 84.4 & .25 & 75.6 \\
& AFL & .56 & 63.9 & 786s & .52 & 77.1 & .60 & 63.2 & .46 & 69.1 & .66 & 46.3 \\
& LLMCO & .10 & 90.9 & 19s & .02 & 97.7 & .20 & 81.9 & .07 & 93.7 & .11 & 90.4 \\
& DIFUSCO ($T_s=50$) & .00 & 100 & 0.41s & .00 & 100 & .00 & 100 & .00 & 100 & .00 & 100 \\
& Fast-T2T ($T_s=5,T_g=5$) & .00 & 100 & \textbf{0.05s} & .00 & 100 & .00 & 100 & .00 & 100 & .00 & 100 \\
& COExpander ($D_s=3,T_s=5$) & .00 & 100 & 0.13s & .00 & 100 & .00 & 100 & .00 & 100 & .00 & 100 \\
\rowcolor{gray!15} \cellcolor{white}& DROVER ($T_s=5$) & \underline{\textbf{.90}} & 23.9 & \textbf{0.05s} & \underline{\textbf{.81}} & \underline{\textbf{33.7}} & \underline{\textbf{.92}} & 18.2 & \underline{\textbf{.90}} & \underline{\textbf{24.7}} & .91 & 18.8 \\
\rowcolor{gray!15} \cellcolor{white}\multirow{-8}{*}{\rotatebox[origin=c]{90}{$N{=}100$}} & DROVER ($T_s=25$) & .89 & \underline{\textbf{22.9}} & 0.22s & .79 & 35.4 & \underline{\textbf{.92}} & \underline{\textbf{16.8}} & .86 & 27.3 & \underline{\textbf{.98}} & \underline{\textbf{12.1}} \\
\bottomrule
\end{tabular}
}

\label{tab:zero-shot-tsp-conditional}
\end{table*}

\paragraph{Datasets and Language Conditions.}
PCond-TSP uses $N\in\{50,100,500,1000\}$ with $\mathcal{U}(0,1)^2$ coordinates and ten training conditions (table abbreviations in parentheses): \emph{Or} (at least one of two incident edges), \emph{Subtour/Not-Subtour} (Sub./N-Sub.; require/forbid a contiguous ordered sequence), \emph{Cluster/Not-Cluster} (Clus./N-Clus.; contiguous/pairwise non-adjacent nodes), \emph{Multi-Cluster} (Multi; $\ge k$ contiguous sets), \emph{Enforced/Forbidden Edges} (Enf./Forb.; require/exclude edges), \emph{Subset Between} (Subset; exact nodes between two endpoints), and \emph{Composite} (Comp.; two conjoined conditions). Four held-out zero-shot compositions are \emph{Edge-2CNF} (conjoined edge disjunctions), \emph{Disjunctive Subtour} (Disj.\ Subtour; $\ge 1$ candidate sequence), \emph{K-of-M Edges} (K-of-M; $\ge K$ candidate edges), and \emph{Disjunctive Edge Bundles} (Bundles; $\ge 1$ complete edge bundle). PCond-CVRP uses size--capacity pairs $(N,Q)\in\{(50,40),(100,50),(200,80),(500,100)\}$, sharing \emph{Or}, \emph{Subtour}, and \emph{Enforced/Forbidden Edges} while adding \emph{Same/Different Routes} (Same/Diff.; customers together/apart), \emph{Maximal Routes} (Max.; $\le K$ routes), and \emph{First/Last Visit} (First/Last; customer first/last on its route). PCond-MIS uses RB graphs (200--300 or 800--1200 nodes) with seven conditions: \emph{Disjunctive} (Disj.; select within a node set), \emph{Forced Inclusion/Forbidden Nodes} (Enf./Forb.; require/exclude nodes), \emph{Mutual Exclusion} (Excl.; $\le 1$ node per set), and \emph{At-Least-$k$}, \emph{At-Most-$k$}, and \emph{Exactly-$k$} ($\ge k$, $\le k$, $=k$; set cardinality). Conditional labels are generated with LKH~\citep{helsgaunEffectiveImplementationLin2000} (1000 trials for $N\in\{50,100\}$, 5000 for $N\in\{500,1000\}$), OR-Tools~\citep{ortools_routing} (20s/20s/60s/300s time limits for $N{=}50/100/200/500$), and Gurobi~\citep{gurobi} (30s/60s for 200--300/800--1200 nodes), respectively; unconditional examples come from MLCObench~\citep{ma2025mlcobench}. Training uses an 80/20 conditional/unconditional mixture; evaluation uses 128 instances per condition (details and examples in App.~\ref{app:hyperparameters}).

\paragraph{Metrics and Baselines.}
A run \emph{succeeds} on $(G,c)$ iff it outputs a preference-feasible solution $\mathbf{x}\in\Omega_c(G)$ (i.e., structurally feasible and satisfying $c$). We report success rate (SR), runtime (Time), and penalized gap $\mathrm{Gap}=\mathrm{SR}\,g_{\mathrm{succ}}+(1-\mathrm{SR})100$ (in \%), where $g_{\mathrm{succ}}$ is the mean percentage optimality gap to the oracle over succeeding instances and every failure (structurally infeasible or preference-violating) incurs a 100\% failure penalty. We compare against diffusion baselines without external post-processing (e.g., 2-opt): DIFUSCO~\citep{sunDIFUSCOGraphbasedDiffusion2023a} and Fast-T2T~\citep{liFastT2TOptimization2024} (TSP, MIS), and COExpander~\citep{maCOExpanderAdaptiveSolution2025} (all three problems), where $T_s$, $T_g$, and $D_s$ denote sampling, gradient, and determinate steps. We also evaluate three LLM baselines observing only $(G,c)$ at test time: \emph{ParseLLM}, where Gemma-4-26B-MoE encodes $c$ into the label solver's code ($\le 2$ repairs, 10s solver limit); AFL~\citep{DBLP:conf/iclr/ZhangCZZO26} with Gemma-4-26B-MoE (routing only); and LLMCO~\citep{jiangLargeLanguageModels2025a}, retrained on our data with Gemma-4-E2B (reported only for TSP/CVRP at $N\in\{50,100\}$, as it finds no structurally feasible solutions at larger $N$ or on MIS). Full LLM baseline details are in App.~\ref{app:llm_baselines} and comparison to data generation approaches in App.~\ref{app:heuristic_comparison}.

\paragraph{Implementation Details.}
We use a frozen Gemma-4-E2B-it~\citep{gemmateam2026gemma4} as the text encoder $\tau_\phi$. At inference, DROVER uses $T_s\in\{5,25\}$ and guidance weights $w=1$, $1.1$, and $1.2$ for TSP, CVRP, and MIS, respectively. App.~\ref{ap:pareto_sweep} reports the $w$ sweep, App.~\ref{ap:LLM's} compares text encoders on TSP-50 and CVRP-50, and App.~\ref{app:hyperparameters} provides formal condition definitions, dataset details, hardware, and hyperparameters.

\paragraph{PCond-TSP.}

Our PCond-TSP results (Table~\ref{tab:tsp-conditional}) show that DROVER consistently finds preference-feasible solutions across all conditions, achieving an overall SR of 0.98--0.99 across all sizes and 1.00 on most conditions. Preference adherence scales with instance size: DROVER achieves the same 0.99 SR at $N{=}1000$ as at $N{=}50$. The diffusion baselines achieve a success rate of 0.32 on average, scoring poorly ($\mathrm{SR}<0.25$) on 7 out of 10 conditions. The diffusion baselines achieve lower gaps compared to DROVER on \emph{Not-Cluster} and \emph{Not-Subtour} for $N=50$ and $N=100$. For larger instances $N=500$ and $N=1000$, DROVER outperforms all diffusion baselines on these conditions.  

The LLM baselines also trail DROVER at far higher runtimes. LLMCO reaches 0.88 SR at $N{=}50$ and 0.73 at $N{=}100$ (vs.\ 0.99 for DROVER, which is $125\times$--$580\times$ faster) and finds no structurally feasible tours at $N\ge 500$. At $N{=}500$ and $1000$, ParseLLM is the strongest baseline overall; however, it trails DROVER with 0.64 and 0.61 SR vs.\ DROVER's 0.98 and 0.99, at $280\times$--$810\times$ higher runtime using the much larger Gemma-4-26B-MoE vs.\ Gemma-4-E2B. ParseLLM matches or slightly beats DROVER on exclusion conditions (\emph{Forbidden Edges}, \emph{Not-Subtour}, \emph{Not-Cluster}) via LKH edge penalties, but fails on ordering/relational conditions (\emph{Subtour} 0.26--0.31, \emph{Subset Between} 0.21--0.33, \emph{Or} 0.28--0.37).

DROVER's runtime scales favorably: comparable to diffusion baselines at $N\le 100$ and faster than all baselines at $N\ge 500$. At $N{=}1000$, DROVER is $6.78\times$ ($T_s{=}5$) and $2.44\times$ ($T_s{=}25$) faster than the fastest diffusion baseline (Fast-T2T), despite $3.1\times$ higher SR, two CRG decoder passes, and no $k$-NN edge pruning---confirming the efficiency of our encoder--decoder split.

\subparagraph{Zero-Shot Generalization.}
Table~\ref{tab:zero-shot-tsp-conditional} evaluates DROVER on unseen preference conditions, such as \emph{Disj.\ Subtour}, which requires including at least one of two candidate subtours. Despite never observing these conditions during training, DROVER achieves an overall SR of 0.87--0.90, demonstrating zero-shot generation of preference-feasible solutions. The penalized gap rises to 22.9--26.0\%, of which 10--13 percentage points stem from the failure penalty. By contrast, every diffusion baseline scores 0.00 SR (100\% penalized gap), while AFL, the strongest LLM baseline, averages 0.59 SR and a 59.2\% gap. Cross-size generalization is reported in App.~\ref{app:cross_size_gen}, and zero-shot CVRP/MIS results in App.~\ref{app:zero_shot_cvrp_mis}.



\paragraph{PCond-CVRP.}
\begin{table*}[t]
\centering
\caption{PCond-CVRP results (\emph{Overall}: mean; SR$\uparrow$, Gap (\%)$\downarrow$). \textbf{Bold}: best diffusion; \underline{underlined}: best SR/Gap.}
\setlength{\tabcolsep}{1.5pt}
{\small
\begin{tabular}{@{}c l ccc cc cc cc cc cc cc cc cc cc@{}}
\toprule
& \textbf{Method} & \multicolumn{3}{c}{\textbf{Overall}} & \multicolumn{2}{c}{\textbf{Enf.}} & \multicolumn{2}{c}{\textbf{Forb.}} & \multicolumn{2}{c}{\textbf{First}} & \multicolumn{2}{c}{\textbf{Last}} & \multicolumn{2}{c}{\textbf{Max.}} & \multicolumn{2}{c}{\textbf{Same}} & \multicolumn{2}{c}{\textbf{Diff.}} & \multicolumn{2}{c}{\textbf{Or}} & \multicolumn{2}{c}{\textbf{Subtour}} \\
\cmidrule(lr){3-5} \cmidrule(lr){6-7} \cmidrule(lr){8-9} \cmidrule(lr){10-11} \cmidrule(lr){12-13} \cmidrule(lr){14-15} \cmidrule(lr){16-17} \cmidrule(lr){18-19} \cmidrule(lr){20-21} \cmidrule(lr){22-23}
& & SR & Gap & Time & SR & Gap & SR & Gap & SR & Gap & SR & Gap & SR & Gap & SR & Gap & SR & Gap & SR & Gap & SR & Gap \\
\midrule
& ParseLLM & .61 & 36.5 & 103s & .57 & 40.2 & \underline{.98} & \underline{0.2} & .75 & 24.3 & .76 & 20.5 & \underline{1} & \underline{0.4} & .09 & 90.3 & .77 & 20.2 & .34 & 64.9 & .25 & 74 \\
& AFL & .62 & 43.6 & 846s & .49 & 52.9 & .69 & 40.9 & .60 & 47.4 & .69 & 31.8 & .70 & 30.9 & .64 & 42.2 & .73 & 49.8 & .51 & 50.5 & .56 & 46.1 \\
& LLMCO & .75 & 28.7 & 17s & .69 & 33.8 & .81 & 22 & .95 & 8.9 & .75 & 28.9 & .82 & 21 & .68 & 35.4 & .55 & 46.3 & .74 & 29.8 & .71 & 32.2 \\
& COExpander ($D_s=5,T_s=1$) & .32 & 70.3 & \textbf{0.04s} & .00 & 100 & \textbf{.91} & 17.3 & .30 & 71.9 & .28 & 74.2 & .67 & 37.8 & .03 & 97.3 & .63 & 41.8 & .08 & 92.8 & .01 & 99.4 \\
\rowcolor{gray!15} \cellcolor{white}& DROVER ($T_s=5$) & .92 & 10.9 & 0.06s & \underline{\textbf{.99}} & 3.3 & \textbf{.91} & 12.5 & \underline{\textbf{1}} & 3.3 & .99 & 5.1 & .75 & 27.2 & .70 & 32.7 & .95 & 8 & .98 & 3.6 & \underline{\textbf{1}} & 2.4 \\
\rowcolor{gray!15} \cellcolor{white}\multirow{-6}{*}{\rotatebox[origin=c]{90}{$N{=}50$}} & DROVER ($T_s=25$) & \underline{\textbf{.96}} & \underline{\textbf{2.8}} & 0.21s & \underline{\textbf{.99}} & \underline{\textbf{-1.7}} & \textbf{.91} & \textbf{8.9} & \underline{\textbf{1}} & \underline{\textbf{-0.03}} & \underline{\textbf{1}} & \underline{\textbf{-0.54}} & \textbf{.91} & \textbf{8.3} & \underline{\textbf{.88}} & \underline{\textbf{11.2}} & \underline{\textbf{.97}} & \underline{\textbf{2.5}} & \underline{\textbf{.99}} & \underline{\textbf{-1.8}} & \underline{\textbf{1}} & \underline{\textbf{-1.6}} \\
\midrule
& ParseLLM & .63 & 34.5 & 101s & .57 & 41 & \underline{.98} & \underline{0.5} & .82 & 16.2 & .85 & 12.6 & \underline{1} & \underline{1.5} & .09 & 91.2 & .78 & 19.5 & .37 & 58.4 & .22 & 76.6 \\
& AFL & .57 & 51.6 & 858s & .57 & 48.2 & .62 & 61.9 & .64 & 47.5 & .58 & 59.1 & .61 & 42.8 & .48 & 52.8 & .64 & 58.3 & .52 & 46.1 & .51 & 47.8 \\
& LLMCO & .62 & 38.3 & 32s & .56 & 44.5 & .66 & 34.9 & .84 & 18.6 & .68 & 34 & .70 & 31.3 & .45 & 55.7 & .53 & 47.7 & .66 & 29.5 & .52 & 48.8 \\
& COExpander ($D_s=5,T_s=1$) & .31 & 69.8 & \textbf{0.06s} & .00 & 100 & .94 & 9 & .31 & 69.6 & .16 & 84 & .66 & 35.1 & .02 & 98.5 & .60 & 41.4 & .08 & 91.8 & .01 & 99.2 \\
\rowcolor{gray!15} \cellcolor{white}& DROVER ($T_s=5$) & .89 & 11.7 & \textbf{0.06s} & \underline{\textbf{1}} & -0.49 & \textbf{.95} & 8.7 & \underline{\textbf{1}} & 4.5 & .99 & 3.5 & .60 & 41 & .56 & 45.2 & \underline{\textbf{.91}} & \underline{\textbf{11.7}} & \underline{\textbf{1}} & -8 & \underline{\textbf{1}} & -0.72 \\
\rowcolor{gray!15} \cellcolor{white}\multirow{-6}{*}{\rotatebox[origin=c]{90}{$N{=}100$}} & DROVER ($T_s=25$) & \underline{\textbf{.92}} & \underline{\textbf{5.7}} & 0.21s & \underline{\textbf{1}} & \underline{\textbf{-4}} & \textbf{.95} & \textbf{5.7} & .98 & \underline{\textbf{0.67}} & \underline{\textbf{1}} & \underline{\textbf{-1.6}} & \textbf{.73} & \textbf{25.7} & \underline{\textbf{.70}} & \underline{\textbf{28.9}} & .88 & 12.4 & \underline{\textbf{1}} & \underline{\textbf{-12.4}} & \underline{\textbf{1}} & \underline{\textbf{-3.8}} \\
\midrule
& ParseLLM & .63 & 35.1 & 101s & .57 & 42.1 & \underline{1} & \underline{-1.5} & .76 & 23.4 & .79 & 19.1 & \underline{1} & \underline{-1.3} & .13 & 86.4 & .83 & \underline{16.4} & .36 & 59.2 & .28 & 72 \\
& AFL & .53 & 66.5 & 894s & .50 & 58.3 & .65 & 61.8 & .56 & 95.1 & .53 & 101 & .49 & 53.1 & .58 & 44.8 & .58 & 71 & .45 & 49.2 & .46 & 64.4 \\
& COExpander ($D_s=5,T_s=1$) & .23 & 80.9 & 0.12s & .02 & 98.6 & \textbf{.97} & 19.7 & .14 & 88.2 & .12 & 89.6 & .08 & 93.4 & .04 & 96.8 & .66 & 44.8 & .02 & 97.6 & .01 & 99.4 \\
\rowcolor{gray!15} \cellcolor{white}& DROVER ($T_s=5$) & .82 & 21.6 & \textbf{0.06s} & \underline{\textbf{1}} & 4.4 & \textbf{.97} & 11 & .97 & 11 & .98 & 8.3 & .19 & 82 & .42 & 60.9 & \underline{\textbf{.87}} & 20.9 & \underline{\textbf{1}} & -8.2 & \underline{\textbf{1}} & 4 \\
\rowcolor{gray!15} \cellcolor{white}\multirow{-5}{*}{\rotatebox[origin=c]{90}{$N{=}200$}} & DROVER ($T_s=25$) & \underline{\textbf{.87}} & \underline{\textbf{13.2}} & 0.22s & \underline{\textbf{1}} & \underline{\textbf{0.02}} & \textbf{.97} & \textbf{6.8} & \underline{\textbf{1}} & \underline{\textbf{4.4}} & \underline{\textbf{1}} & \underline{\textbf{1.2}} & \textbf{.36} & \textbf{64.6} & \underline{\textbf{.67}} & \underline{\textbf{34.7}} & .84 & \textbf{19.8} & \underline{\textbf{1}} & \underline{\textbf{-12.5}} & \underline{\textbf{1}} & \underline{\textbf{-0.37}} \\
\midrule
& ParseLLM & .65 & 33.5 & 101s & .63 & 34.3 & \underline{1} & \underline{-0.04} & .81 & 19.5 & .80 & 19.9 & \underline{1} & \underline{0.02} & .09 & 91.4 & \underline{.91} & \underline{8.6} & .37 & 52.5 & .23 & 75.7 \\
& AFL & .60 & 65.2 & 1002s & .44 & 62.9 & .64 & 75.1 & .71 & 79.5 & .72 & 36.5 & .65 & 48.6 & \underline{.60} & \underline{46} & .70 & 135 & .53 & 37 & .45 & 66.4 \\
& COExpander ($D_s=5,T_s=1$) & .24 & 80.2 & 0.64s & .00 & 100 & \textbf{.98} & 18 & .15 & 86.7 & .12 & 89.8 & .00 & 100 & .02 & 98 & .84 & 29.7 & .00 & 100 & .00 & 100 \\
\rowcolor{gray!15} \cellcolor{white}& DROVER ($T_s=5$) & .75 & 33.1 & \textbf{0.10s} & \underline{\textbf{.97}} & 18.2 & \textbf{.98} & 16.1 & .86 & 26.8 & .80 & 31.6 & .00 & 100 & .25 & 78.8 & .88 & 24.2 & \underline{\textbf{.99}} & -15.6 & \underline{\textbf{.98}} & 17.7 \\
\rowcolor{gray!15} \cellcolor{white}\multirow{-5}{*}{\rotatebox[origin=c]{90}{$N{=}500$}} & DROVER ($T_s=25$) & \underline{\textbf{.80}} & \underline{\textbf{23.8}} & 0.29s & \underline{\textbf{.97}} & \underline{\textbf{9.3}} & .97 & \textbf{12.4} & \underline{\textbf{.95}} & \underline{\textbf{14.2}} & \underline{\textbf{.94}} & \underline{\textbf{14.3}} & \textbf{.01} & \textbf{99.2} & \textbf{.51} & \textbf{53.7} & \underline{\textbf{.91}} & \textbf{18.7} & \underline{\textbf{.99}} & \underline{\textbf{-16.1}} & \underline{\textbf{.98}} & \underline{\textbf{8.7}} \\
\bottomrule
\end{tabular}
}

\label{tab:cvrp-conditional}
\end{table*}

Table~\ref{tab:cvrp-conditional} reports the PCond-CVRP results. Across all sizes, DROVER achieves a mean success rate of 0.89 and gap of 11.38\%, compared with 0.28 and 75.3\% for COExpander~\citep{maCOExpanderAdaptiveSolution2025}. DROVER achieves $3.2\times$ the success rate, while COExpander's gap is $6.6\times$ larger.

DROVER's success rate decreases from 0.96 ($N{=}50$) to 0.80 ($N{=}500$), compared with 0.99 on TSP. This decrease is concentrated in the route-level conditions: \emph{Maximal Routes} drops from 0.91 to 0.01 and \emph{Same Route} from 0.88 to 0.51, while the remaining seven conditions retain success rates of 0.96--0.98 across all sizes. This indicates that edge-level denoising struggles with global route coordination, motivating route-aware representations or guidance.

At $T_s{=}25$, DROVER achieves negative gaps relative to the OR-Tools oracle for \emph{Enforced Edges}, \emph{Last Visit}, \emph{Or}, and \emph{Subtour} at $N{=}50$ and $N{=}100$; \emph{Or} reaches $-12.4\%$ at $N{=}100$ and $-16.1\%$ at $N{=}500$. DROVER requires 0.21--0.29 seconds per instance, compared with 20--300 seconds for the oracle. For \emph{Or}, DROVER selects the cheaper disjunct, whereas the oracle uses a fixed one. The negative gaps show that DROVER can improve upon its suboptimal supervision.
\paragraph{PCond-MIS.}
\begin{table*}[!t]
\centering
\caption{PCond-MIS results (\emph{Overall}: mean; SR$\uparrow$, Gap (\%)$\downarrow$). \textbf{Bold}: best diffusion; \underline{underlined}: best SR/Gap.}
\setlength{\tabcolsep}{1.3mm}
{\small
\begin{tabular}{@{}c l ccc cc cc cc cc cc cc cc@{}}
\toprule
& \textbf{Method} & \multicolumn{3}{c}{\textbf{Overall}} & \multicolumn{2}{c}{\textbf{Enf.}} & \multicolumn{2}{c}{\textbf{Forb.}} & \multicolumn{2}{c}{\textbf{Disj.}} & \multicolumn{2}{c}{\textbf{Excl.}} & \multicolumn{2}{c}{{\boldmath\textbf{$\ge k$}}} & \multicolumn{2}{c}{{\boldmath\textbf{$\le k$}}} & \multicolumn{2}{c}{{\boldmath\textbf{$=k$}}} \\
\cmidrule(lr){3-5} \cmidrule(lr){6-7} \cmidrule(lr){8-9} \cmidrule(lr){10-11} \cmidrule(lr){12-13} \cmidrule(lr){14-15} \cmidrule(lr){16-17} \cmidrule(lr){18-19}
& & SR & Gap & Time & SR & Gap & SR & Gap & SR & Gap & SR & Gap & SR & Gap & SR & Gap & SR & Gap \\
\midrule
& ParseLLM & .95 & 7.6 & 36s & \underline{.98} & \underline{1.6} & \underline{1} & \underline{0.00} & .66 & 48.6 & \underline{1} & \underline{0.00} & \underline{1} & \underline{0.00} & .98 & \underline{2.8} & \underline{1} & \underline{0.00} \\
& DIFUSCO ($T_s=50$) & .49 & 62 & .74s & .01 & 99.4 & .83 & 35.5 & .45 & 65 & \textbf{.98} & 24.4 & .10 & 91.8 & .97 & 24.4 & .09 & 93.5 \\
& Fast-T2T ($T_s=5,T_g=5$) & .46 & 58 & .081s & .01 & 99.2 & .80 & 27.2 & .24 & 77.8 & .96 & 12.6 & .12 & 88.2 & .98 & 9.6 & .09 & 91.3 \\
& COExpander ($D_s=1,T_s=20$) & .47 & 54.4 & .17s & .02 & 98.5 & .77 & 25.9 & .28 & 72.5 & .96 & \textbf{7.4} & .13 & 87.2 & .97 & 6.2 & .17 & 83.5 \\
\rowcolor{gray!15} \cellcolor{white}& DROVER ($T_s=5$) & \underline{\textbf{.96}} & 6.3 & \textbf{.006s} & \textbf{.95} & \textbf{5.6} & .99 & 4 & \underline{\textbf{.98}} & 4.9 & .94 & 9.9 & \textbf{.98} & 4.6 & \underline{\textbf{1}} & \textbf{3} & .91 & 11.7 \\
\rowcolor{gray!15} \cellcolor{white}\multirow{-6}{*}{\rotatebox[origin=c]{90}{200--300}} & DROVER ($T_s=25$) & \underline{\textbf{.96}} & \underline{\textbf{5.8}} & .025s & \textbf{.95} & 6.3 & \underline{\textbf{1}} & \textbf{2.6} & \underline{\textbf{.98}} & \underline{\textbf{4.4}} & .92 & 10.3 & \textbf{.98} & \textbf{4.4} & .99 & \textbf{3} & \textbf{.92} & \textbf{9.6} \\
\midrule
& ParseLLM & \underline{.96} & \underline{6.9} & 42s & \underline{.99} & \underline{1.2} & \underline{1} & \underline{0.71} & .73 & 41.4 & \underline{1} & \underline{0.55} & \underline{1} & \underline{1.5} & .99 & 1.9 & \underline{1} & \underline{1.1} \\
& Fast-T2T ($T_s=5,T_g=5$) & .56 & 51.3 & 1.64s & .02 & 98.7 & .96 & 16 & .78 & 33.7 & \underline{\textbf{1}} & 11.4 & .07 & 93.9 & .99 & 13.1 & .09 & 92.1 \\
& COExpander ($D_s=1,T_s=20$) & .51 & 49.6 & 1.13s & .00 & 100 & .88 & 13 & .58 & 43.3 & .98 & \textbf{1.1} & .04 & 96.2 & \underline{\textbf{1}} & \underline{\textbf{0.4}} & .07 & 93 \\
\rowcolor{gray!15} \cellcolor{white}& DROVER ($T_s=5$) & \textbf{.92} & 13.2 & \textbf{.045s} & \textbf{.94} & \textbf{10.6} & \textbf{.99} & 6.1 & \underline{\textbf{.97}} & 10.4 & .99 & 5.6 & \textbf{.89} & \textbf{16.6} & \underline{\textbf{1}} & 5.7 & .66 & 37.6 \\
\rowcolor{gray!15} \cellcolor{white}\multirow{-5}{*}{\rotatebox[origin=c]{90}{800--1200}} & DROVER ($T_s=25$) & \textbf{.92} & \textbf{12} & .21s & .92 & 10.8 & \textbf{.99} & \textbf{3.9} & \underline{\textbf{.97}} & \underline{\textbf{8.2}} & .98 & 4.8 & .87 & 17.4 & \underline{\textbf{1}} & 3.9 & \textbf{.68} & \textbf{34.7} \\
\bottomrule
\end{tabular}
}

\label{tab:mis-conditional}
\end{table*}

Table~\ref{tab:mis-conditional} shows that DROVER transfers unchanged from routing to MIS. Compared to diffusion baselines, on RB-[200--300], DROVER achieves a success rate of 0.96, compared with 0.47 for COExpander, while COExpander's penalized gap is $9.4\times$ larger (54.4\% vs.\ 5.8\%). At $T_s{=}25$, DROVER requires 0.025 seconds per instance, yielding a $1200\times$ speedup over Gurobi's 30-second budget; at $T_s{=}5$, this increases to $5000\times$. On RB-[800--1200], DROVER retains a success rate of 0.92, compared with 0.51 for COExpander. Only \emph{Exactly-$k$} degrades substantially with scale, from 0.92 on RB-[200--300] to 0.68 on RB-[800--1200]. Similar to the route-level CVRP conditions (Table~\ref{tab:cvrp-conditional}), exact counting requires global coordination across decisions and remains challenging for LLMs and guided diffusion~\citep{cardei2025constrained,binyaminMakeItCount2025}. Improving this capability is a direction for future work.

Table~\ref{tab:mis-conditional} shows that ParseLLM outperforms DROVER on most MIS conditions (and overall on RB-[800--1200]), whereas DROVER outperforms it on TSP and CVRP. MIS preferences often translate directly into simple constraints over binary node-selection variables, whereas TSP and CVRP require more specialized encodings of route structure and order, likely increasing both implementation errors and the difficulty of finding structurally and preference-feasible solutions. 

\paragraph{Ablation Study.}

\begin{table}[t]
\caption{Ablation on PCond-TSP ($N{=}50$). Best in \textbf{bold}.}
\label{tab:ablation_cfg}
\centering
\small
\setlength{\tabcolsep}{1pt}
\renewcommand{\arraystretch}{0.8}
\begin{tabular*}{\columnwidth}{@{\extracolsep{\fill}}lcc@{}}
\toprule
& \textbf{SR}$\uparrow$ & \textbf{Gap} (\%) $\downarrow$ \\
\midrule
DROVER & \textbf{0.99} & \textbf{1.09} \\
Standard CFG & \textbf{0.99} & 2.60 \\
w/o AdaLN-Zero & \textbf{0.99} & 1.50 \\
w/o Joint-Attention & 0.35 & 63.56 \\
\bottomrule
\end{tabular*}
\vspace{-4mm}
\end{table}
Table~\ref{tab:ablation_cfg} summarizes our ablation study on PCond-TSP ($N{=}50$), comparing CRG against standard CFG (training the unconditional branch on conditional examples with $c$ dropped) and ablating Joint-Attention and AdaLN-Zero. Removing \emph{Joint-Attention} has the largest impact, reducing SR from 0.99 to 0.35---only slightly above the diffusion baselines (Table~\ref{tab:tsp-conditional}). Removing AdaLN-Zero increases the penalized gap only from 1.09\% to 1.50\%, but hurts training stability (requiring zero-initialization of the post-attention linear projection and final SwiGLU layer); AdaLN-Zero thus lowers the gap and stabilizes training at minimal computational cost~\citep{peeblesScalableDiffusionModels2023}. Finally, replacing CRG with standard CFG increases the gap from 1.09\% to 2.60\% at the same SR, confirming that CRG improves solution quality.
\section{Conclusion}
We introduced PCond-CO, where a per-instance natural-language preference restricts the structurally feasible set of a standard CO problem, and DROVER, a discrete-diffusion solver that incorporates these preferences through combinatorial reference guidance, with no condition-specific masks, projection, or verification. Across ten TSP, nine CVRP, and seven MIS condition types, DROVER achieves $98$--$99\%$ overall SR on TSP (up to $100\%$ per condition), $80$--$96\%$ on CVRP, and $92$--$96\%$ on MIS, plus $87$--$90\%$ zero-shot SR on four unseen condition types where every diffusion baseline scores $0\%$. High SR carries to $1000$-node TSP and $1200$-node MIS instances at $300\times$ to $1200\times$ the speed of the oracles, and on several CVRP conditions DROVER even surpasses the OR-Tools oracle that supervised it. The results establish DROVER as a powerful and scalable paradigm to solve general CO problems, with a single diffusion model generalizing across diverse preferences and unseen conditions. 

\section{Acknowledgments}
This research is partially supported by funding from the Dutch Research Council (NWO) and the municipality of Amsterdam under the Urbiquay program of the STABILITY (Grant NWA.1431.20.004) project.
{\renewcommand{\bibfont}{\small}%
 \bibliography{references}}

\newpage
\clearpage
\appendix
\setcounter{secnumdepth}{2}
\renewcommand{\thesubsection}{\thesection.\arabic{subsection}}
\section{Related Work} \label{app:related_work}
\paragraph{Neural Combinatorial Optimization.}
NCO learns to solve CO problems directly from instances, constructively or via heatmaps. Constructive solvers, such as attention models~\citep{koolAttentionLearnSolve2018}, sequentially extend a partial solution; subsequent work exploits solution symmetries~\citep{kwonPOMOPolicyOptimization2020,kimSymNCOLeveragingSymmetricity2022a} and improves scale and out-of-distribution generalization through heavy decoders~\citep{luoNeuralCombinatorialOptimization2023}, bisimulation quotienting~\citep{drakulicBQNCOBisimulationQuotienting2023}, and self-improved training on instances of up to 100k nodes~\citep{luoBoostingNeuralCombinatorial2024}. These prior works retain the geometric inductive bias of the graph, yet solve only the problem they were trained on: no interface exists through which a user could restrict $\Omega(G)$ at inference time. A more recent line places LLMs at the center of CO instead---as end-to-end solvers~\citep{jiangLargeLanguageModels2025a}, as heuristic designers inside evolutionary loops~\citep{yeReEvoLargeLanguage2024,iklassovSelfGuidingExplorationCombinatorial2024,hottungVRPAgentLLMDrivenDiscovery2026}, and as modelers that compile constraint descriptions into solver programs~\citep{jiangDRoCElevatingLarge2025,malikPyVRP$^+$LLMDrivenMetacognitive2026}. The latter two roles act at design time: they emit a reusable algorithm, not a solution to one instance under one preference. End-to-end solving does accept per-instance text; however, the LLM must reconstruct the relational topology of $G$ from a long linearized description and maintain global structural feasibility during autoregressive decoding, and both deteriorate as instances grow~\citep{caoGraphInsightUnlockingInsights2025,tangGraphArenaEvaluatingExploring2025}. DROVER takes the middle road: language \emph{steers} the combinatorial search rather than performs it, so a frozen LLM contributes only language understanding while solution construction never leaves the graph domain.

\paragraph{Cross-Problem Learning for VRPs.}
Multi-task solvers push toward cross-variant generality: one model handles VRP variants composed from a set of shared attributes, e.g., capacity, open routes, backhauls, duration limits, and time windows. Prior work for multi-task VRP has been done with mixtures of experts~\citep{zhouMVMoEMultiTaskVehicle2024}, unified attribute embeddings~\citep{bertoRouteFinderFoundationModels2025}, constraint-aware dual attention~\citep{pmlr-v267-li25bi}, sparse hierarchical decoding~\citep{gohSHIELDMultitaskMultidistribution2025}, per-attribute experts~\citep{panMultiTaskVehicleRouting2025}, and generalist backbones beyond routing~\citep{drakulicGOALGeneralistCombinatorial2024}. However, a ``variant'' is always a Boolean combination of this predefined constraint vocabulary. Zero-shot generalization means recombining attributes seen in training; a genuinely new attribute requires new embedding slots or adapters, followed by fine-tuning~\citep{bertoRouteFinderFoundationModels2025,panMultiTaskVehicleRouting2025}. PCond-CO removes the closed vocabulary: the restriction arrives per instance, in natural language, and must be absorbed by the solver itself. Feasibility masking, the mechanism the multi-task line relies on, does not carry over, and this is a necessity rather than a design choice: a mask or a verifier requires a decidable predicate over candidate solutions, which a fixed attribute set provides but free-form language does not. Preference optimization for CO~\citep{panPreferenceOptimizationCombinatorial2025} uses the term in a different sense, replacing the scalar reward with pairwise comparisons between sampled solutions as a training signal: there a preference ranks solutions the solver already treats as structurally feasible under a fixed objective, whereas here it determines which solutions are preference-feasible (restricting $\Omega(G)$ to $\Omega_c(G)$).

\paragraph{Diffusion Models for Combinatorial Optimization.}
\citet{sunDIFUSCOGraphbasedDiffusion2023a} introduced diffusion for CO with DIFUSCO, training a discrete Bernoulli-noise model on near-optimal TSP and MIS solutions. Subsequent work steered the denoising process toward better objectives with gradient search~\citep{liT2TDistributionLearning2023} and reduced the number of denoising steps through optimization consistency~\citep{liFastT2TOptimization2024} and an edge-based attention network~\citep{wangEfficientDiffusionbasedNonAutoregressive2025}. A second thread reshapes generation itself: expanding solutions adaptively~\citep{maCOExpanderAdaptiveSolution2025}, treating generation as a search operator for test-time scaling~\citep{liGenerationSearchOperator2025}, and replacing noise-to-solution diffusion with masked generation~\citep{chenMaskCOMaskedGeneration2025,wang2026nexco}. In parallel, unsupervised approaches train discrete diffusion samplers against relaxed energy objectives, removing the need for solution labels~\citep{sanokowskiDiffusionModelFramework2024}. Coverage beyond TSP and MIS remains recent and thin: masked diffusion with feasibility-aware expansion~\citep{wang2026nexco} and a self-improvement loop~\citep{chenMaskCOMaskedGeneration2025} are among the first to address CVRP with diffusion. Throughout this line, conditioning means the problem instance $G$, and guidance---where present---is objective-gradient or structural-feasibility-driven; to the best of our knowledge, no prior diffusion-based CO solver conditions its denoising dynamics on a semantic signal such as natural language.

\paragraph{Classifier-Free Guided Diffusion.}
Classifier guidance first steered diffusion sampling with the gradient of a separately trained noisy classifier. CFG removed the classifier: a single model is trained with its condition randomly dropped, and sampling moves from the unconditional denoising prediction in the direction of the conditional one~\citep{hoClassifierFreeDiffusionGuidance2021}---the backbone of conditional image generation~\citep{peeblesScalableDiffusionModels2023,esserScalingRectifiedFlow2024}. Refinements replace the unconditional branch with a degraded version of the same conditional model~\citep{DBLP:conf/nips/KarrasAKLAL24}. Closest to DROVER is guidance for \emph{discrete} diffusion, whose masked variants now power language models~\citep{sahooSimpleEffectiveMasked2024,zhengMaskedDiffusionModels2025,nieScalingMaskedDiffusion2025}. Here, guidance takes the form of normalized products of conditional and unconditional per-token posteriors~\citep{schiffSimpleGuidanceMechanisms2025}, guided rate matrices built from a predictor, gradient steering in continuous hidden states~\citep{gruverProteinDesignGuided} for protein design, or logit extrapolation in masked token models~\citep{changMuseTexttoimageGeneration2023}. Furthermore, constrained sampling enforces hard requirements~\citep{cardei2025constrained}, and recent analyses characterize what masked-diffusion CFG amplifies~\citep{heWhatExactlyDoes2025} and when along the denoising trajectory it helps or hurts~\citep{rojasImprovingClassifierFreeGuidance2025}. In every one of these methods, the unconditional branch is obtained by conditional dropout, so it is trained to match the marginal of the conditioned target distribution. This is sound when the condition is derived from the data---a caption is written \emph{from} its image---so that marginalizing over dropped conditions recovers the data distribution. PCond-CO reverses this direction: the preference is drawn first and $\mathbf{x}_0^c$ is solved \emph{under} it, so a dropout-trained guide anchors at the preference-averaged mixture $\mathbb{E}_{c\sim p(c\mid G)}\!\left[p(\mathbf{x}_0\mid G,c)\right]$ rather than at the preference-free distribution $p_{\mathrm{ref}}(\mathbf{x}_0\mid G)$. CRG therefore changes \emph{what} the unconditional branch represents, not \emph{when} or \emph{how strongly} it is applied~\citep{rojasImprovingClassifierFreeGuidance2025}: the guide is trained directly on preference-free reference solutions, anchoring guidance at the standard solution distribution so that its direction follows the \emph{content} of a preference---how $c$ displaces the standard solution---rather than the mere \emph{presence} of conditioning. Autoguidance~\citep{DBLP:conf/nips/KarrasAKLAL24} is the nearest precedent in replacing the branch, but it substitutes a weaker version of the same conditional model to improve sample quality, not a separately solved reference distribution to repair this mismatch.
\section{Problem Descriptions}
Each problem is specified below by its structurally feasible set $\Omega(G)$ and its objective $l(\mathbf{x},G)$. TSP and CVRP are edge problems, so $\mathbf{x}$ indexes node pairs; MIS is a node problem, so $\mathbf{x}$ indexes nodes. In the corresponding PCond-CO problem (Definition~\ref{def:pcondco}), a preference $c$ replaces $\Omega(G)$ with the preference-feasible set $\Omega_c(G)\subseteq\Omega(G)$ and leaves the objective unchanged. App.~\ref{app:hyperparameters} states the restriction each condition type adds.
 
\subsection{Traveling Salesman Problem (TSP)}
\label{app:problem-tsp}
 
A symmetric Euclidean TSP instance is a complete weighted graph $G=(V,E)$ with $V=\{1,\ldots,n\}$. Each node $i$ has coordinates $\mathbf{p}_i\in[0,1]^2$, and the cost of edge $\{i,j\}$ is $d_{ij}=\lVert\mathbf{p}_i-\mathbf{p}_j\rVert_2$. A structurally feasible solution is a cyclic permutation $\pi=(\pi_1,\ldots,\pi_n)$, with $\pi_{n+1}=\pi_1$, that visits every node exactly once. Its edge set is
\begin{equation}
    E(\pi)=\bigl\{\{\pi_i,\pi_{i+1}\}:i=1,\ldots,n\bigr\}.
\end{equation}
The solution vector $\mathbf{x}\in\{0,1\}^{m}$, where $m=n^2$, is viewed as a symmetric adjacency matrix satisfying $x_{ij}=x_{ji}=1$ if and only if $\{i,j\}\in E(\pi)$. Thus, $\Omega(G)$ contains exactly the adjacency matrices representing a single Hamiltonian cycle, rather than any degree-two subgraph, which may decompose into several disjoint cycles. The objective is to minimize the total tour length,
\begin{equation}
    l(\mathbf{x},G)
    =
    \sum_{i=1}^{n}d_{\pi_i,\pi_{i+1}}
    =
    \sum_{1\leq i<j\leq n}d_{ij}x_{ij}.
\end{equation}
 
\subsection{Capacitated Vehicle Routing Problem (CVRP)}
\label{app:problem-cvrp}
 
A CVRP instance is a complete weighted graph $G=(V,E)$ with $V=\{0,1,\ldots,n\}$, where node~$0$ is the depot and $V_{\mathrm{c}}=V\setminus\{0\}$ is the customer set. Each edge has travel cost $d_{ij}$, each customer $i\in V_{\mathrm{c}}$ has demand $q_i>0$, and all vehicles have capacity $Q$. These costs, demands, and the capacity are treated as attributes of $G$. A structurally feasible solution is a collection of $M$ nonempty vehicle routes, each of which leaves and returns to the depot,
\begin{equation}
    \mathcal{R}(\pi)=\{R_1,\ldots,R_M\},
    \qquad
    R_k=(0,v_{k,1},\ldots,v_{k,\ell_k},0).
\end{equation}
The route count $M$ is part of the solution rather than of the instance, so a preference such as \emph{Maximal Routes} (at most $K$ routes) restricts the solution set. Let $C_k=\{v_{k,1},\ldots,v_{k,\ell_k}\}$ denote the customers served by route $R_k$. Structural feasibility requires every customer to occur in exactly one route and every route to respect the vehicle capacity:
\begin{multline}
\bigcup_{k=1}^{M}C_k=V_{\mathrm{c}}, \quad C_k\cap C_{k'}=\emptyset\ \text{ for }k\neq k', \\ \sum_{i\in C_k}q_i\leq Q\ \forall k.
\end{multline}
The route collection induces the binary edge representation $\mathbf{x}$ used by the diffusion model. Defining $v_{k,0}=v_{k,\ell_k+1}=0$, its total travel cost is
\begin{equation}
    l(\mathbf{x},G)
    =
    L(\pi)
    =
    \sum_{k=1}^{M}\sum_{r=0}^{\ell_k}
    d_{v_{k,r},v_{k,r+1}}.
\end{equation}
Accordingly, $\Omega(G)$ contains the binary representations of all customer-covering, capacity-feasible route collections.
 
\subsection{Maximum Independent Set (MIS)}
\label{app:problem-mis}
 
An MIS instance is a simple undirected graph $G=(V,E)$. Unlike TSP and CVRP, it carries no node attributes. A solution is represented by $\mathbf{x}\in\{0,1\}^{|V|}$, where $x_i=1$ indicates that node $i$ is selected, inducing the set
\begin{equation}
    S(\mathbf{x})=\{i\in V:x_i=1\}.
\end{equation}
The selected nodes must be pairwise non-adjacent. Hence, the structurally feasible set is
\begin{equation}
    \Omega(G)
    =
    \left\{
        \mathbf{x}\in\{0,1\}^{|V|}:
        x_i+x_j\leq1
        \quad\forall\{i,j\}\in E
    \right\}.
\end{equation}
MIS maximizes the number of selected nodes. To retain the minimization convention of Definition~\ref{def:pcondco}, we define
\begin{equation}
    l(\mathbf{x},G)
    =
    -\sum_{i\in V}x_i
    =
    -|S(\mathbf{x})|.
\end{equation}
Minimizing $l(\mathbf{x},G)$ is therefore equivalent to finding a maximum-cardinality independent set.
\section{Network Architecture}\label{app:decoder}
\subsection{Input Features}
\paragraph{TSP.}
The node features are the 2D coordinates $\mathbf{p}_i$, embedded together with the Fourier encoding $\varphi(j_i)$ of the node identifier, $\mathbf{h}_i=\operatorname{Linear}(V_i)+\varphi(j_i)$. The encoder receives no edge input, since the instance is a complete graph whose costs follow from the coordinates alone. The partial solution $\mathbf{x}_t$ is edge-valued and enters the decoder as an additive attention bias (Eq.~\ref{eq:selft_attention_bias}).
\paragraph{CVRP.}
CVRP uses the same node features as TSP and adds the demand. To the depot we add a learned embedding $\delta_\mathrm{depot}$ in the encoder, so its input is:
\begin{equation}
\mathbf{h}_\mathrm{depot}=\operatorname{Linear}(V_\mathrm{depot})+\varphi(j_\mathrm{depot}) + \delta_\mathrm{depot},
\end{equation}
where $j_\mathrm{depot}$ is the depot's own node identifier. Customers receive no such embedding, and $\mathbf{x}_t$ again enters the decoder as an attention bias.
\paragraph{MIS.}
An MIS instance supplies no node attributes, only the edge set of $G$, which we pass to both the encoder and the decoder as an additive attention bias (Eq.~\ref{eq:joint_attention_bias} and Eq.~\ref{eq:selft_attention_bias}). Prior work therefore initializes the node features randomly~\citep{liGenerationSearchOperator2025,chenMaskCOMaskedGeneration2025}. Random node features alone train poorly in our setup, so we keep eight of them and add features computed from the graph itself: six local graph statistics and an eight-dimensional random-walk positional encoding (RWPE). The statistics of node $v_i$ are:
\begin{itemize}
    \item Normalized degree: $\frac{\deg(v_i)}{|V|}$.
    \item Relative degree: $\frac{\deg(v_i)}{\overline{\deg}}$, where $\overline{\deg}$ is the mean degree.
    \item Log degree: $\log(1+\deg(v_i))$.
    \item Inverse degree: $\frac{1}{1+\deg(v_i)}$.
    \item Normalized mean neighborhood degree: $\frac{\sum_{j\in \mathrm{Neigh}(i)} \deg(v_j) / \deg(v_i)}{|V|-1}$, where $\mathrm{Neigh}(i)$ is the neighborhood of node $i$.
    \item Local clustering coefficient: $\frac{\mathrm{diag}(\mathbf{A}^3)_i}{\deg(v_i)(\deg(v_i)-1)}$, where $\mathbf{A}$ equals the adjacency matrix.
\end{itemize}
The three groups give 22 node features in total. The partial solution $\mathbf{x}_t$ is node-valued for MIS, and in the decoder it is added as a learned embedding to the selected nodes.
 
\subsection{Joint Attention and Self-Attention}
Both the encoder and the decoder are pre-norm Transformers; $\operatorname{RMSnorm}$ denotes the Root Mean Square Normalization~\citep{zhangRootMeanSquare2019}, and all normalization layers and attention projections are bias-free. In the encoder (Fig.~\ref{fig:encoder_design}), $\operatorname{RMSnorm}$ is non-affine because scale and shift are supplied by AdaLN-Zero~\citep{peeblesScalableDiffusionModels2023}: each layer holds its own zero-initialized linear projection of $\operatorname{SiLU}(\mathbf{c}_{\mathrm{pool}}(c))$, producing for each stream $s\in\{n,c\}$, where $n$ is the node and $c$ the text stream, the scale, shift, and gate parameters $(\alpha_{s,i},\beta_{s,i},\eta_{s,i})$ of the attention ($i{=}1$) and feedforward ($i{=}2$) sub-blocks. Each sub-block reads the modulated input $\hat{\mathbf{h}}_{s,i}=\operatorname{Modulation}(\operatorname{RMSnorm}(\mathbf{h}_s),\alpha_{s,i},\beta_{s,i})$, where $\operatorname{Modulation}(x,\alpha,\beta)=(1+\alpha)x+\beta$ and $\mathbf{h}_n$, $\mathbf{h}_c$ are the current node and text streams. Joint attention (Eq.~\ref{eq:joint_attention}) takes $Q_s$, $K_s$, and $V_s$ from $\hat{\mathbf{h}}_{s,1}$ and operates on the concatenated sequence with node tokens preceding text tokens. For MIS, Eq.~\ref{eq:joint_attention} is extended with an additive bias:
\begin{multline}\label{eq:joint_attention_bias}
    \operatorname{JointAttn}(Q_n,Q_c,K_n,K_c,V_n,V_c,\mathbf{A})\;=\;\\
    \operatorname{softmax}\!\left(\frac{[Q_n\,\|\,Q_c]\,[K_n\,\|\,K_c]^{\mathsf{T}}}{\sqrt{d_k}} +\mathbf{A}\right)\,[V_n\,\|\,V_c],
\end{multline}
where $\mathbf{A}$ encodes the edges of $G$ on the node--node block of the scores and is zero elsewhere; for TSP and CVRP the encoder uses the unbiased Eq.~\ref{eq:joint_attention}. The attention output is mapped back to the hidden dimension by an output projection and split into per-stream updates $\tilde{\mathbf{h}}_s$, after which each layer applies two gated residual updates:
\begin{align}
    \bar{\mathbf{h}}_s &\leftarrow \mathbf{h}_s + \eta_{s,1}\,\tilde{\mathbf{h}}_s,\\
    \mathbf{h}_s &\leftarrow \bar{\mathbf{h}}_s + \eta_{s,2}\operatorname{SwiGLU}(\operatorname{Modulation}( \\\nonumber
    &\quad\operatorname{RMSnorm}(\bar{\mathbf{h}}_s),\alpha_{s,2},\beta_{s,2})).
\end{align}
In the last encoder layer the text stream is read-only: it contributes keys and values only (still modulated), receives no attention or feedforward update, and the encoder returns the node embeddings $\mathbf{H}$ alone.
 
The decoder uses a single node stream initialized from $\mathbf{H}$, with no text stream, no modulation, and no gating; the conditioning on $c$ enters solely through $\mathbf{H}$. Its normalization layers carry a learnable gain, one instance per sub-block, replacing the scaling that AdaLN-Zero supplies in the encoder. Self-attention takes $Q_n$, $K_n$, and $V_n$ and maps its output back to the hidden dimension by an output projection:
\begin{multline}\label{eq:selft_attention_bias}
    \operatorname{Attn}(Q_n,K_n,V_n,\mathbf{A})\;=\;\\
    \operatorname{softmax}\!\left(\frac{Q_nK_n^{\mathsf{T}}}{\sqrt{d_k}} +\mathbf{A}\right)V_n.
\end{multline}
For TSP and CVRP, $\mathbf{A}$ encodes the current partial solution $\mathbf{x}_t$; for MIS, $\mathbf{A}$ again encodes the edges of $G$, and $\mathbf{x}_t$ instead enters through the learned node embedding described above. Each decoder layer applies two pre-norm residual updates:
\begin{align}
    \bar{\mathbf{h}}_n &\leftarrow \mathbf{h}_n + \operatorname{Attn}(Q_n,K_n,V_n,\mathbf{A}),\\
    \mathbf{h}_n &\leftarrow \bar{\mathbf{h}}_n + \operatorname{SwiGLU}(\operatorname{RMSnorm}(\bar{\mathbf{h}}_n)).
\end{align}
Node problems obtain per-node logits from a linear head on the final node embeddings; edge problems score node pairs with the dot product $\mathbf{h}_i^{\mathsf{T}}\mathbf{h}_j$, as described in the main text.
\section{LLM Baselines}\label{app:llm_baselines}
This section describes the three LLM baselines in Tables~\ref{tab:tsp-conditional}, \ref{tab:zero-shot-tsp-conditional}, \ref{tab:cvrp-conditional}, \ref{tab:mis-conditional}, \ref{tab:zero-shot-cvrp}, and~\ref{tab:zero-shot-mis}. ParseLLM and AFL let the LLM write a program for each instance, while LLMCO trains the LLM to write the solution itself.
\subsection{Protocol}
All three baselines follow Definition~\ref{def:pcondco}: they know the objective and the hard constraints of the base problem and observe the instance and the condition sentence, verbatim. They do not receive the condition type, its parameters, the label, or its cost. Nodes carry the identifiers that the sentence uses; the zero-shot PCond-TSP files have no identifiers, so their nodes are numbered $1,\dots,N$. Each instance is solved once, without best-of-$k$ selection or a fallback to the label. We score only the final solution, once, with the same evaluator as DROVER, and compute its cost from the instance. A missing solution, a structural feasibility violation, and a preference violation all count as a failure with a penalized gap of 100. The only use of our preference checker outside this scoring is the RL reward of LLMCO during training, described below. ParseLLM and AFL use Gemma-4-26B-A4B-it (Gemma-4-26B-MoE)~\citep{gemmateam2026gemma4} with FP8 weights, served by vLLM with lossless speculative decoding and Gemma's recommended sampling (temperature 1, top-$p$ 0.95, top-$k$ 64).

\lstdefinestyle{prompt}{basicstyle=\scriptsize\ttfamily, columns=fullflexible, keepspaces=true, upquote=true,
    breaklines=true, breakatwhitespace=true, breakindent=0pt, numbers=none, showstringspaces=false,
    xleftmargin=4.4pt, xrightmargin=4.4pt, framesep=4pt, frame=single, framerule=0.4pt,
    rulecolor=\color{gray!60}, backgroundcolor=\color{gray!6}, aboveskip=2pt, belowskip=2pt,
    moredelim=[s][\color{blue!70!black}]{\{}{\}}, escapeinside={(*}{*)}}
\newcommand{\ph}[1]{\textcolor{blue!70!black}{\texttt{\{#1\}}}}
\newcommand{\promptlabel}[1]{\par\noindent{\footnotesize\textit{#1}}\par}
\begin{figure*}[!t]
\promptlabel{System message}
\begin{lstlisting}[style=prompt]
You are an expert in combinatorial optimization who writes correct and efficient Python programs for optimization solvers.
\end{lstlisting}
\promptlabel{User message}
\begin{lstlisting}[style=prompt]
The Python program below solves the {name} with {solver}. It reads one instance from a JSON file and prints the best solution it finds.

The base program:

```python
{code}
```

The complete interface of {solver}, every public name of the installed version, listed mechanically:

{reference}

A user adds this requirement, in natural language:

"{sentence}"

Modify the program so that the solution it prints satisfies the requirement and, among such solutions, is as good as possible ({objective}).

This instance has {summary}. The requirement names {kind} by their ids in the instance file{depot}.

Rules:
1. The requirement exists only as the sentence above, and nothing will check the solution against it: the program itself has to make its solution satisfy the requirement.
2. The solution must stay a valid {short} solution: {base_rules}.
3. The program is run as `{command}`. Keep this command line, and print the `SOLUTION:` and `SOLVE_SECONDS:` lines in the same format as the base program.
4. All solving must finish within --time_limit seconds, which can be well under one second.
5. Use only the Python standard library, numpy and the packages the base program imports.
6. Reply with the complete program in one ```python code block.
\end{lstlisting}
\caption{Prompt template of ParseLLM. The system message is fixed. In the user message, \ph{sentence} is the condition sentence, verbatim, and the other placeholders take the values of the problem in Table~\ref{tab:two_stage_values}; \ph{code} is the base program and \ph{reference} the interface of its solver.}
\label{fig:two_stage_prompt}
\end{figure*}
\begin{table*}[tp]
\caption{Values of the placeholders in Fig.~\ref{fig:two_stage_prompt}. Typewriter text is inserted verbatim. $N$, $D$, $Q$, and $|E|$ are the number of nodes or customers, the total demand, the vehicle capacity, and the number of edges of the instance.}
\label{tab:two_stage_values}
\centering
\setlength{\tabcolsep}{4pt}
{\footnotesize
\begin{tabular}{@{}l >{\raggedright\arraybackslash}p{4.4cm} >{\raggedright\arraybackslash}p{5.6cm} >{\raggedright\arraybackslash}p{4.4cm}@{}}
\toprule
\textbf{Placeholder} & \textbf{PCond-TSP} & \textbf{PCond-CVRP} & \textbf{PCond-MIS} \\
\midrule
\ph{name} & \texttt{travelling salesman problem (TSP)} & \texttt{capacitated vehicle routing problem (CVRP)} & \texttt{maximum independent set problem (MIS)} \\
\ph{solver} & \texttt{LKH-3} & \texttt{the OR-Tools routing library} & \texttt{Gurobi} \\
\ph{short} & \texttt{TSP} & \texttt{CVRP} & \texttt{MIS} \\
\ph{objective} & \texttt{a shorter tour is better} & \texttt{a shorter total length of all routes is better} & \texttt{more selected nodes is better} \\
\ph{summary} & \texttt{$N$ nodes} & \texttt{$N$ customers with a total demand of $D$, and vehicles of capacity $Q$} & \texttt{$N$ nodes and $|E|$ edges} \\
\ph{kind} & \texttt{nodes} & \texttt{customers} & \texttt{nodes} \\
\ph{depot} & empty & a space, then \texttt{(the depot has id 0)} & empty \\
\ph{base\_rules} & \texttt{a tour that visits every node exactly once} & \texttt{routes that start and end at the depot, serve every customer exactly once and carry at most the vehicle capacity each} & \texttt{a set of nodes of which no two are joined by an edge} \\
\ph{command} & \texttt{python program.py -{}-instance instance.json -{}-time\_limit SECONDS} & \texttt{python program.py -{}-instance instance.json -{}-time\_limit SECONDS} & \texttt{python program.py -{}-instance instance.json -{}-time\_limit SECONDS -{}-threads K} \\
\ph{code} & LKH base program (89 lines) & OR-Tools base program (76 lines) & Gurobi base program (47 lines) \\
\ph{reference} & Every keyword of the problem and parameter files of LKH-3.0.13 (190 lines) & Every public name of the OR-Tools 9.15 routing classes that the base program reaches, its search-parameter fields, and its strategy values (172 lines) & Every public name of Model, Var, and LinExpr, and every function, constant, and parameter of gurobipy 13.0.2 (86 lines) \\
\bottomrule
\end{tabular}
}
\end{table*}
\begin{figure*}[tp]
\promptlabel{Repair message}
\begin{lstlisting}[style=prompt]
Running this program on the instance with --time_limit {time_limit} failed: {error}

Fix the program. The rules above still apply. Reply with the complete program in one ```python code block.
\end{lstlisting}
\promptlabel{Values of \ph{error}}
\begin{lstlisting}[style=prompt, breakindent=1.5em]
(*\textrm{\textit{Crash.}}*) the program stopped with an error (exit code {exit_code}):
  {last 3,000 characters of stderr}
(*\textrm{\textit{Timeout.}}*) the program did not finish within {timeout} seconds although --time_limit was {time_limit}, so it was stopped. All solving must end within --time_limit.
(*\textrm{\textit{No solution line.}}*) the program printed no `SOLUTION:` line. End of the program's output:
  {last 1,500 characters of stdout}
(*\textrm{\textit{Unreadable solution line.}}*) the `SOLUTION:` line is not valid JSON ({json_error}): {line} End of the program's output:
  {last 1,500 characters of stdout}
(*\textrm{\textit{No solution.}}*) the program printed `SOLUTION: null`: it found no solution within --time_limit {time_limit}.
(*\textrm{\textit{Invalid solution.}}*) the printed solution is not a valid solution: {violation}, where {violation} is one of
  TSP   SOLUTION must be a list of node ids.
        the tour contains ids that are not nodes of the instance: {ids}.
        the tour must visit every node exactly once, but it visits {ids} more than once and does not visit {ids}.
  CVRP  SOLUTION must be a list of routes, each a list of customer ids.
        the routes contain ids that are not customers of the instance: {ids}.
        every customer must be served exactly once, but the routes serve {ids} more than once and do not serve {ids}.
        {k} route(s) exceed the vehicle capacity {Q}, e.g. route {route} with total demand {load}.
  MIS   SOLUTION must be a list of node ids.
        the selection contains ids that are not nodes of the instance: {ids}.
        selected nodes must not share an edge, but {k} edge(s) join two selected nodes, e.g. {u}-{v}.
\end{lstlisting}
\caption{Repair message of ParseLLM. After a failed run, the LLM receives the base prompt (Fig.~\ref{fig:two_stage_prompt}), its last reply, and this message, at most 2 times. \ph{error} is the text of the failure; a structurally feasible solution that violates the preference produces no repair. \ph{timeout} is twice the limit plus a margin; a part of a violation text that does not apply is left out.}
\label{fig:two_stage_repair}
\end{figure*}
\subsection{ParseLLM}
ParseLLM is our own baseline: an LLM writes the preference as constraints into a program, and the solver of that program finds the solution. In the first stage, the LLM receives the same prompt template for every problem (Fig.~\ref{fig:two_stage_prompt}), holding a base program, the complete interface of its solver, the instance size, and the sentence; Table~\ref{tab:two_stage_values} lists the values that fill it for each problem. The base program solves the plain problem with the solver of our label generation, i.e., LKH~\citep{helsgaunEffectiveImplementationLin2000} for TSP, OR-Tools~\citep{ortools_routing} for CVRP, and Gurobi~\citep{gurobi} for MIS, and contains no constraint code. Its solver settings match those used for label generation, except for the time limit. We list the interface of the solver, with every public name or keyword, since a hand-written list of capabilities would reveal which features suit our conditions. The prompt asks for the complete modified program and states that nothing will check the solution against the requirement. Thinking is on, with at most 30,000 tokens per reply.

We run each program once on its instance with a 10s limit. A crash, a timeout, a missing solution, or a structural feasibility violation returns to the LLM with the message in Fig.~\ref{fig:two_stage_repair}, at most 2 times. A violation of the preference does not, since the solver has no membership oracle for $\Omega_c(G)$, so a program that misreads the sentence remains final. In the second stage, the final program solves the instance with the same limit, on one dedicated core for LKH and OR-Tools and on four threads for Gurobi. Without repairs, the overall SR drops from 0.61--0.64 to 0.58--0.61 on PCond-TSP, from 0.21--0.26 to 0.19--0.24 on zero-shot PCond-TSP, from 0.61--0.65 to 0.41--0.42 on PCond-CVRP, and from 0.95--0.96 to 0.92--0.93 on PCond-MIS.
\subsection{AFL}
AFL~\citep{DBLP:conf/iclr/ZhangCZZO26} lets generation, judgment, revision, and error-analysis agents write a VRP solver from an instance file. The agents first write a problem description with a list of constraints, and then eight functions, one at a time: read, distance, cost, initial, destroy, insert, validate, and main. The judgment agent checks the description against the file, as well as each function and the complete program. AFL then runs the program, and the error-analysis agent explains any error for a revision of the code. The resulting solver is a destroy-insert heuristic with simulated-annealing acceptance over $T$ steps; we report $T=2000$.

AFL has no input for a natural-language constraint and reuses its code per problem type. Since our preference changes per instance, we turn this reuse off and run the complete pipeline once per instance. The instance file holds the coordinates, demands, capacity, and node identifiers, with the sentence as one \texttt{PREFERENCE} line. We add prompt lines stating that this line is a hard requirement, that its parameters are read from its text, and that the search steps must keep it; no line states which kind of preference an instance has. AFL's LLM-written validation and its judgment agents stay, since they are the method's own reading of the sentence and not our checker. Gemma-4-26B-A4B-it replaces GPT-4.1.

\subsection{LLMCO}
LLMCO~\citep{jiangLargeLanguageModels2025a} trains an LLM to write the solution directly, without a solver or generated code: supervised fine-tuning, followed by feasibility-and-optimality-aware RL (FOARL). We retrain it on our data with its recipe, using Gemma-4-E2B, the base version of our text encoder, instead of Qwen2.5-7B. We keep its text format, i.e., integer coordinates, the two nearest neighbors of each node with their distances, demands and capacity for CVRP, and the edge list for MIS. We add the sentence to the instruction as ``Additional requirement: \ldots'' and use our labels as targets. PCond-TSP and PCond-CVRP each have one model, trained on 250k instances at $N=50$ and 250k at $N=100$, in our 80/20 conditional/unconditional mixture.

Supervised fine-tuning trains LoRA adapters ($r=\alpha=64$) with AdamW for one epoch, using a learning rate of $2\times10^{-4}$ and 16 sequences per step. FOARL continues from this model for 400 steps with a learning rate of $10^{-6}$, on 3,200 training prompts not used before, with 8 prompts per step and 8 sampled answers per prompt. Its reward is the sum of a structural feasibility term and an optimality term. The original optimality term, $\max(0,1/(1+g))$ with $g$ the gap to the label, ignores the preference, so an answer that drops the preference, which is usually shorter than the label, scores above 1. We therefore replace it with $1/(1+\mathrm{Gap}/100)$, where $\mathrm{Gap}$ is the penalized gap of the answer: its gap to the label if it is preference-feasible (i.e., structurally feasible and satisfies the preference), and 100 otherwise. An answer that does not parse receives 0. This reward requires our preference checker for every sampled answer, so LLMCO has a membership oracle for $\Omega_c(G)$ during training, which DROVER never receives. We report this model for PCond-TSP and PCond-CVRP with $N=50$ and $N=100$, as LLMCO could not find structurally feasible solutions at larger instance sizes and for MIS.

At test time, LLMCO writes one greedy answer per instance, and generation stops at 1.5 times the length of the longest label answer in the test file, plus 32 tokens. The models are not trained beyond $N=100$, and we run the larger sizes on a subset only: 16 instances per condition at TSP $N=500$ and CVRP $N=200$, and 3 instances at TSP $N=1000$ and CVRP $N=500$. None of these answers is structurally feasible. 
\section{Hyperparameters \& Datasets}\label{app:hyperparameters}
\subsection{Hardware}
All models are trained on two H100 GPUs, with 384GB of RAM and an AMD EPYC 9334 CPU @ 2.7GHz. All test evaluations are performed on a single A100 GPU, with 128GB of RAM and an Intel Xeon Platinum 8360Y @ 2.4GHz.
\subsection{Training Details}
Table~\ref{tab:hyperparams} lists the training set and the hyperparameters of every run. We use the Muon optimizer~\citep{MuonOptimizerHidden} and keep an exponential moving average (EMA) of the weights, with decay $0.9999$, to stabilize training. Optimizer, EMA decay, and the eight attention heads are identical across runs; capacity and schedule follow the problem. PCond-CVRP uses a hidden dimension of 512 and a head dimension of 64, against 256 and 32 for PCond-TSP and PCond-MIS, and PCond-MIS uses 8 encoder and 16 decoder layers, against 16 and 6 elsewhere. The learning rate is $10^{-3}$ except at the two largest PCond-CVRP instance sizes, Uniform-200 and Uniform-500, which use $5\times10^{-4}$; every run trains for 50 epochs except PCond-TSP Uniform-500, which trains for 100, and PCond-MIS RB-[800--1200], which trains for 25.
 
The text encoder $\tau_\phi$ is frozen, so we precompute the embedding of every condition sentence before a run begins and never run the language model during training; the longest run, PCond-CVRP-100, takes roughly $1.5$ days. PCond-TSP-50, PCond-TSP-100, PCond-CVRP-50, and PCond-MIS RB-[200--300] are trained from newly initialized weights. The remaining six runs, PCond-TSP-500, PCond-TSP-1000, PCond-CVRP-100, PCond-CVRP-200, PCond-CVRP-500, and PCond-MIS RB-[800--1200], follow a curriculum: each is initialized from an already trained model instead of from random weights.
\begin{table*}[!t]
\centering
\setlength{\tabcolsep}{2pt}
\caption{Training sets and hyperparameters used by DROVER. The training set is always 80\% conditional examples and 20\% unconditional.}
\label{tab:hyperparams}
{\small
\begin{tabular}{llrrrrrrrrrr}
\toprule
\thead{Problem} & \thead{Data} & \thead{Data\\Size} & \thead{Batch\\Size} & \thead{Epochs}
& \thead{Learning\\Rate} & \thead{Hidden\\Dimension} & \thead{Head\\Dimension}
& \thead{Encoder\\Layers} & \thead{Decoder\\Layers} & \thead{Attention\\Heads}
& \thead{EMA\\Decay} \\
\midrule
PCond-TSP  & Uniform-50  & 3,200k & 2048 & 50  & 1e-3 & 256 & 32 & 16 & 6  & 8 & 0.9999 \\
PCond-TSP  & Uniform-100  & 3,200k & 1024 & 50  & 1e-3 & 256 & 32 & 16 & 6  & 8 & 0.9999 \\
PCond-TSP  & Uniform-500  & 160k   & 256 & 100  & 1e-3 & 256 & 32 & 16 & 6  & 8 & 0.9999 \\
PCond-TSP  & Uniform-1000 & 160k    & 64 & 50  & 1e-3 & 256 & 32 & 16 & 6  & 8 & 0.9999 \\
\midrule
PCond-MIS  & RB-200-300   & 191k & 512  & 50 & 1e-3 & 256 & 32  & 8  & 16 & 8 & 0.9999 \\
PCond-MIS  & RB-800-1200  & 32k   & 64  & 25 & 1e-3 & 256 & 32  & 8  & 16 & 8 & 0.9999 \\
\midrule
PCond-CVRP & Uniform-50   & 2,560k & 1024  & 50  & 1e-3 & 512 & 64  & 16 & 6  & 8 & 0.9999 \\
PCond-CVRP & Uniform-100  & 2,560k   & 1024  & 50  & 1e-3 & 512 & 64  & 16 & 6  & 8 & 0.9999 \\
PCond-CVRP & Uniform-200  & 256k    & 256  & 50  & 5e-4 & 512 & 64  & 16 & 6  & 8 & 0.9999 \\
PCond-CVRP & Uniform-500  & 128k    & 128  & 50  & 5e-4 & 512 & 64  & 16 & 6  & 8 & 0.9999 \\
\bottomrule
\end{tabular}
}
\end{table*}
\subsection{Preference Conditions \& Sentences}
App.~\ref{app:problem-tsp}--\ref{app:problem-mis} define the structurally feasible set $\Omega(G)$ and the objective of each problem. Here we specify only the preference-induced restriction that turns $\Omega(G)$ into the preference-feasible set $\Omega_c(G)$, together with representative language realizations. Every condition type used in training is equally represented within the conditional portion of its dataset (Table~\ref{tab:hyperparams}): PCond-CVRP-50, for example, contains 2,048k conditional examples spread over nine condition types, approximately 228k each. The four held-out conditions listed last for each problem are the exception, as they never appear in training and are used only for zero-shot evaluation.
 
We verbalize each condition type with a rule-based template grammar that admits approximately $3\times10^{9}$ sentences. The largest per-condition subsets, 256k training examples each in PCond-TSP-50 and PCond-TSP-100, therefore cover at most $0.01\%$ of what their grammar can produce, so a test preference is drawn from a far larger sentence space than the model was trained on.
 
For each node we generate an identifier from the largest $|V|$ in the evaluation set, so that the same identifier range is used at every instance size: 0--999 for TSP and 0--1199 for MIS. In CVRP the depot is always node 0 and the customers are indexed 1--500. Condition sentences refer to nodes by these identifiers, which the model aligns with graph nodes through the Fourier encoding of the node identifier.
\subsubsection{PCond-TSP}
\label{app:pcond-tsp-conditions}

This section specifies the language conditions used to construct the PCond-TSP datasets. The condition text is generated by rule-based template grammars that vary lexical choice, sentence structure, punctuation, and the notation used for node sets, sequences, and edges. The examples below are therefore illustrative realizations rather than an exhaustive list.
 
Let $\pi=(\pi_1,\ldots,\pi_n)$ denote a cyclic TSP tour, with $\pi_{n+1}=\pi_1$, and let
\begin{equation}
    E(\pi)=\bigl\{\{\pi_i,\pi_{i+1}\}: i=1,\ldots,n\bigr\}
\end{equation}
be its set of undirected tour edges. A node sequence is \emph{contiguous} when its nodes occupy consecutive positions in the cycle. As the TSP instances are symmetric, traversing a contiguous sequence in reverse represents the same undirected subroute, so sequence conditions are matched up to reversal. A node set forms a \emph{cluster} when all of its nodes occupy one contiguous part of the tour, while their internal order remains unrestricted.

\newenvironment{conditionexamples}
{\par\noindent\textit{Example Sentences.}\begin{list}{\textbullet}{%
    \setlength{\leftmargin}{1.35em}%
    \setlength{\labelsep}{0.45em}%
    \setlength{\itemsep}{0.12em}%
    \setlength{\parsep}{0pt}%
    \setlength{\topsep}{0.2em}%
}\small}
{\end{list}}

We use nine conditions and one additional composite condition. The condition names below follow the terminology used in the main text and result tables.

\paragraph{Or.}
For a designated node $k$ and two candidate neighbors $a$ and $b$, the tour must contain at least one of the edges $\{k,a\}$ and $\{k,b\}$:
\begin{equation}
    \{k,a\}\in E(\pi) \;\lor\; \{k,b\}\in E(\pi).
\end{equation}
This is an at-least-one condition rather than an exclusive choice; both edges may be present.
For the labels, LKH solves the instance without the condition and, if its tour contains neither edge, once more for each candidate edge with that edge fixed; the label is the shortest tour that satisfies the condition.
\begin{conditionexamples}
    \item ``Kindly connect node 7 directly to at least one of nodes 4 and 11.''
    \item ``A valid tour must include at least one of these edges: 7--4 or 7--11. Both candidate edges are allowed if that gives a shorter tour.''
    \item ``Apply an OR constraint requiring node 7 to be adjacent to node 11 or node 4.''
    \item ``The route is acceptable only if node 7 is adjacent to node 4 or node 11. This is an at-least-one constraint, not an exactly-one constraint.''
\end{conditionexamples}

\paragraph{Subtour.}
The specified ordered node sequence must occur as one uninterrupted subroute of the tour. No outside node may be inserted between consecutive elements of the sequence. For a symmetric TSP, the reverse traversal describes the same undirected subroute.
LKH receives the consecutive pairs of the sequence as fixed edges, which every tour it returns contains.
\begin{conditionexamples}
    \item ``Travel through 7, 4, 11, and 18 as a consecutive block.''
    \item ``You must go $7 \rightarrow 4 \rightarrow 11 \rightarrow 18$.''
    \item ``Sequence through the nodes in the given order: 7, then 4, then 11, then 18.''
    \item ``Could you arrange the route to pass through $7 \rightarrow 4 \rightarrow 11 \rightarrow 18$ in order?''
\end{conditionexamples}

\paragraph{Not-Subtour.}
The specified full ordered pattern must not occur as a contiguous subroute. The restriction applies only to the complete pattern: shorter fragments and other permutations of the same nodes remain permitted. In the symmetric TSP, the reverse of the full pattern is excluded as well.
For the labels, LKH first solves the instance without the condition; if its tour contains the pattern, we solve again with slightly perturbed distances and, if needed, with a large penalty on one edge of the pattern, until the tour avoids it.
\begin{conditionexamples}
    \item ``The tour has one forbidden ordered pattern: 2, 9, 8, 4. Other permutations of the same nodes are allowed.''
    \item ``Do not place $(2,9,8,4)$ as one consecutive run. Other orders of these nodes are allowed.''
    \item ``The Hamiltonian cycle must not contain $2 \rightarrow 9 \rightarrow 8 \rightarrow 4$ as a consecutive ordered subsequence.''
    \item ``Please prevent only this full ordered pattern from appearing: 2, then 9, then 8, then 4.''
\end{conditionexamples}

\paragraph{Cluster.}
All listed nodes must appear in one contiguous part of the tour. The nodes may be arranged in any internal order, but no node outside the set may be inserted between them.
For the labels, every edge between a listed and an unlisted node receives a large additive penalty in the distance matrix that LKH minimizes, so that the tour crosses the boundary of the set only twice.
\begin{conditionexamples}
    \item ``Required contiguous group: the group $\{7,4,18,11\}$.''
    \item ``For this TSP instance, the set of nodes $\{11,4,7,18\}$ must appear as one contiguous block.''
    \item ``Plan the route so that the nodes in $\{7,18,11,4\}$ are visited together. The nodes inside the group may appear in any order.''
    \item ``Make sure to keep the set of nodes $[7,18,4,11]$ contiguous. Keep them together, but do not treat the listed order as fixed.''
\end{conditionexamples}

\paragraph{Not-Cluster.}
The listed nodes must be pairwise non-adjacent: no tour edge may have both endpoints in the specified set. Thus, each pair of listed nodes is separated by at least one node outside the set.
Every edge between two listed nodes receives a large additive penalty in the distance matrix, so that LKH avoids these edges.
\begin{conditionexamples}
    \item ``No two of the selected nodes in $\{2,9,14,18\}$ may be adjacent.''
    \item ``The node set $[4,11,16]$ must be pairwise non-adjacent.''
    \item ``Avoid direct edges between any two selected nodes in $\{2,9,14,18\}$.''
    \item ``Every pair of selected nodes in $[2,9,14,18]$ must be separated by at least one other node.''
\end{conditionexamples}

\paragraph{Multi-Cluster.}
The instruction provides $M$ candidate node sets and a threshold $k$. At least $k$ candidates must each form a contiguous cluster:
\begin{equation}
    \sum_{j=1}^{M}\mathbf{1}\!\left\{\mathop{\mathrm{contig}}_{\pi}(S_j)\right\} \geq k.
\end{equation}
The model may satisfy more than $k$ candidates, and the internal order of every satisfied cluster is unrestricted.
For the labels, we draw a random number of at least $k$ candidate sets and give each of them the boundary penalty of Cluster before LKH solves the instance.
\begin{conditionexamples}
    \item ``Candidate clusters: $[22,17,5]$, $[3,12,8]$, and $[14,9,27]$. At least 2 must be contiguous.''
    \item ``The final route must contain at least 2 candidate clusters as uninterrupted blocks: $\{14,27,9\}$; $\{17,5,22\}$; $\{8,12,3\}$.''
    \item ``The available node-group candidates are $\{5,17,22\}$, $\{27,9,14\}$, and $\{8,12,3\}$. Choose any 2 or more and keep each chosen cluster uninterrupted.''
    \item ``Among these 3 candidates, preserve at least 2 as contiguous blocks: $\{22,5,17\}$; $\{14,9,27\}$; $\{12,3,8\}$.''
\end{conditionexamples}

\paragraph{Enforced Edges.}
Every listed unordered node pair must be present as a direct edge in the final tour. For a set of required edges $R$, preference feasibility requires $R\subseteq E(\pi)$.
For the labels, all edges except the required ones receive a large additive penalty in the distance matrix, so that LKH includes the required edges. These are sampled to form disjoint paths, so a tour that contains all of them always exists.
\begin{conditionexamples}
    \item ``Required undirected edges: 3--8; 10--21.''
    \item ``The Hamiltonian cycle must contain these undirected edges: $[3,8]$ and $[10,21]$.''
    \item ``In your generated route, preserve the following required edges: the edge between nodes 3 and 8, and the edge between nodes 10 and 21.''
    \item ``The tour must include all of these edges: the edge between nodes 3 and 8 and the edge between nodes 10 and 21. Either orientation is acceptable for each pair.''
\end{conditionexamples}

\paragraph{Forbidden Edges.}
None of the listed unordered node pairs may occur as a direct tour edge. For a set of forbidden edges $F$, preference feasibility requires $F\cap E(\pi)=\emptyset$. The nodes themselves remain part of the tour; only their direct adjacency is forbidden.
Each forbidden edge receives a prohibitively large cost in the distance matrix that LKH minimizes.
\begin{conditionexamples}
    \item ``Forbidden undirected edges: 3--8; 10--21.''
    \item ``Build the tour without the following edges: the edge between nodes 3 and 8; the edge between nodes 10 and 21.''
    \item ``A valid tour must not contain any of these edges: the direct edge between nodes 3 and 8; the direct edge between nodes 10 and 21. Either orientation of each listed edge is forbidden.''
    \item ``Lay out the route so that every listed pair is separated by at least one stop: the node pair 3 and 8; the node pair 10 and 21.''
\end{conditionexamples}

\paragraph{Subset Between.}
Given endpoints $a$ and $b$ and a node set $S$, one of the two cyclic segments between $a$ and $b$ must contain exactly the nodes in $S$, and no others. The order of the nodes in $S$ along this segment is arbitrary.
For the labels, every edge between a listed node and a node outside the listed set and the endpoints receives a large additive penalty, as does the edge between the two endpoints. Each LKH tour is checked, and the instance is solved again with slightly perturbed distances until one segment contains exactly the listed nodes.
\begin{conditionexamples}
    \item ``Exactly $\{5,9,13\}$ must lie between node 2 and node 18. The order inside that segment is arbitrary.''
    \item ``The segment between node 7 and node 21 must contain exactly nodes 5 and 13. The order inside that segment is arbitrary.''
    \item ``Place exactly $[4,11,16]$ on one side of the tour between node 3 and node 24. The order inside that segment is arbitrary.''
    \item ``One segment from node 6 to node 19 must contain exactly $\{8,12,17\}$. The order inside that segment is arbitrary.''
\end{conditionexamples}

\paragraph{Composite.}
The Composite condition is a conjunction of two primitive preferences: both component conditions must hold in the same tour. The generator samples compatible pairs from Cluster and Not-Cluster; Cluster and Forbidden Edges; Not-Cluster and Forbidden Edges; Subset Between and Not-Cluster; Not-Subtour and Cluster; Not-Subtour and Forbidden Edges; Subset Between and Forbidden Edges; Subset Between and Cluster; Not-Subtour and Not-Cluster; Not-Subtour and Subset Between; Forbidden and Enforced Edges; Cluster and Enforced Edges; and Multi-Cluster and Forbidden Edges.
The penalties of both components are added to one distance matrix, and a Not-Subtour component is enforced by checking, as above. Every tour is checked against both components and solved again with perturbed distances if one of them fails.
\begin{conditionexamples}
    \item ``Satisfy both constraints: first, visit nodes 4, 11, and 7 as one uninterrupted group; second, no direct tour edge may connect two nodes from $\{2,14,9,18\}$.''
    \item ``Satisfy both constraints: first, exactly $[13,9,5]$ must lie between node 2 and node 18; second, no direct tour edge may connect two nodes from $\{11,16,4\}$.''
    \item ``Satisfy both constraints: first, none of the listed pairs may be adjacent: the edge between nodes 3 and 8 and the edge between nodes 10 and 21; second, the tour must include the edges between nodes 5 and 17 and between nodes 12 and 29.''
    \item ``The route must meet two requirements: the sequence $2 \rightarrow 9 \rightarrow 8 \rightarrow 4$ must not appear consecutively; and $\{18,7,11\}$ must stay together in the tour.''
\end{conditionexamples}

The following conditions are withheld from training and evaluate whether the model can compose familiar edge-, sequence-, counting-, and logical operators into unseen preference structures.

\paragraph{Edge-2CNF.}
The instruction consists of multiple clauses, each of which is a disjunction over candidate edges. Every clause must be satisfied, while an individual clause is satisfied when at least one of its edges appears in the tour. For two clauses, the logical form is
\begin{equation}
    (e_1\lor e_2)\land(e_3\lor e_4).
\end{equation}
For the labels, LKH solves one instance per combination of one edge from each clause, with these edges fixed, and the label is the shortest of these tours.
\begin{conditionexamples}
    \item ``The tour must satisfy either $(3,18)$ or $(7,26)$, and either $(11,34)$ or $(15,42)$.''
    \item ``Every condition must hold: (either 3--18 or 7--26) and (either 11--34 or 15--42).''
    \item ``Could you satisfy (either $(3,18)$ or $(7,26)$), and (either $(11,34)$ or $(15,42)$)?''
    \item ``All of the following must be satisfied at once: (at least one of $(3,18)$ and $(7,26)$) and (at least one of $(11,34)$ and $(15,42)$).''
\end{conditionexamples}

\paragraph{Disjunctive Subtour.}
The tour must contain at least one of two candidate contiguous ordered subtours. Either candidate is sufficient, and both may appear. As above, each subroute is considered up to reversal for the undirected TSP.
The label is the shortest tour that satisfies the condition among the tour without the condition and one LKH tour per candidate subtour, solved with the consecutive pairs of that subtour fixed.
\begin{conditionexamples}
    \item ``The route must contain the consecutive segment $3 \rightarrow 7 \rightarrow 2$ or the consecutive segment $9 \rightarrow 1 \rightarrow 12$.''
    \item ``A valid tour must include at least one of these ordered runs: 9, then 1, then 12 or 3, then 7, then 2.''
    \item ``The solution must contain at least one of these consecutive segments: 9--1--12 or 3--7--2. This is an at-least-one constraint, not an exactly-one constraint.''
    \item ``Can you make the tour include at least one of these consecutive segments: 3, 7, and 2 or 9, 1, and 12? Both segments are allowed if that gives a shorter tour.''
\end{conditionexamples}

\paragraph{K-of-M Edges.}
Given $M$ candidate undirected edges, the tour must contain at least $K$ of them. If $C$ denotes the candidate edge set, preference feasibility requires
\begin{equation}
    \left|E(\pi)\cap C\right| \geq K.
\end{equation}
This generalizes the trained Or condition from one-of-two edges to a counting condition over a larger candidate set.
For the labels, LKH solves one instance per subset of $K$ candidate edges, with these edges fixed, and the label is the shortest of these tours.
\begin{conditionexamples}
    \item ``Include at least 2 of the following edges: $(3,18)$; $(7,26)$; $(11,34)$.''
    \item ``The route needs to use at least 2 of these 3 edges: 3--18; 7--26; 11--34.''
    \item ``Out of the edges $(3,18)$, $(7,26)$, and $(11,34)$, use at least 2.''
    \item ``Can you plan the route so that at least 2 of $(3,18)$, $(7,26)$, and $(11,34)$ are traversed?''
\end{conditionexamples}

\paragraph{Disjunctive Edge Bundles.}
The instruction provides multiple bundles of edges. A bundle is satisfied only when all edges in that bundle occur, and the overall condition requires at least one complete bundle. For two two-edge bundles, the logical form is
\begin{equation}
    (e_1\land e_2)\lor(e_3\land e_4).
\end{equation}
This differs from Edge-2CNF, which applies OR within each clause and AND across clauses.
For the labels, LKH solves one instance per bundle, with all edges of that bundle fixed, and the label is the shortest of these tours.
\begin{conditionexamples}
    \item ``Include both $(3,18)$ and $(7,26)$, or else both $(11,34)$ and $(15,42)$.''
    \item ``The tour must realize both 3--18 and 7--26, or else both 11--34 and 15--42.''
    \item ``Include at least one of these two groups in full: (both $(3,18)$ and $(7,26)$); (both $(11,34)$ and $(15,42)$).''
    \item ``Can you plan a route that includes either both $(3,18)$ and $(7,26)$ or both $(11,34)$ and $(15,42)$?''
\end{conditionexamples}

\subsubsection{PCond-CVRP}
\label{app:pcond-cvrp-conditions}

This section specifies the language conditions used to construct the PCond-CVRP datasets. As for PCond-TSP, each condition is expressed through a rule-based template grammar that varies lexical choice, sentence structure, punctuation, and the notation used for customers, routes, and edges. The examples below are again illustrative realizations, not an exhaustive list.

Let a structurally feasible CVRP solution be a collection of active vehicle routes
\begin{equation}
    \mathcal{R}(\pi)=\{R_1,\ldots,R_M\},
    \qquad
    R_j=(0,v_{j,1},\ldots,v_{j,\ell_j},0),
\end{equation}
where customer index~0 denotes the depot and every non-depot customer occurs in exactly one route. We write $\rho(v)$ for the route containing customer $v$, and define the set of customer--customer edges as
{\small\begin{equation}
    E_{\mathrm{cust}}(\pi)
    =
    \bigl\{\{v_{j,i},v_{j,i+1}\}: j=1,\ldots,M,\ i=1,\ldots,\ell_j-1\bigr\}.
\end{equation}}
Thus, depot-touching edges are excluded from the adjacency conditions below. A sequence is \emph{contiguous} when its customers occupy consecutive positions within one vehicle route. Edge costs are symmetric as in TSP, so adjacency conditions treat customer--customer edges as undirected, whereas ordered conditions (Subtour, First Visit, Last Visit) respect route traversal direction.

\paragraph{Or.}
For an anchor customer $k$ and two candidate neighbors $a$ and $b$, at least one of the two corresponding customer--customer edges must occur within a vehicle route:
\begin{equation}
    \{k,a\}\in E_{\mathrm{cust}}(\pi)
    \;\lor\;
    \{k,b\}\in E_{\mathrm{cust}}(\pi).
\end{equation}
This is an at-least-one condition rather than an exclusive choice: both adjacencies may be present. An adjacency between the anchor and the depot does not satisfy the condition.
For the labels, OR-Tools selects one fixed candidate disjunct and enforces that edge as a fixed successor relation.
\begin{conditionexamples}
    \item ``OR adjacency requirement: customer 7 must be adjacent to at least one of customers 11 and 4 within its route. This is an at-least-one constraint, not exactly-one.''
    \item ``Please include at least one of these consecutive route pairs: 7--11 or 7--4. The plan may use either option, or both.''
    \item ``Reject any plan where customer 7 is adjacent to neither customer 4 nor customer 11.''
    \item ``Can you make customer 7 adjacent to at least one of customers 4 and 11 within its delivery run?''
\end{conditionexamples}

\paragraph{Subtour.}
The specified customer sequence must occur consecutively and in the given order within one vehicle route. In particular, for a sequence $(c_1,\ldots,c_q)$, some route must contain the directed chain $c_1\rightarrow c_2\rightarrow\cdots\rightarrow c_q$, with no intervening customers. 
OR-Tools fixes the successor of every customer in the sequence to the next one, which places the sequence on one route in the given order.
\begin{conditionexamples}
    \item ``Have one delivery leg move through 7, then 4, then 11, then 18 without any interruptions.''
    \item ``On one courier's route, follow $7 \rightarrow 4 \rightarrow 11 \rightarrow 18$ as a consecutive sub-path.''
    \item ``A valid plan contains 7, 4, 11, and 18 as a consecutive ordered block on some delivery trip.''
    \item ``Work through the nodes in the prescribed order on one trip: 7, then 4, then 11, then 18.''
\end{conditionexamples}

\paragraph{Enforced Edges.}
Every listed unordered customer pair must occur as a direct customer--customer edge within some vehicle route. Different required edges may appear on the same route or on different routes. For a required edge set $E^{+}$, preference feasibility requires
\begin{equation}
    E^{+}\subseteq E_{\mathrm{cust}}(\pi).
\end{equation}
Either traversal direction is permitted, but a depot-separated pair does not count as an edge.
OR-Tools fixes each required edge as a successor relation, in a randomly drawn direction.
\begin{conditionexamples}
    \item ``Kindly include the following required intra-route edges: the route edge between customers 3 and 8; the route edge between customers 10 and 21.''
    \item ``In your generated routes, preserve the following required intra-route edges: the edge between customers 3 and 8, and the edge between customers 10 and 21.''
    \item ``The solution must serve each listed pair back-to-back on some vehicle's route: customer 3 with customer 8; customer 10 with customer 21.''
    \item ``For this CVRP instance, place the endpoints of every listed pair next to each other within a route: the customer pair 3 and 8; the customer pair 10 and 21. Either orientation is acceptable for each pair.''
\end{conditionexamples}

\paragraph{Forbidden Edges.}
None of the listed unordered customer pairs may occur consecutively within a single vehicle route. For a forbidden edge set $E^{-}$, preference feasibility requires
\begin{equation}
    E^{-}\cap E_{\mathrm{cust}}(\pi)=\emptyset.
\end{equation}
The customers may still be served by the same vehicle as long as they are not adjacent, and they automatically do not share an edge when assigned to different routes.
Both directions of each forbidden pair receive a prohibitive arc cost in OR-Tools.
\begin{conditionexamples}
    \item ``For this CVRP instance, no listed pair may appear as consecutive stops on the same route: customer numbers 3 and 8; customer numbers 10 and 21. The constraints are undirected.''
    \item ``Please route around all of these direct connections: the edge between customers 3 and 8; the edge between customers 10 and 21.''
    \item ``Forbidden adjacencies within a route: 3--8, and 10--21. Each listed pair just must not be consecutive within one route.''
    \item ``Do not make any listed pair consecutive on the same route: customers 3 and 8; customers 10 and 21.''
\end{conditionexamples}

\paragraph{Same Route.}
All listed customers must be assigned to one common vehicle route:
\begin{equation}
    \rho(c_1)=\rho(c_2)=\cdots=\rho(c_q).
\end{equation}
The condition constrains only vehicle assignment. It imposes no ordering, adjacency, or contiguity requirement within the shared route.
OR-Tools enforces the condition as a soft constraint with a large penalty for every additional vehicle that serves the listed customers, and samples whose route plan still splits them are discarded.
\begin{conditionexamples}
    \item ``Build the route plan so the group of customers 3, 8, and 12 stays on one vehicle.''
    \item ``There is one same-vehicle group: $[3,8,12]$. No ordering or adjacency is required.''
    \item ``Kindly keep each of $\{3,8,12\}$ on the same trip.''
    \item ``The solution is valid only when the set $[3,8,12]$ are all on the same courier. This is purely a same-vehicle grouping, not an ordering rule.''
\end{conditionexamples}

\paragraph{Different Routes.}
The listed customers must be assigned pairwise to different vehicle routes:
\begin{equation}
    \rho(c_i)\neq\rho(c_j)
    \qquad
    \text{for all }i\neq j.
\end{equation}
This is an unordered all-different assignment condition and does not specify which vehicle serves a customer or where that customer appears within its route.
\begin{conditionexamples}
    \item ``For this CVRP instance, no single vehicle may serve more than one of customers 3, 8, and 12.''
    \item ``Pairwise-distinct vehicle requirement: customers 3, 8, and 12.''
    \item ``The routing is acceptable only if no two of stops 3, 8, 12 share a delivery run. This is an unordered all-different assignment requirement.''
    \item ``Can the routing give every one of stops 3, 8, and 12 its own route?''
\end{conditionexamples}

\paragraph{Maximal Routes.}
The complete solution may use at most $K$ active vehicle routes:
\begin{equation}
    |\mathcal{R}(\pi)|\leq K.
\end{equation}
The condition is an upper bound rather than an exact fleet-size requirement; using fewer than $K$ vehicles is permitted. The term \emph{Maximal Routes} follows the naming in the main text and denotes the maximum permitted number of routes.
\begin{conditionexamples}
    \item ``Limit the fleet to no more than 4 delivery trucks.''
    \item ``In your solution, the dispatch is valid only if the fleet stays at 4 trucks at most.''
    \item ``Please use a maximum of 4 trucks.''
    \item ``Work out a delivery plan that uses at most four routes.''
\end{conditionexamples}

\paragraph{First Visit.}
A designated customer $x$ must be the first customer visited on its assigned route, immediately after that vehicle leaves the depot. Equivalently, for the unique route $R_j=(0,v_{j,1},\ldots,0)$ containing $x$, the condition requires $v_{j,1}=x$.
Every arc into $x$ from another customer receives a prohibitive cost, so OR-Tools can reach $x$ only directly from the depot.
\begin{conditionexamples}
    \item ``It is required that customer 7 is the first stop on its route.''
    \item ``Constraint specification: customer 7 is the immediate successor of the depot on its route. The depot itself does not count as a stop here.''
    \item ``Would it work to send the vehicle from the depot straight to customer 7?''
    \item ``For the fleet's itinerary, enforce predecessor(7) = depot in the route assignment.''
\end{conditionexamples}

\paragraph{Last Visit.}
A designated customer $x$ must be the final customer visited on its assigned route, immediately before that vehicle returns to the depot. Equivalently, for the unique route $R_j=(0,\ldots,v_{j,\ell_j},0)$ containing $x$, the condition requires $v_{j,\ell_j}=x$.
Every arc from $x$ to another customer receives a prohibitive cost, so the vehicle must return to the depot directly after $x$.
\begin{conditionexamples}
    \item ``It is required that customer 7 is the last stop on its route.''
    \item ``Constraint specification: customer 7 is the immediate predecessor of the depot on its route. The return to the depot does not count as a stop here.''
    \item ``Would it work to send the vehicle back to the depot straight from customer 7?''
    \item ``For the fleet's itinerary, enforce successor(7) = depot in the route assignment.''
\end{conditionexamples}

The following conditions are withheld from training and evaluate whether the model can combine trained edge and vehicle conditions into unseen disjunctions: K-of-M Edges and Edge-Or are disjunctions over Enforced Edges, and Vehicle-Or and Group-Or over Same Route.

\paragraph{K-of-M Edges.}
Given a set $C$ of $M=3$ candidate customer pairs, at least $K=2$ of them must occur as customer--customer edges within the routes:
\begin{equation}
    \left|E_{\mathrm{cust}}(\pi)\cap C\right| \geq K.
\end{equation}
As for Enforced Edges, either traversal direction is permitted, and a depot-separated pair does not count. This is the CVRP counterpart of the PCond-TSP condition of the same name.
For the labels, OR-Tools solves one instance per pair of candidate edges, with each edge of the pair contracted into a single stop that the vehicle traverses in either direction; the label is the cheapest of these route plans.
\begin{conditionexamples}
    \item ``When planning the deliveries, use at least two of these three edges in the routes: 40-102, 95-57, 409-73.''
    \item ``Pick any two of 39-173, 417-416 and 169-36 and include them as consecutive pairs within routes.''
    \item ``For the dispatch, out of 446-227, 24-260 and 40-265, the routes must contain no fewer than 2.''
    \item ``The plan is valid only if a minimum of 2 of these connections join consecutive customers: the connection 117-49, the connection 65-130, the connection 81-110.''
\end{conditionexamples}

\paragraph{Edge-Or.}
Given three candidate customer pairs $e_1$, $e_2$, and $e_3$, at least one of them must occur as a customer--customer edge:
\begin{equation}
    e_1\in E_{\mathrm{cust}}(\pi)
    \;\lor\;
    e_2\in E_{\mathrm{cust}}(\pi)
    \;\lor\;
    e_3\in E_{\mathrm{cust}}(\pi).
\end{equation}
Unlike the trained Or condition, the candidate edges need not share a customer.
For the labels, OR-Tools solves one instance per candidate edge, contracted as for K-of-M Edges, and the label is the cheapest of these route plans.
\begin{conditionexamples}
    \item ``In the route plan, include 100-57, 147-452 or 258-153; one of them is enough.''
    \item ``Use at least one of 155-170, 42-354 and 52-45 as a consecutive pair within a route.''
    \item ``When planning the deliveries, the routes must contain (54, 23), (383, 42) or (471, 204).''
    \item ``For the dispatch, include the edge between nodes 282 and 235, the edge between nodes 279 and 93 or the edge between nodes 77 and 209; one of them is enough.''
\end{conditionexamples}

\paragraph{Vehicle-Or.}
For an anchor customer $k$ and two candidate customers $a$ and $b$, the anchor must share a vehicle route with at least one of the candidates:
\begin{equation}
    \rho(k)=\rho(a)
    \;\lor\;
    \rho(k)=\rho(b).
\end{equation}
As for Same Route, the condition constrains only vehicle assignment, not order or adjacency.
For the labels, OR-Tools solves one instance per candidate with the same-vehicle constraint of Same Route, and the label is the cheapest route plan that satisfies the condition.
\begin{conditionexamples}
    \item ``For the dispatch, make sure the van that serves 161 also serves 106 or 72.''
    \item ``In the route plan, stop 46 should ride together with 9, or else with 391.''
    \item ``At least one of nodes 85 and 330 must be on the same route as 167.''
    \item ``Put 38 on the same truck as 1 or as 133; either one is enough.''
\end{conditionexamples}

\paragraph{Group-Or.}
Given two customer pairs $\{a,b\}$ and $\{c,d\}$, at least one of the pairs must be served by a single vehicle:
\begin{equation}
    \rho(a)=\rho(b)
    \;\lor\;
    \rho(c)=\rho(d).
\end{equation}
For the labels, OR-Tools solves one instance per pair with the same-vehicle constraint of Same Route, and the label is the cheapest route plan that satisfies the condition.
\begin{conditionexamples}
    \item ``For this instance, at least one of these pairs must share a route: (7, 24) or (465, 188).''
    \item ``One of two groups of stops has to ride together on a single truck: \{33, 372\} or \{235, 64\}.''
    \item ``For the dispatch, either stops 136 and 317 ride on the same van, or stops 406 and 89 do.''
    \item ``The plan must keep 243 together with 225 on one route, or 27 together with 52.''
\end{conditionexamples}
\subsubsection{PCond-MIS}
\label{app:pcond-mis-conditions}
This section specifies the seven training conditions and the four held-out conditions of PCond-MIS. Each condition is expressed through a rule-based template grammar that varies sentence structure, lexical choices, punctuation, and the notation used to identify nodes or node groups. The sentences below are representative realizations of these grammars rather than an exhaustive list of possible instructions.

Let an MIS instance be an undirected graph $G=(V,E)$, and let $S\subseteq V$ denote the selected node set. Irrespective of the language condition, $S$ must be independent,
\begin{equation}
    \{u,v\}\in E
    \quad\Longrightarrow\quad
    \lnot(u\in S \land v\in S),
\end{equation}
and the objective is to maximize $|S|$ among the independent sets satisfying the specified preference. The conditions below therefore restrict which independent sets are preference-feasible without changing the underlying maximization objective.

\paragraph{Disjunctive.}
The instruction specifies several disjoint candidate regions $N_1,\ldots,N_m$. The selected independent set must be drawn entirely from one admissible region. In the evaluated open-region formulation, the named regions do not necessarily cover $V$: the unlisted remainder
\begin{equation}
    L = V\setminus\bigcup_{j=1}^{m}N_j
\end{equation}
is an additional admissible option. Hence, preference feasibility requires
\begin{equation}
    S\subseteq R
    \qquad
    \text{for some }R\in\{N_1,\ldots,N_m,L\}.
\end{equation}
The language may refer to $L$ generically as another unlisted group or remaining region. Nodes from different regions may not be mixed in one solution.
For the labels, Gurobi solves the MIS separately on the subgraph of each region, including $L$, and the largest of these independent sets is the label.
\begin{conditionexamples}
    \item ``Keep the independent set within one of $\{4,9,12\}$; $\{21,28,31\}$; or one of the other groups.''
    \item ``The stable set must be drawn from a single one of $\{4,9,12\}$, $\{21,28,31\}$, or another unlisted group.''
    \item ``Ensure that the selected set stays inside one of region 1: 4, 9, 12; region 2: 21, 28, 31; or one of the groups not shown.''
    \item ``Could the returned set stay within one of $\{4,9,12\}\mid\{21,28,31\}$ or one of the remaining groups?''
\end{conditionexamples}

\paragraph{Forbidden Nodes.}
A set $B\subseteq V$ of nodes is declared unavailable. None of these nodes may be selected:
\begin{equation}
    S\cap B=\emptyset.
\end{equation}
All other nodes remain eligible subject to the ordinary independence requirement.
\begin{conditionexamples}
    \item ``For this MIS instance, subject to 706, 811, and 821 being excluded, maximize the chosen independent set.''
    \item ``Among all independent sets avoiding elements 612, 852, and 926, return the largest one. They are excluded no matter what.''
    \item ``No valid returned set may contain vertices 201, 475, and 1039. Treat these as removed.''
    \item ``Can the final set be built without $\{361,498,602,1177\}$? The other choices are up to you.''
\end{conditionexamples}

\paragraph{Forced Inclusion.}
A set $F\subseteq V$ of mandatory nodes must be contained in the returned independent set:
\begin{equation}
    F\subseteq S.
\end{equation}
The generator samples $F$ to be independent, ensuring that the condition itself is satisfiable. The remaining nodes are chosen to maximize the size of $S$ while preserving independence with all forced nodes.
\begin{conditionexamples}
    \item ``In the resulting selection, the chosen set must keep node 841. It must not be dropped.''
    \item ``As a strict requirement, the chosen set must contain 730, 811, 1079, 1177, and 1185.''
    \item ``Among all independent sets containing elements 392, 459, and 1023, return one of maximum size.''
    \item ``Subject to vertices 78, 185, 396, and 406 being selected, maximize the independent set. None of them may be dropped.''
\end{conditionexamples}

\paragraph{Mutual Exclusion.}
The instruction provides one or more node groups $G_1,\ldots,G_q$. Each group may contribute at most one node to the independent set:
\begin{equation}
    |S\cap G_j|\leq 1,
    \qquad j=1,\ldots,q.
\end{equation}
The groups impose additional conflicts beyond those already present in $E$. The order in which their members are listed has no meaning, and a solution may select one or zero nodes from each group.
For the labels, we add an edge between every two nodes of the same group, so that Gurobi solves a standard MIS on the augmented graph.
\begin{conditionexamples}
    \item ``Pick at most one vertex from each of $\{43,583,805,958\}$; $\{255,275,574,1057\}$; and $\{381,708\}$ for the resulting set.''
    \item ``From each of $[386,800,850,1197]$ and $[398,590,753]$, keep at most one node in the stable set.''
    \item ``Treat $\{4,10,28\}$ and $\{7,19,31\}$ as mutually exclusive groups.''
    \item ``Could you make sure that no group in $\{4,10,28\};\{7,19,31\}$ contributes two nodes?''
\end{conditionexamples}

\paragraph{At-Least-$k$.}
Given a designated node set $M\subseteq V$ and an integer quota $k$, at least $k$ members of $M$ must be selected:
\begin{equation}
    |S\cap M|\geq k.
\end{equation}
The model may select more than $k$ designated nodes whenever they are mutually compatible and improve the objective.
\begin{conditionexamples}
    \item ``The returned set must include at least 1 of the nodes 307, 463, 562, 787, 919, 984, and 1198.''
    \item ``The stable set must contain at least three of $\{4,10,28,35,41\}$.''
    \item ``Among all independent sets including at least 3 from 4, 10, 28, 35, and 41, return the largest one.''
    \item ``Could the selected set include at least 3 of the highlighted nodes 4, 10, 28, 35, and 41?''
\end{conditionexamples}

\paragraph{At-Most-$k$.}
Given a designated node set $M\subseteq V$ and an integer cap $k$, no more than $k$ members of $M$ may be selected:
\begin{equation}
    |S\cap M|\leq k.
\end{equation}
This is an upper bound rather than an exact-cardinality condition, so selecting fewer than $k$ designated nodes is permitted.
\begin{conditionexamples}
    \item ``The stable set cannot contain more than three of 45, 171, 178, 324, 488, 514, 617, 628, 694, and 1068.''
    \item ``The independent set may include at most 3 of $\{4,10,28,35,41\}$.''
    \item ``Ensure that the selected set contains no more than three of the nodes 4, 10, 28, 35, and 41.''
    \item ``Subject to selecting at most 3 from 4, 10, 28, 35, and 41, maximize the stable set.''
\end{conditionexamples}

\paragraph{Exactly-$k$.}
Given a designated node set $M\subseteq V$ and an integer target $k$, exactly $k$ members of $M$ must be selected:
\begin{equation}
    |S\cap M|=k.
\end{equation}
Unlike the previous two conditions, both under-selection and over-selection violate the preference. The special case $k=1$ corresponds to an exactly-one or exclusive-choice condition over $M$.
\begin{conditionexamples}
    \item ``Require the selection to include exactly two of 13, 315, 502, 546, 623, 732, 931, 1022, and 1103.''
    \item ``The independent set must include exactly 3 of $\{4,10,28,35,41\}$.''
    \item ``Treat exactly three from among 4, 10, 28, 35, and 41 as mandatory.''
    \item ``Subject to exactly 3 of the nodes 4, 10, 28, 35, and 41 being included, maximize the stable set.''
\end{conditionexamples}

The following conditions are withheld from training. Each is a disjunction of Forced Inclusion with an At-Least-$k$ or an Exactly-$k$ condition on a designated node set $M\subseteq V$; in our test sets, $M$ has 6 to 8 nodes and $k\leq 3$. The names in parentheses are those of Table~\ref{tab:zero-shot-mis}.

\paragraph{Forced-Or-At-Least-$k$ (Enf.${\lor}{\ge}k$).}
A designated node $a$ must be selected, or at least $k$ members of $M$ must be:
\begin{equation}
    a\in S
    \;\lor\;
    |S\cap M|\geq k.
\end{equation}
Labels come from a single CP-SAT model with one Boolean indicator per alternative, at least one of which must be true, and each indicator enforces the constraint of its alternative; CP-SAT solves this model to optimality.
\begin{conditionexamples}
    \item ``In the output, either select 272 or select at least 2 of 173, 197, 464, 532, 674, 1115.''
    \item ``Cover at least three of \{331, 362, 638, 715, 728, 866\}, or select 631 instead; either is enough.''
    \item ``Pick one option: include node 792, or include at least three nodes from \{223, 296, 624, 819, 851, 1036\}.''
    \item ``For this graph, cover at least 3 of 382, 559, 663, 679, 815, 933 and 1193, or select 222 instead; either is enough.''
\end{conditionexamples}

\paragraph{Forced-Or-Exactly-$k$ (Enf.${\lor}{=}k$).}
A designated node $a$ must be selected, or exactly $k$ members of $M$ must be:
\begin{equation}
    a\in S
    \;\lor\;
    |S\cap M|=k.
\end{equation}
Labels are generated as for Forced-Or-At-Least-$k$.
\begin{conditionexamples}
    \item ``For this graph, either select 29 or select exactly 3 of \{305, 405, 425, 840, 887, 1101\}.''
    \item ``At least one of these must hold: 807 is selected; exactly three of 335, 610, 885, 983, 1051 and 1124 are selected.''
    \item ``The returned set must keep node 680, or else include exactly 3 of \{89, 306, 318, 643, 701, 1097\}.''
    \item ``For this instance, the stable set must keep vertex 116, or else include exactly three of \{251, 685, 761, 1098, 1121, 1156\}.''
\end{conditionexamples}

\paragraph{Two-Forced-Or-At-Least-$k$ (Enf.$_2{\lor}{\ge}k$).}
As Forced-Or-At-Least-$k$, with a second designated node $b$ as a further alternative:
\begin{equation}
    a\in S
    \;\lor\;
    b\in S
    \;\lor\;
    |S\cap M|\geq k.
\end{equation}
Labels are generated as for Forced-Or-At-Least-$k$.
\begin{conditionexamples}
    \item ``For this graph, either select 575, or select 599, or select at least three of 37, 177, 603, 847, 867, 1095.''
    \item ``Cover at least 2 of 198, 515, 713, 807, 1028 and 1034, or select 342 or 386 instead; any one option is enough.''
    \item ``The stable set must keep vertex 138 or vertex 760, or else include at least two of 6, 150, 183, 848, 981, 1055 and 1112.''
    \item ``At least one of these must hold: 247 is selected; 431 is selected; at least 3 of \{77, 105, 239, 242, 455, 787, 928\} are selected.''
\end{conditionexamples}

\paragraph{Two-Forced-Or-Exactly-$k$ (Enf.$_2{\lor}{=}k$).}
As Forced-Or-Exactly-$k$, with a second designated node $b$ as a further alternative:
\begin{equation}
    a\in S
    \;\lor\;
    b\in S
    \;\lor\;
    |S\cap M|=k.
\end{equation}
Labels are generated as for Forced-Or-At-Least-$k$.
\begin{conditionexamples}
    \item ``For this graph, either select 663, or select 842, or select exactly 2 of \{437, 722, 766, 1053, 1121, 1138\}.''
    \item ``Pick one option: include 358, include 1135, or include exactly three nodes from 3, 111, 248, 603, 804 and 1003.''
    \item ``Could the stable set contain 299 or 1007, or alternatively exactly three of \{143, 196, 223, 499, 534, 847\}?''
    \item ``For this MIS instance, could the selected set contain 356 or 808, or alternatively exactly two of 63, 337, 369, 375, 401, 814, 1002?''
\end{conditionexamples}

\begin{figure*}[!t]
  \centering
  \begin{subfigure}[t]{0.32\textwidth}
    \includegraphics[width=\linewidth]{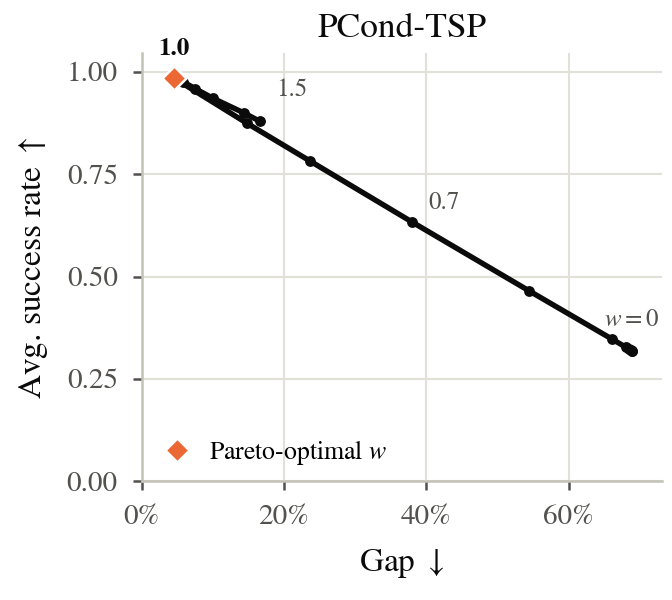}
    \caption{PCond-TSP: $n \in \{50, 100, 500, 1000\}$, ten condition types; the front collapses to the single point $w{=}1.0$, which dominates every other scale.}
    \label{fig:gamma-tsp}
  \end{subfigure}\hfill
  \begin{subfigure}[t]{0.32\textwidth}
    \includegraphics[width=\linewidth]{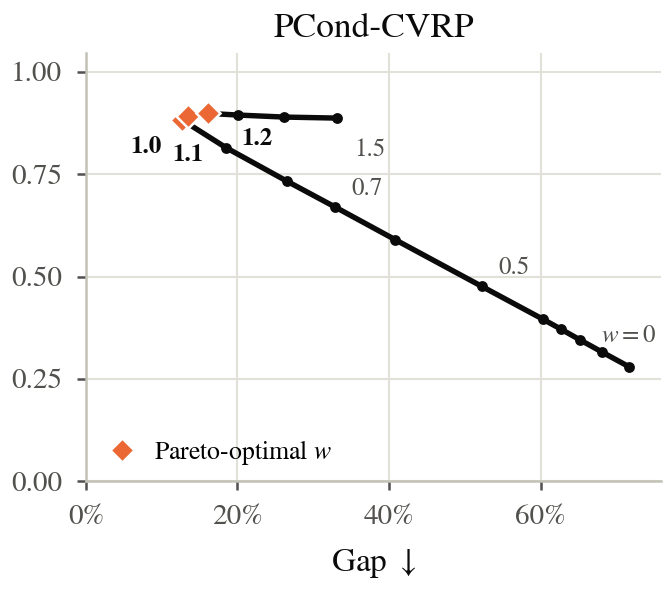}
    \caption{PCond-CVRP: $n \in \{50, 100, 200, 500\}$, nine condition types; the front spans $w \in \{1.0, 1.1, 1.2\}$, trading ${\sim}3$ points of penalized gap for ${\sim}1.6$ points of success rate.}
    \label{fig:gamma-cvrp}
  \end{subfigure}\hfill
  \begin{subfigure}[t]{0.32\textwidth}
    \includegraphics[width=\linewidth]{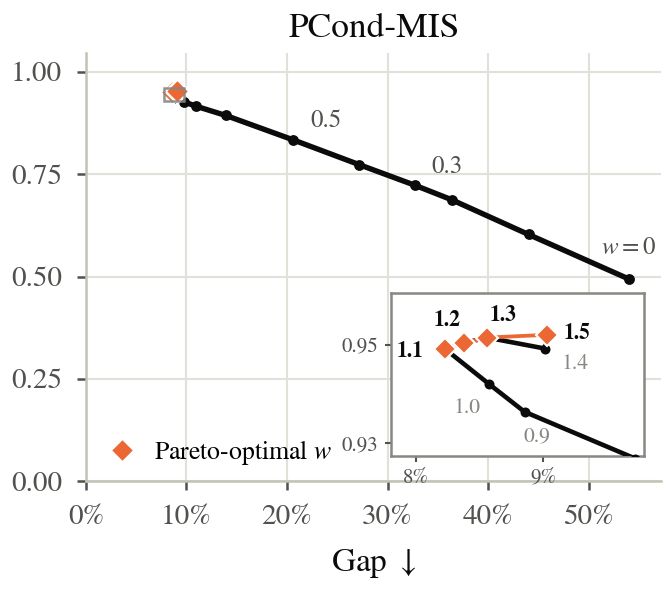}
    \caption{PCond-MIS: RB-200-300 and RB-800-1200, seven condition types; the front $w \in \{1.1, 1.2, 1.3, 1.5\}$ spans under one gap point (inset; $w{=}1.4$ is dominated).}
    \label{fig:gamma-mis}
  \end{subfigure}
  \caption{Pareto fronts of the guidance-scale sweep $w\in \{0.0, 0.1, \ldots, 1.5\}$ under greedy decoding ($T_s{=}25$).}
  \label{fig:gamma-pareto}
\end{figure*}

\section{Additional Experiments}

\subsection{Comparison with Standard Heuristics}\label{app:heuristic_comparison}

\begin{table}[t]
\centering
\caption{DROVER ($T_s{\in}\{5,25\}$) vs.\ dataset-generating solvers on main-paper PCond-CO benchmarks, averaged over all conditions: mean length (Len.$\downarrow$) or set size (Size$\uparrow$), success rate (SR$\uparrow$), and per-instance Time$\downarrow$. Gray: DROVER; \textbf{bold}: best per block.}
\label{tab:heuristic-comparison}
{\small
\setlength{\tabcolsep}{3.5pt}
\renewcommand{\arraystretch}{0.84}
\begin{tabular}{@{}l l r r r@{}}
\toprule
{\boldmath\textbf{$N$}} & \textbf{Method} & \textbf{Len./Size} & \textbf{SR}$\uparrow$ & \textbf{Time}$\downarrow$ \\
\midrule
\multicolumn{5}{@{}l}{\emph{PCond-TSP}} \\
\midrule
 & LKH-1000 & \textbf{6.57} & \textbf{1.00} & 0.27s \\
\rowcolor{gray!15} \cellcolor{white} & DROVER ($T_s{=}5$) & 6.61 & 0.99 & \textbf{0.03s} \\
\rowcolor{gray!15} \cellcolor{white}\multirow{-3}{*}{50} & DROVER ($T_s{=}25$) & 6.60 & 0.99 & 0.12s \\
\cmidrule{1-5}
 & LKH-1000 & \textbf{8.72} & \textbf{1.00} & 0.38s \\
\rowcolor{gray!15} \cellcolor{white} & DROVER ($T_s{=}5$) & 8.84 & 0.99 & \textbf{0.05s} \\
\rowcolor{gray!15} \cellcolor{white}\multirow{-3}{*}{100} & DROVER ($T_s{=}25$) & 8.79 & 0.99 & 0.17s \\
\cmidrule{1-5}
 & LKH-5000 & \textbf{17.62} & \textbf{1.00} & 4.2s \\
\rowcolor{gray!15} \cellcolor{white} & DROVER ($T_s{=}5$) & 18.55 & 0.98 & \textbf{0.08s} \\
\rowcolor{gray!15} \cellcolor{white}\multirow{-3}{*}{500} & DROVER ($T_s{=}25$) & 18.18 & 0.98 & 0.22s \\
\cmidrule{1-5}
 & LKH-5000 & \textbf{24.33} & \textbf{1.00} & 10.8s \\
\rowcolor{gray!15} \cellcolor{white} & DROVER ($T_s{=}5$) & 26.18 & 0.98 & \textbf{0.09s} \\
\rowcolor{gray!15} \cellcolor{white}\multirow{-3}{*}{1000} & DROVER ($T_s{=}25$) & 25.40 & 0.99 & 0.25s \\
\midrule
\multicolumn{5}{@{}l}{\emph{PCond-CVRP}} \\
\midrule
 & OR-Tools & 11.24 & \textbf{1.00} & 20s \\
\rowcolor{gray!15} \cellcolor{white} & DROVER ($T_s{=}5$) & 11.60 & 0.92 & \textbf{0.06s} \\
\rowcolor{gray!15} \cellcolor{white}\multirow{-3}{*}{50} & DROVER ($T_s{=}25$) & \textbf{11.14} & 0.96 & 0.21s \\
\cmidrule{1-5}
 & OR-Tools$^\dagger$ & 17.52 & \textbf{1.00} & 20s \\
\rowcolor{gray!15} \cellcolor{white} & DROVER ($T_s{=}5$) & 17.67 & 0.89 & \textbf{0.06s} \\
\rowcolor{gray!15} \cellcolor{white}\multirow{-3}{*}{100} & DROVER ($T_s{=}25$) & \textbf{17.06} & 0.92 & 0.21s \\
\cmidrule{1-5}
 & OR-Tools$^\dagger$ & \textbf{22.92} & \textbf{1.00} & 60s \\
\rowcolor{gray!15} \cellcolor{white} & DROVER ($T_s{=}5$) & 23.99 & 0.82 & \textbf{0.06s} \\
\rowcolor{gray!15} \cellcolor{white}\multirow{-3}{*}{200} & DROVER ($T_s{=}25$) & 23.05 & 0.87 & 0.22s \\
\cmidrule{1-5}
 & OR-Tools & \textbf{43.28} & \textbf{1.00} & 300s \\
\rowcolor{gray!15} \cellcolor{white} & DROVER ($T_s{=}5$) & 47.26 & 0.75 & \textbf{0.10s} \\
\rowcolor{gray!15} \cellcolor{white}\multirow{-3}{*}{500} & DROVER ($T_s{=}25$) & 45.15 & 0.80 & 0.29s \\
\midrule
\multicolumn{5}{@{}l}{\emph{PCond-MIS}} \\
\midrule
 & Gurobi & \textbf{19.72} & \textbf{1.00} & 30s \\
\rowcolor{gray!15} \cellcolor{white} & DROVER ($T_s{=}5$) & 19.14 & 0.96 & \textbf{0.006s} \\
\rowcolor{gray!15} \cellcolor{white}\multirow{-3}{*}{200--300} & DROVER ($T_s{=}25$) & 19.26 & 0.96 & 0.025s \\
\cmidrule{1-5}
 & Gurobi & \textbf{37.53} & \textbf{1.00} & 60s \\
\rowcolor{gray!15} \cellcolor{white} & DROVER ($T_s{=}5$) & 34.70 & 0.92 & \textbf{0.045s} \\
\rowcolor{gray!15} \cellcolor{white}\multirow{-3}{*}{800--1200} & DROVER ($T_s{=}25$) & 35.39 & 0.92 & 0.21s \\
\bottomrule
\end{tabular}
}
\end{table}

Table~\ref{tab:heuristic-comparison} compares DROVER ($T_s{\in}\{5,25\}$) directly against the dataset-generating solvers across all main-paper PCond-CO benchmarks (Tables~\ref{tab:tsp-conditional}, \ref{tab:cvrp-conditional}, and~\ref{tab:mis-conditional}): LKH~\citep{helsgaunEffectiveImplementationLin2000} (1000/5000 trials) on PCond-TSP, OR-Tools~\citep{ortools_routing} on PCond-CVRP, and the MILP solver Gurobi~\citep{gurobi} on PCond-MIS. 

Across all three problems, DROVER trades a modest reduction in preference adherence or objective value for large speedups that widen with scale. On PCond-TSP, DROVER maintains $\mathrm{SR}=0.98$--$0.99$ up to $N{=}1000$ while staying within $0.5$--$4.4\%$ of LKH's mean tour length at $T_s{=}25$ ($6.60$ vs.\ $6.57$ at $N{=}50$; $25.40$ vs.\ $24.33$ at $N{=}1000$), with speedups over LKH growing from $2.2\times$--$9.0\times$ at $N{\le}100$ to $43.2\times$ ($T_s{=}25$) and $120\times$ ($T_s{=}5$) at $N{=}1000$. On PCond-CVRP, DROVER ($T_s{=}25$) yields shorter mean routes than OR-Tools at $N{=}50$ ($11.14$ vs.\ $11.24$, $-0.9\%$) and $N{=}100$ ($17.06$ vs.\ $17.52$, $-2.6\%$) and stays within $0.6\%$ at $N{=}200$ and $4.3\%$ at $N{=}500$, while running $95\times$--$3{,}000\times$ faster across $T_s{\in}\{5,25\}$ than OR-Tools's $20$--$300\text{s}$ time limits; consistent with the negative per-condition gaps in Table~\ref{tab:cvrp-conditional}, these shorter routes arise from OR-Tools's suboptimal supervision and constraint encodings, though DROVER's overall SR declines with scale (from $0.92$--$0.96$ at $N{=}50$ to $0.75$--$0.80$ at $N{=}500$) due to route-level conditions. On PCond-MIS, DROVER ($T_s{=}25$) reaches mean set sizes within $2.3\%$ of Gurobi on RB-[200--300] ($19.26$ vs.\ $19.72$, $\mathrm{SR}=0.96$) and $5.7\%$ on RB-[800--1200] ($35.39$ vs.\ $37.53$, $\mathrm{SR}=0.92$), at $286\times$--$5{,}000\times$ lower runtime across $T_s{\in}\{5,25\}$ relative to Gurobi's $30$--$60\text{s}$ budgets. Increasing $T_s$ from $5$ to $25$ improves objective quality on every benchmark (and CVRP SR by $3$--$5$ percentage points) at $2.8\times$--$4.7\times$ the inference time.
\subsection{Cross-Scale Generalization} \label{app:cross_size_gen}
\begin{table}[tb]
\centering

\caption{Zero-shot cross-scale transfer on PCond-TSP in the large-scale regime. DROVER trained on $N{=}500$ transfers to $N{=}1000$ (and vice versa) with high success rates (SR) and small penalized gaps (Gap), defined as in Tables~\ref{tab:tsp-conditional}--\ref{tab:mis-conditional}.}
\setlength{\tabcolsep}{1pt}
{\small
\begin{tabular}{@{}l cc cc@{}}
\toprule
\textbf{Training} & \textbf{SR-500}$\uparrow$ & \textbf{Gap-500}$\downarrow$ & \textbf{SR-1000}$\uparrow$ & \textbf{Gap-1000}$\downarrow$ \\
\midrule
TSP-500  & \textbf{0.98} & \textbf{3.42\%} & 0.98 & 6.7\% \\
TSP-1000 & 0.96 & 10.23\% & \textbf{0.99} & \textbf{4.77\%} \\
\bottomrule
\end{tabular}
}

\label{tab:large-scale-transfer}
\end{table}

Cross-scale transfer works in both directions, but not equally well in both. In Table~\ref{tab:large-scale-transfer} we train DROVER on PCond-TSP at one of the two large sizes and evaluate it at both $N=500$ and $N=1000$, without retraining at the target size. Upward, the model trained at $N=500$ keeps the adherence it reaches in distribution, a success rate of 0.98 at both sizes against 0.99 for the model trained at $N=1000$, and gives up 1.93 points of penalized gap at the larger size (6.7\% vs. 4.77\%). Downward, the model trained at $N=1000$ falls to a success rate of 0.96 at $N=500$ and to a penalized gap of 10.23\%, $3\times$ the 3.42\% of the model trained there, a difference of 6.81 points. About two of those points are the extra failure penalty carried by the additional 2\% of instances whose tours miss their preference, so the remainder is longer tours rather than unsatisfied preferences.

\subsection{Paraphrased Preferences}\label{app:paraphrase}
\begin{table}[tb]
\caption{DROVER ($T_s=25$) on the template sentences and on rewrites of the same test instances by Ministral-3-14B and Qwen3.5-9B. SR is the success rate and Gap the penalized gap, as in Tables~\ref{tab:tsp-conditional}--\ref{tab:mis-conditional}.}
\label{tab:paraphrase}
\centering
{\small
\setlength{\tabcolsep}{2.5pt}
\begin{tabular}{@{}l l cc cc@{}}
\toprule
& & \multicolumn{2}{c}{\textbf{SR}} & \multicolumn{2}{c}{\textbf{Gap}} \\
\cmidrule(lr){3-4} \cmidrule(lr){5-6}
\textbf{Problem} & \textbf{Rewriter} & Template & Rewrite & Template & Rewrite \\
\midrule
\multirow{2}{*}{TSP-50} & Ministral & 1 & .89 & 0.54 & 12.2 \\
 & Qwen & 1 & .92 & 0.50 & 8.4 \\
\midrule
\multirow{2}{*}{CVRP-50} & Ministral & .97 & .90 & 2 & 9.2 \\
 & Qwen & .97 & .90 & 2 & 9.1 \\
\midrule
\multirow{2}{*}{RB-[200--300]} & Ministral & .96 & .84 & 5.8 & 17.8 \\
 & Qwen & .97 & .95 & 5 & 7.4 \\
\bottomrule
\end{tabular}
}
\end{table}
Our condition sentences come from template grammars (App.~\ref{app:hyperparameters}). To test whether DROVER also follows wording that these grammars do not produce, two LLMs, Ministral-3-14B~\citep{liu2026ministral3} and Qwen3.5-9B~\citep{qwen35blog}, rewrite the test sentences of PCond-TSP-50, PCond-CVRP-50, and PCond-MIS RB-[200--300]. A rewrite is accepted only if it contains exactly the node identifiers of its condition, in the structure that the condition requires, checked by a human judge. We then evaluate DROVER twice on the same instances, once with the template sentence and once with its rewrite, so the two columns of Table~\ref{tab:paraphrase} differ only in wording; each comparison covers between 806 and 1,011 instances with a preference.

Rewording lowers the success rate by 2 to 12 points (Table~\ref{tab:paraphrase}). The loss concentrates in a few conditions: Subtour on PCond-TSP (30--33 points), Enforced Edges on PCond-CVRP (18--23 points), and, for Ministral, Forced Inclusion on PCond-MIS (65 points), whose rewrites mostly restate the independence rule of the base problem. Or, First Visit, Last Visit, and the MIS cardinality conditions lose at most 3.2 points.

The failures are DROVER's rather than the rewriters': of 40 randomly drawn TSP rewrites on which DROVER fails while succeeding on the template, 35 are valid paraphrases. Across the three problems, on 89--99\% of the instances where DROVER fails with the rewrite it succeeds with the template, and five times more denoising steps rarely recover them, so these are failures to read the preference rather than to optimize. The loss also grows with how far the wording of a rewrite moves from the training templates.

\subsection{Conditional Strength Sweep} \label{ap:pareto_sweep}

\begin{figure*}[p]
  \centering
  \includegraphics[width=\textwidth]{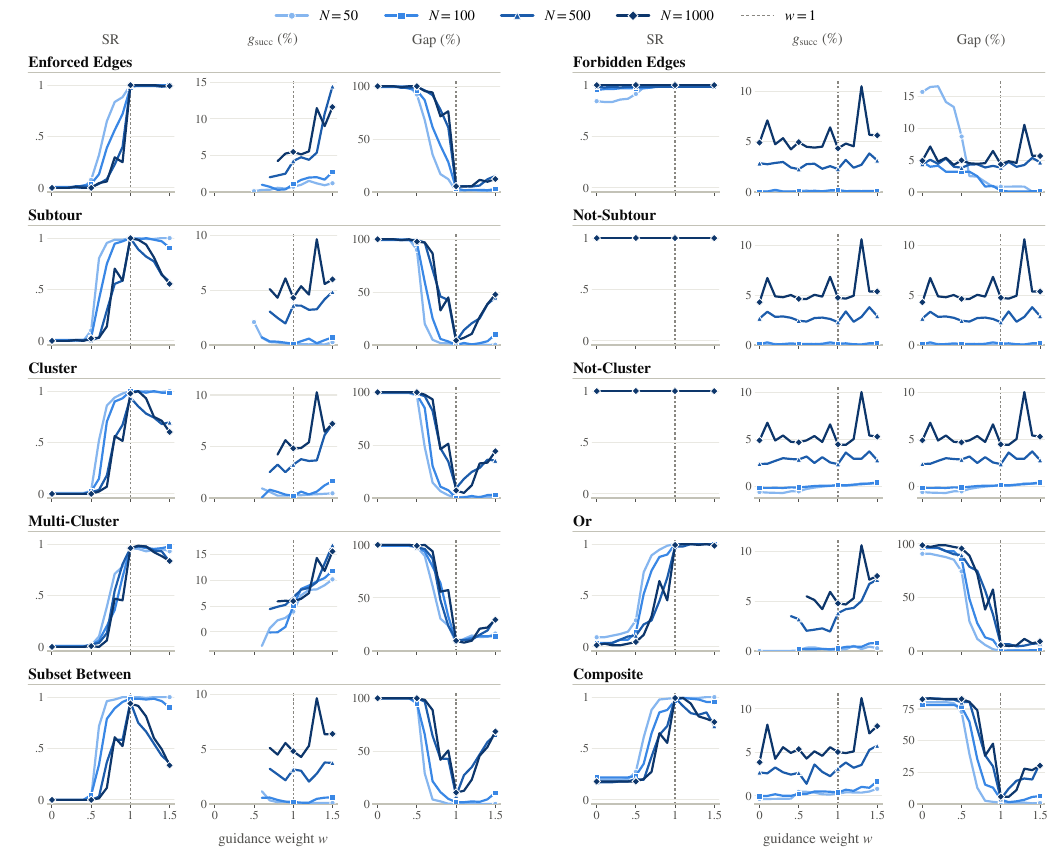}
  \caption{Guidance-weight sweep per condition on PCond-TSP ($w\in\{0, 0.1, \ldots, 1.5\}$, $T_s{=}25$, greedy decoding). For each condition: success rate (SR), gap over preference-feasible outputs ($g_{\mathrm{succ}}$), and penalized gap (Gap), one line per instance size. The dashed line marks $w{=}1$. $g_{\mathrm{succ}}$ is omitted where DROVER succeeds on fewer than 10 instances.}
  \label{fig:w-sweep-tsp}
\end{figure*}

\begin{figure*}[p]
  \centering
  \includegraphics[width=\textwidth]{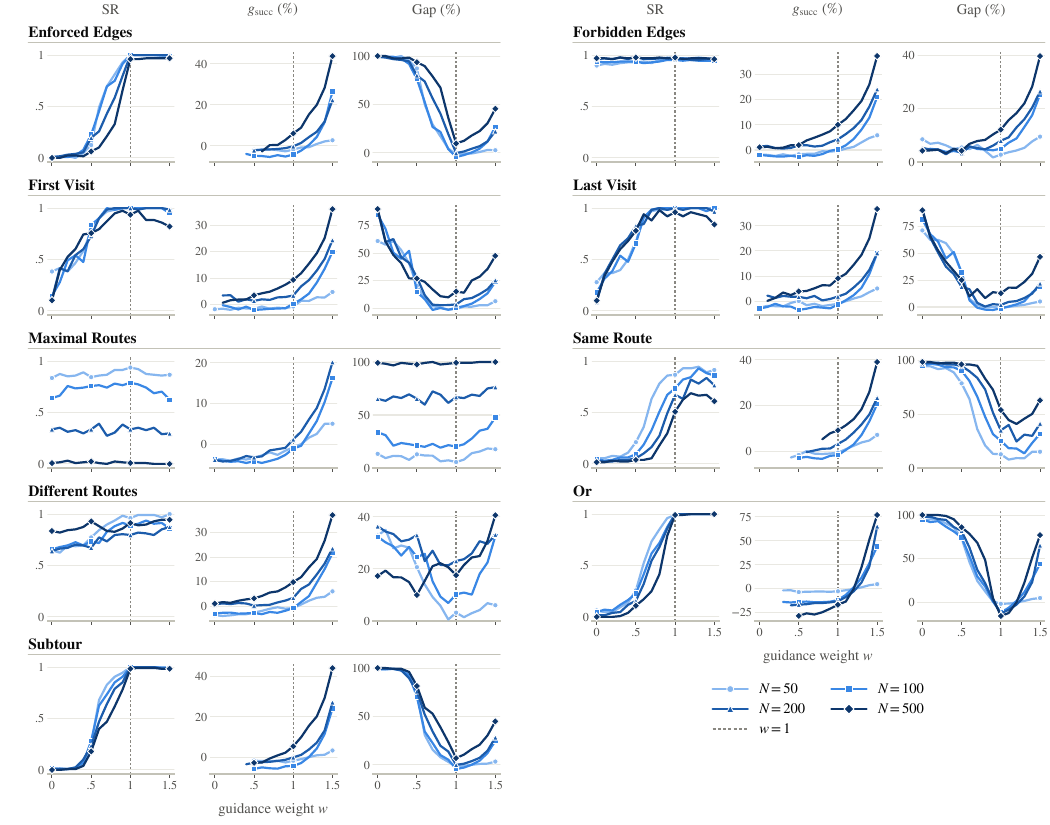}
  \caption{Guidance-weight sweep per condition on PCond-CVRP, as in Fig.~\ref{fig:w-sweep-tsp}. Negative gaps are routes shorter than OR-Tools label.}
  \label{fig:w-sweep-cvrp}
\end{figure*}

\begin{figure*}[p]
  \centering
  \includegraphics[width=\textwidth]{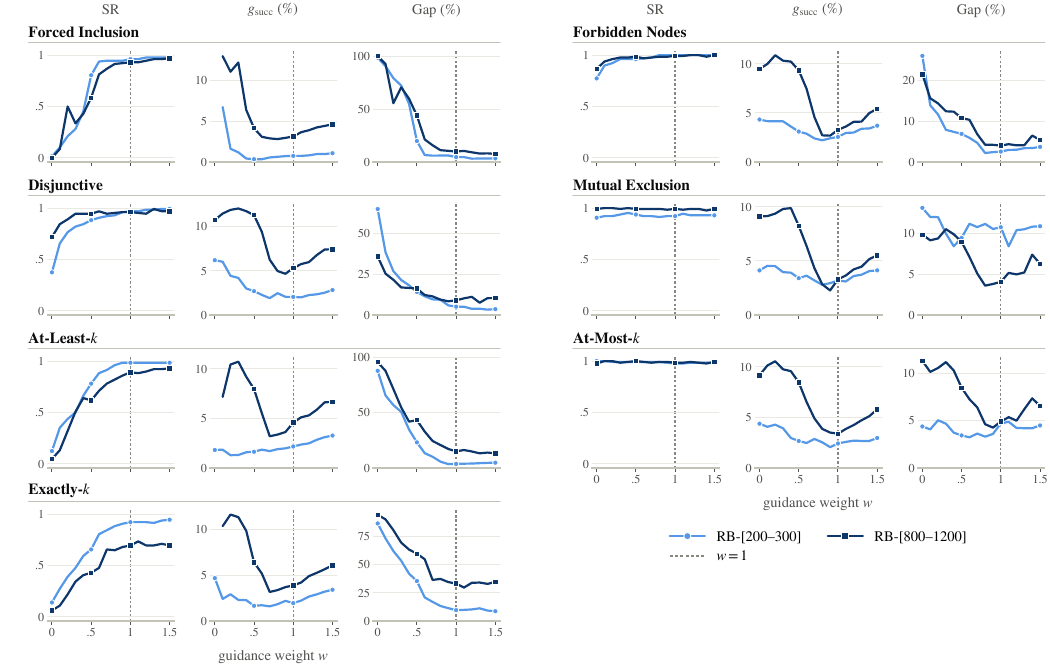}
  \caption{Guidance-weight sweep per condition on PCond-MIS, as in Fig.~\ref{fig:w-sweep-tsp}.}
  \label{fig:w-sweep-mis}
\end{figure*}
Fig.~\ref{fig:gamma-pareto} shows the Pareto fronts of the guidance scale. Each point is one $w$, scored by the average success rate (SR) over the condition types of the problem (higher is better) and by the penalized gap (Gap) to the constrained oracle, in which any preference-infeasible output counts as $100\%$ (lower is better): the metrics of Tables~\ref{tab:tsp-conditional}--\ref{tab:mis-conditional}. Both objectives are averaged over all instance sizes of a problem, yielding a single front per problem (orange diamonds), on which a $w$ lies when no other $w$ is at least as good on both objectives and strictly better on one. We then fix the selected $w$ across sizes.
 
The three sweeps share a shape. Without guidance ($w=0$, bottom right of each panel) preferences are rarely satisfied; the success rate then rises steeply with $w$ and saturates near $w\approx 1$. Past saturation, further guidance is paid for in gap, which is what Eq.~\ref{eq:cfg} predicts: guidance extrapolates along $\mathbf{z}_{c}-\mathbf{z}_{\mathrm{ref}}$, so a larger $w$ moves the solution further from the standard CO solution while the success rate has already saturated. Where the fronts end differs by problem: on PCond-TSP the front collapses to the single point $w=1.0$, which dominates every other value in the sweep; on PCond-CVRP it spans $w \in \{1.0, 1.1, 1.2\}$, where about 3 points of penalized gap buy about 1.6 points of success rate; and on PCond-MIS it spans $w \in \{1.1, 1.2, 1.3, 1.5\}$ inside a range of under one gap point, so once guidance exceeds $w\approx1$ the exact value barely matters there. On PCond-TSP and PCond-CVRP the sweep folds back beyond the front, the gap growing at flat or declining success rate, the oversaturation regime; on PCond-MIS it ends at $w=1.5$, still on the front. We use $w=1$ for TSP, $w=1.1$ for CVRP, and $w=1.2$ for MIS throughout the paper, each on the front of its problem.

Figs.~\ref{fig:w-sweep-tsp}--\ref{fig:w-sweep-mis} break the sweep down per condition and instance size. For each condition, they show the success rate (SR), the gap over preference-feasible outputs ($g_{\mathrm{succ}}$), and the penalized gap (Gap) as functions of $w$.

\FloatBarrier
\subsection{Zero-Shot PCond-CVRP and PCond-MIS}\label{app:zero_shot_cvrp_mis}
Tables~\ref{tab:zero-shot-cvrp} and~\ref{tab:zero-shot-mis} extend the zero-shot evaluation of Table~\ref{tab:zero-shot-tsp-conditional} to PCond-CVRP and PCond-MIS. Each problem has four held-out condition types, defined in App.~\ref{app:pcond-cvrp-conditions} and~\ref{app:pcond-mis-conditions}.

We selected the eight types from a larger pool of candidates on separate development instances, keeping types on which DROVER reached an SR above 0.75 with a Gap of at most 30 while a solver that ignores the sentence succeeded on fewer than a quarter of the instances. Edge-Or extends a two-edge variant that also passed, and the two Enf.$_2$ types extend Enf.${\lor}{\ge}k$ and Enf.${\lor}{=}k$. Each type has 128 fresh test instances. Except for K-of-M, the test instances are cost-binding: the CVRP label costs at least 2\% more than the preference-free OR-Tools solution, and the MIS label is smaller than a preference-free maximum independent set. Labels come from OR-Tools with a 5s limit and from CP-SAT with a 60s limit. For DROVER, we run $w\in\{0.5,0.6,\dots,1.5\}$ and report, per condition and $T_s$, the $w$ with the lowest Gap; the averages are taken over these per-condition results. The chosen values lie between 1.0 and 1.5. Since $w$ is chosen on the test instances, the DROVER rows are optimistic: with the single $w$ of Tables~\ref{tab:cvrp-conditional} and~\ref{tab:mis-conditional} ($w=1.1$ and $w=1.2$), the average Gap is 1.2--2.2 points higher, and 6.0 points higher on PCond-CVRP at $N{=}100$ with $T_s=25$.

On PCond-CVRP, DROVER succeeds on 0.86--0.87 of the instances at $N{=}50$, against at most 0.53 for the LLM baselines and 0.05 for COExpander, which does not read the sentence. At $N{=}100$, its SR falls to 0.65--0.67; it stays above every baseline overall, but AFL is ahead on K-of-M (0.44 against 0.33). On PCond-MIS, ParseLLM, which writes the preference as Gurobi constraints, solves 0.99 of the instances at both sizes in about 50s each, while DROVER reaches 0.87 on RB-[200--300] and 0.76 on RB-[800--1200] in 0.02--0.21s, and COExpander 0.05 and 0.03.
\begin{table*}[!t]
\caption{Zero-shot PCond-CVRP results. \emph{Overall} averages over conditions. \textbf{Bold} is best per-column among diffusion methods; \underline{underlined} is the best SR and Gap among all non-oracle methods.}
\centering
{\small
\setlength{\tabcolsep}{4pt}
\begin{tabular}{@{}c l ccc *{4}{cc}@{}}
\toprule
& & \multicolumn{3}{c}{\textbf{Overall}} & \multicolumn{4}{c}{\textbf{Edge}} & \multicolumn{4}{c}{\textbf{Route}} \\
\cmidrule(lr){3-5} \cmidrule(lr){6-9} \cmidrule(lr){10-13}
& \textbf{Method} & & & & \multicolumn{2}{c}{\textbf{K-of-M}} & \multicolumn{2}{c}{\textbf{Edge-Or}} & \multicolumn{2}{c}{\textbf{Vehicle-Or}} & \multicolumn{2}{c}{\textbf{Group-Or}} \\
\cmidrule(lr){6-7} \cmidrule(lr){8-9} \cmidrule(lr){10-11} \cmidrule(lr){12-13}
& & SR & Gap & Time & SR & Gap & SR & Gap & SR & Gap & SR & Gap \\
\midrule
& OR-Tools & 1 & -- & 5s & 1 & -- & 1 & -- & 1 & -- & 1 & -- \\
& ParseLLM & .16 & 84 & 157s & .20 & 79.7 & .20 & 80.3 & .12 & 86.9 & .10 & 89.2 \\
& AFL & .53 & 49.4 & 1036s & .43 & 62.2 & .48 & 55 & .61 & 40.5 & .61 & 39.9 \\
& LLMCO & .45 & 58.3 & 17s & .14 & 87.4 & .47 & 57.6 & .73 & 31.4 & .47 & 56.9 \\
& COExpander ($D_s=3,T_s=1$) & .05 & 95.7 & 0.06s & .00 & 100 & .02 & 98.1 & .08 & 92.7 & .09 & 92.2 \\
\rowcolor{gray!15} \cellcolor{white}& DROVER ($T_s=5$) & .86 & 24.1 & \textbf{0.01s} & .77 & 30.5 & \underline{\textbf{.88}} & 24.6 & \underline{\textbf{.96}} & 11.2 & \underline{\textbf{.81}} & 30.2 \\
\rowcolor{gray!15} \cellcolor{white}\multirow{-7}{*}{\rotatebox[origin=c]{90}{$N{=}50$}}& DROVER ($T_s=25$) & \underline{\textbf{.87}} & \underline{\textbf{19.4}} & 0.02s & \underline{\textbf{.80}} & \underline{\textbf{26.6}} & \underline{\textbf{.88}} & \underline{\textbf{19.5}} & \underline{\textbf{.96}} & \underline{\textbf{4.9}} & \underline{\textbf{.81}} & \underline{\textbf{26.5}} \\
\midrule
& OR-Tools & 1 & -- & 5s & 1 & -- & 1 & -- & 1 & -- & 1 & -- \\
& ParseLLM & .15 & 85 & 153s & .20 & 81.8 & .19 & 81 & .10 & 89.5 & .12 & 87.9 \\
& AFL & .50 & 54.2 & 1056s & \underline{.44} & \underline{61.2} & .43 & 63.5 & .57 & 43.1 & .56 & 49.2 \\
& LLMCO & .28 & 74.8 & 30s & .05 & 95.3 & .32 & 71.3 & .49 & 54.7 & .24 & 77.7 \\
& COExpander ($D_s=3,T_s=1$) & .03 & 97.5 & 0.07s & .00 & 100 & .02 & 98.4 & .06 & 93.9 & .02 & 97.6 \\
\rowcolor{gray!15} \cellcolor{white}& DROVER ($T_s=5$) & .65 & 41.2 & \textbf{0.06s} & \textbf{.33} & 69.8 & .58 & 49.2 & .90 & 14.2 & .78 & 31.6 \\
\rowcolor{gray!15} \cellcolor{white}\multirow{-7}{*}{\rotatebox[origin=c]{90}{$N{=}100$}}& DROVER ($T_s=25$) & \underline{\textbf{.67}} & \underline{\textbf{38.7}} & 0.02s & \textbf{.33} & \textbf{68.7} & \underline{\textbf{.62}} & \underline{\textbf{47.1}} & \underline{\textbf{.91}} & \underline{\textbf{9.6}} & \underline{\textbf{.83}} & \underline{\textbf{29.5}} \\
\bottomrule
\end{tabular}
}
\label{tab:zero-shot-cvrp}
\end{table*}
\begin{table*}[!t]
\caption{Zero-shot PCond-MIS results. \emph{Overall} averages over conditions. \textbf{Bold} is best per-column among diffusion methods; \underline{underlined} is the best SR and Gap among all non-oracle methods.}
\centering
{\small
\setlength{\tabcolsep}{4pt}
\begin{tabular}{@{}c l ccc *{4}{cc}@{}}
\toprule
& & \multicolumn{3}{c}{\textbf{Overall}} & \multicolumn{8}{c}{\textbf{Node {\boldmath$\lor$} Cardinality}} \\
\cmidrule(lr){3-5} \cmidrule(lr){6-13}
& \textbf{Method} & & & & \multicolumn{2}{c}{{\boldmath\textbf{Enf.${\lor}{\ge}k$}}} & \multicolumn{2}{c}{{\boldmath\textbf{Enf.${\lor}{=}k$}}} & \multicolumn{2}{c}{{\boldmath\textbf{Enf.$_2{\lor}{\ge}k$}}} & \multicolumn{2}{c}{{\boldmath\textbf{Enf.$_2{\lor}{=}k$}}} \\
\cmidrule(lr){6-7} \cmidrule(lr){8-9} \cmidrule(lr){10-11} \cmidrule(lr){12-13}
& & SR & Gap & Time & SR & Gap & SR & Gap & SR & Gap & SR & Gap \\
\midrule
& Gurobi & 1 & -- & 30s & 1 & -- & 1 & -- & 1 & -- & 1 & -- \\
& ParseLLM & \underline{.99} & \underline{0.59} & 49s & \underline{1} & \underline{0.00} & \underline{1} & \underline{0.00} & \underline{.98} & \underline{2.3} & \underline{1} & \underline{0.00} \\
& COExpander ($D_s=20$) & .05 & 95 & 0.24s & .03 & 97 & .03 & 97 & .05 & 95.4 & .09 & 90.8 \\
\rowcolor{gray!15} \cellcolor{white}& DROVER ($T_s=5$) & \textbf{.87} & 16 & \textbf{0.02s} & \textbf{.89} & \textbf{14.3} & \textbf{.86} & 16.7 & .89 & 14.3 & .85 & 18.6 \\
\rowcolor{gray!15} \cellcolor{white}\multirow{-5}{*}{\rotatebox[origin=c]{90}{200--300}}& DROVER ($T_s=25$) & \textbf{.87} & \textbf{15.9} & 0.06s & .87 & 16 & \textbf{.86} & \textbf{16.6} & \textbf{.90} & \textbf{13.8} & \textbf{.86} & \textbf{17.3} \\
\midrule
& Gurobi & 1 & -- & 60s & 1 & -- & 1 & -- & 1 & -- & 1 & -- \\
& ParseLLM & \underline{.99} & \underline{4.8} & 53s & \underline{.98} & \underline{6.8} & \underline{.99} & \underline{4.8} & \underline{.99} & \underline{4.3} & \underline{1} & \underline{3.3} \\
& COExpander ($D_s=20$) & .03 & 97.2 & 1.1s & .02 & 97.8 & .01 & 99.3 & .03 & 97 & .05 & 94.7 \\
\rowcolor{gray!15} \cellcolor{white}& DROVER ($T_s=5$) & \textbf{.76} & 31.1 & \textbf{0.05s} & \textbf{.86} & 22.6 & \textbf{.66} & \textbf{40.2} & .78 & 29.2 & \textbf{.73} & 32.4 \\
\rowcolor{gray!15} \cellcolor{white}\multirow{-5}{*}{\rotatebox[origin=c]{90}{800--1200}}& DROVER ($T_s=25$) & \textbf{.76} & \textbf{29.7} & 0.21s & \textbf{.86} & \textbf{20.4} & .62 & 42.4 & \textbf{.81} & \textbf{24.3} & \textbf{.73} & \textbf{31.9} \\
\bottomrule
\end{tabular}
}
\label{tab:zero-shot-mis}
\end{table*}

\subsection{Different LLMs}\label{ap:LLM's}
\begin{figure}[!tb]
    \centering
    \includegraphics[width=0.95\linewidth]{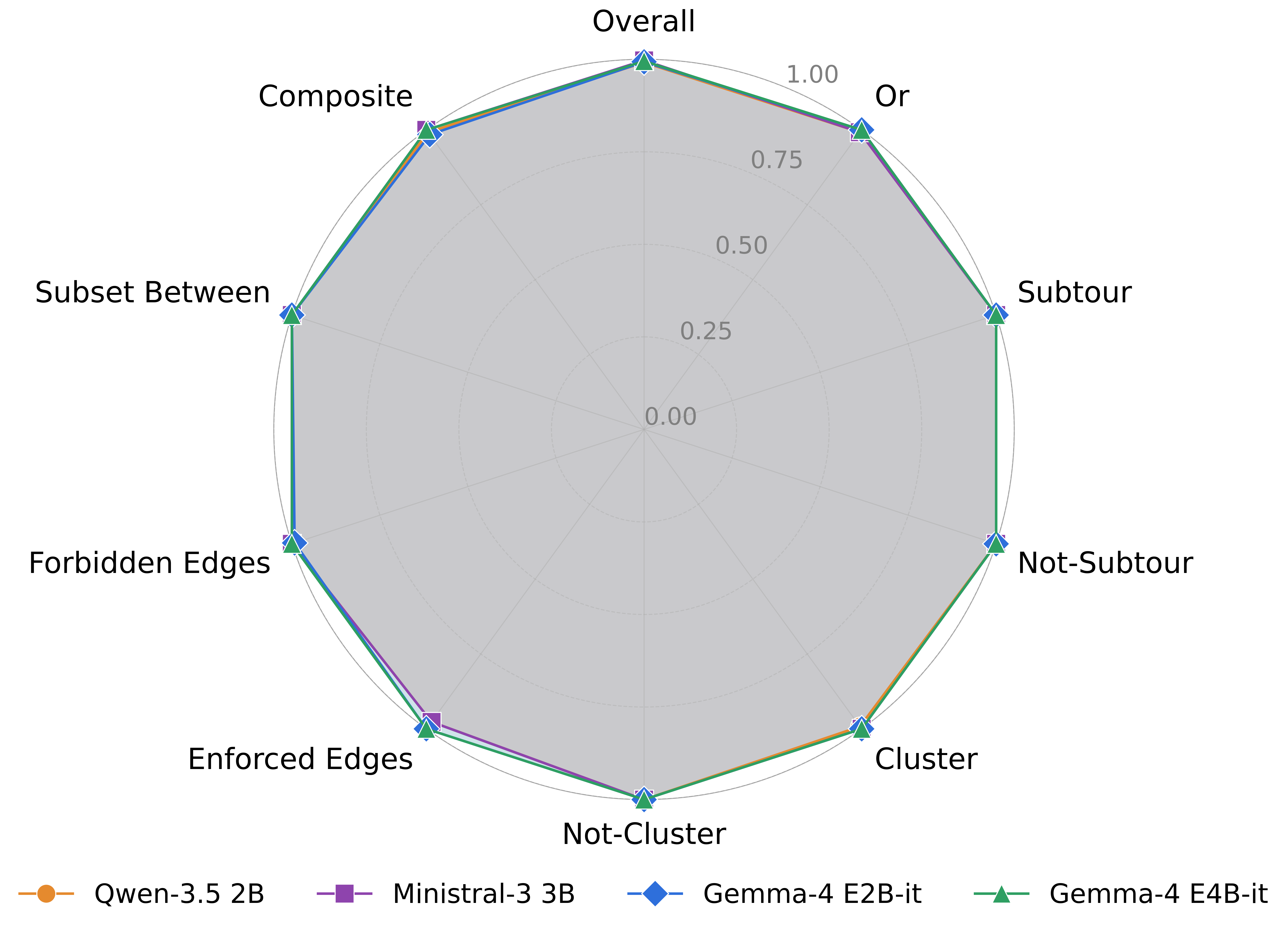}
    \caption{Success rate of DROVER on PCond-TSP-50 across text encoders ($T_s=25$). Overall is the average over all conditional test instances.}
    \label{fig:TSP_radar}
\end{figure}
\begin{figure}[!tb]
    \centering
    \includegraphics[width=0.95\linewidth]{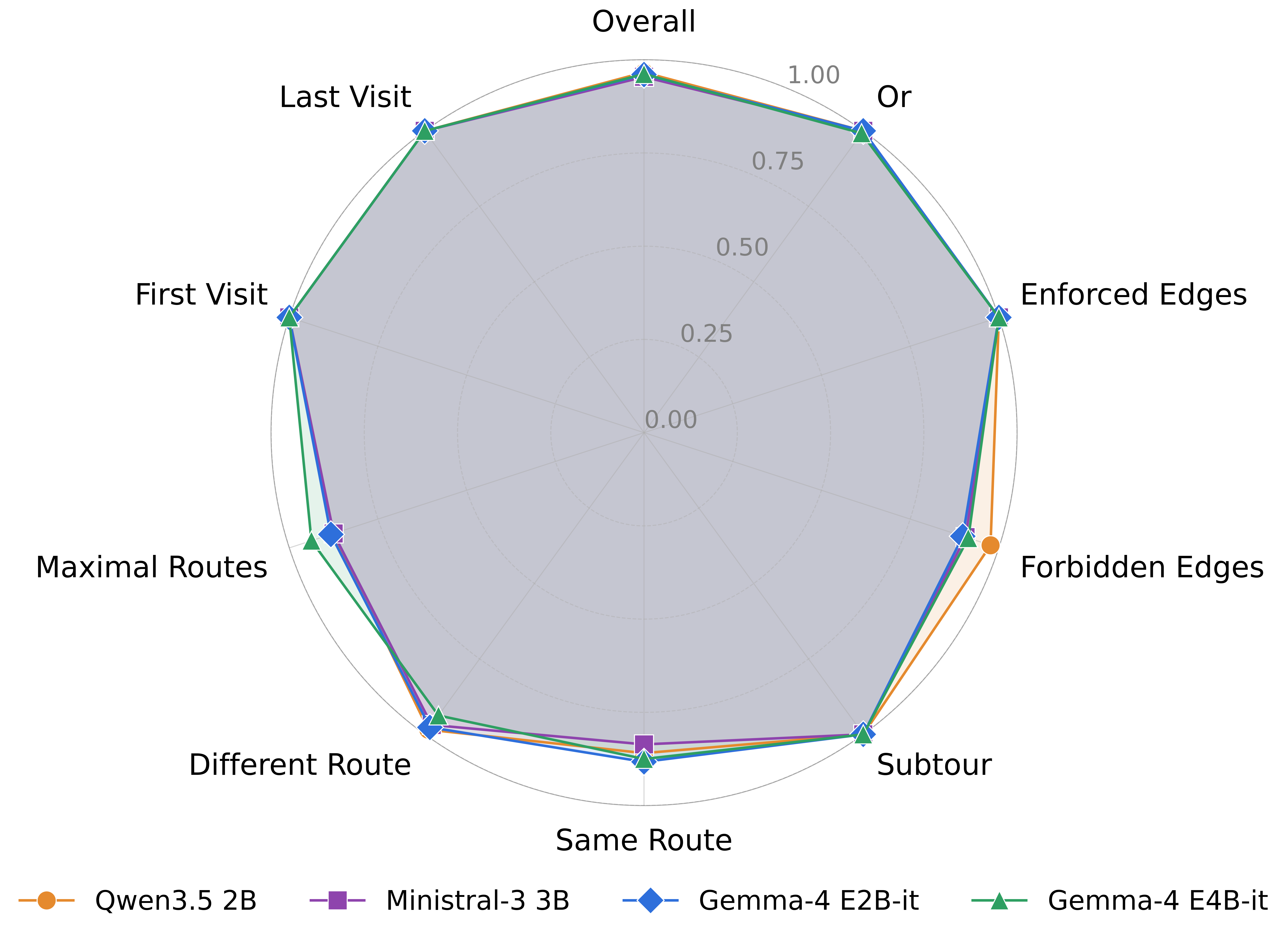}
    \caption{Success rate of DROVER on PCond-CVRP-50 across text encoders ($T_s=25$). Overall is the average over all conditional test instances.}
    \label{fig:CVRP_radar}
\end{figure}
Figs.~\ref{fig:TSP_radar} and~\ref{fig:CVRP_radar} vary the frozen text encoder $\tau_\phi$ on PCond-TSP and PCond-CVRP at $N=50$ ($T_s=25$), keeping the diffusion architecture and training configuration fixed. We compare four decoder-only language models, each embedding the preference as described in Sec.~\ref{sec:method}: Qwen-3.5 2B~\citep{qwen35blog}, Ministral-3 3B~\citep{liu2026ministral3}, Gemma-4-E2B-it, and the larger Gemma-4-E4B-it~\citep{gemmateam2026gemma4}. Both Gemma variants are instruction-tuned; our main results use Gemma-4-E2B-it. The four encoders are near-indistinguishable at $N=50$: TSP-50 success rates are essentially perfect, and CVRP-50 rates cluster around $0.95$, with Qwen-3.5 2B marginally ahead. Scaling within a family, from Gemma-4-E2B-it to Gemma-4-E4B-it, yields no gain, indicating that encoder capacity is not the bottleneck at these instance sizes.
\subsection{Standard CO Results}
Setting $w=0$ in Eq.~\ref{eq:cfg} leaves $\mathbf{z}_\mathrm{CRG}=\mathbf{z}_\mathrm{ref}$, so a CRG-trained model is also a standard CO solver: because the reference branch is supervised on preference-free solutions, removing guidance returns the standard solution distribution rather than a preference-averaged mixture (Sec.~\ref{sec:method}). We test this on standard TSP, CVRP, and MIS, reusing the weights of the main conditional results without retraining and setting $w=0$ at inference. Two asymmetries qualify these numbers. First, the reference branch is supervised by the 20\% unconditional share of the training mixture (Table~\ref{tab:hyperparams}), whereas every baseline here spends all of its data and capacity on standard CO: these tables measure what the CRG anchor retains of the standard problem rather than what a solver built for that problem alone can reach. Second, we take all baseline values from the original papers, so the runtime columns are not measured on common hardware. Gap is the plain optimality gap to the reference solver of each table, without the failure penalty carried by the penalized gap of Tables~\ref{tab:tsp-conditional}--\ref{tab:mis-conditional}.
\subsubsection{Standard TSP}
\begin{table*}[!t]
\centering
\caption{Results on synthetic TSP problem instances. BS: Beam Search. $^{*}$ marks the reference optimum.
Gray rows are ours. \textbf{Bold} marks the best learning-based value per column within each decoding regime.}
\label{tab:tsp-standard}
\setlength{\tabcolsep}{5pt}
\small{
\begin{tabular}{@{}l ccc ccc ccc@{}}
\toprule
& \multicolumn{3}{c}{TSP-100} & \multicolumn{3}{c}{TSP-500} & \multicolumn{3}{c}{TSP-1000} \\
\cmidrule(lr){2-4} \cmidrule(lr){5-7} \cmidrule(lr){8-10}
Algorithm & Length$\downarrow$ & Gap$\downarrow$ & Time & Length$\downarrow$ & Gap$\downarrow$ & Time & Length$\downarrow$ & Gap$\downarrow$ & Time \\
\midrule
\multicolumn{10}{@{}l}{\emph{Mathematical Solvers or Heuristics}} \\
\midrule
Concorde                        & 7.76$^{*}$ & --      & 0.23s & 16.55$^{*}$ & --      & 18.65s & 23.12$^{*}$ & --       & 84.38s \\
LKH3 (512)                      & 7.76       & 0.00\%  & 0.12s & 16.55       & 0.00\%  & 1.17s  & 23.12       & 0.01\%   & 2.91s  \\
\midrule
\multicolumn{10}{@{}l}{\emph{Learning-based Solvers with Greedy Decoding}} \\
\midrule
AM~+BS                          & 7.95 & 2.48\% & 0.61s          & 19.53 & 18.03\% & 1.31s  & 29.90 & 29.24\%  & 5.91s  \\
BQ-NCO~+BS                      & 7.76 & 0.01\% & 0.19s          & 16.64 & 0.55\%  & 7.03s  & 23.47 & 1.38\%   & 17.81s \\
DIMES                           & 8.01 & 3.23\% & 0.06s & 17.17 & 3.74\%  & 0.45s  & 24.79 & 7.22\%   & 1.12s  \\
DIFUSCO ($T_s{=}50$)            & 7.78 & 0.26\% & 0.59s          & 16.82 & 1.64\%  & 1.43s  & 23.57 & 1.94\%   & 5.04s  \\
T2T ($T_s{=}50, T_g{=}30$)      & 7.76 & 0.07\% & 1.34s          & 16.68 & 0.82\%  & 3.05s  & 23.44 & 1.40\%   & 9.23s  \\
Fast T2T ($T_s{=}5$)            & 7.76 & 0.08\% & 0.06s & 16.72 & 1.02\%  & 0.27s  & 23.38 & 1.12\%   & 0.99s  \\
Fast T2T ($T_s{=}5, T_g{=}5$)   & 7.76 & 0.03\% & 0.31s          & 16.61 & 0.39\%  & 1.41s  & 23.25 & 0.58\%   & 5.81s  \\
COExpander ($D_s{=}3, T_s{=}5$) & 7.76 & 0.04\% & 0.18s          & 16.63 & 0.52\%  & 0.61s  & 23.34 & 0.95\%   & 2.26s  \\
NExCO ($D_s{=}7$)               & 7.76 & 0.02\% & 0.11s          & \textbf{16.59} & \textbf{0.25\%} & 0.43s & \textbf{23.24} & \textbf{0.52\%} & 1.68s \\
\rowcolor{gray!15} DROVER ($T_s{=}5$)  & 7.76 & 0.01\%           & \textbf{0.05s}    & 16.64 & 0.58\% & \textbf{0.09s} & 23.38 & 1.14\% & \textbf{0.32s} \\ 
\rowcolor{gray!15} DROVER ($T_s{=}7$)  & 7.76 & \textbf{0.00\%} & 0.06s   & 16.62 & 0.45\% & 0.10s          & 23.35 & 1.01\% & 0.33s          \\ 
\rowcolor{gray!15} DROVER ($T_s{=}25$) & 7.76 & \textbf{0.00\%} & 0.16s   & \textbf{16.59} & 0.29\% & 0.23s & 23.31 & 0.85\% & 0.52s          \\ 
\midrule
\multicolumn{10}{@{}l}{\emph{Learning-based Solvers with $4\times$ Sampling Decoding}} \\
\midrule
LEHD PRC 100                    & 7.76 & 0.01\% & 0.64s          & 16.61 & 0.34\% & 3.75s & 23.44 & 1.22\% & 20.16s \\
Fast T2T ($T_s{=}5, T_g{=}5$)   & 7.76 & 0.01\% & 0.99s          & 16.58 & 0.21\% & 5.16s & 23.22 & 0.42\% & 17.42s \\
COExpander ($D_s{=}3, T_s{=}5$) & 7.76 & 0.01\% & 0.61s          & 16.59 & 0.24\% & 2.21s & 23.27 & 0.64\% & 8.43s  \\
NExCO ($D_s{=}5$)               & 7.76 & 0.01\% & 0.25s          & \textbf{16.57} & \textbf{0.14\%} & 1.16s & \textbf{23.20} & \textbf{0.35\%} & 4.85s  \\
\rowcolor{gray!15} DROVER ($T_s{=}5$)  & 7.76 & \textbf{0.00\%} & \textbf{0.08s} & 16.59 & 0.24\% & \textbf{0.11s} & 23.29 & 0.76\% & \textbf{0.44s} \\ 
\rowcolor{gray!15} DROVER ($T_s{=}7$)  & 7.76 & \textbf{0.00\%}          & 0.11s & 16.58 & 0.22\% & 0.13s          & 23.28 & 0.72\% & 0.49s          \\ 
\rowcolor{gray!15} DROVER ($T_s{=}25$) & 7.76 & \textbf{0.00\%} & 0.21s & \textbf{16.57} & 0.17\% & 0.32s & 23.27 & 0.64\% & 1.02s      \\ 
\bottomrule
\end{tabular}%
}
\end{table*}
Table~\ref{tab:tsp-standard} reports standard TSP at $N=100$, $N=500$, and $N=1000$. We compare against the diffusion baselines of the main results and add Concorde~\citep{applegateTravelingSalesmanProblem2006}, AM~\citep{koolAttentionLearnSolve2018}, BQ-NCO~\citep{drakulicBQNCOBisimulationQuotienting2023}, DIMES~\citep{qiuDIMESDifferentiableMeta2022a}, and the diffusion solvers T2T~\citep{liT2TDistributionLearning2023} and NExCO~\citep{wang2026nexco}. On solution quality DROVER is the strongest learning-based solver at $N=100$ and only slightly below NExCO at the two larger sizes. Under greedy decoding at $N=100$ it reaches a gap of 0.00\% at $T_s=7$ and $T_s=25$, the lowest of any learning-based solver in the table and below NExCO's 0.02\%. The ordering reverses above that size. At $N=500$ its $T_s=25$ tours match NExCO's length of 16.59 at a gap of 0.29\% vs. 0.25\%, and at $N=1000$ NExCO stays ahead, 23.24 and 0.52\% vs. 23.31 and 0.85\%. The $4\times$ sampling block preserves this ordering: at $T_s=25$ DROVER reaches 0.17\% and 0.64\% at $N=500$ and $N=1000$, vs. NExCO's 0.14\% and 0.35\%.
 
DROVER's advantage is in runtime. At $T_s=5$ it has the lowest runtime of every learning-based method at all three sizes, and the margin widens with instance size: 0.05s vs. the 0.06s of DIMES and Fast-T2T~\citep{liFastT2TOptimization2024} at $N=100$, but 0.09s vs. 0.27s at $N=500$ and 0.32s vs. 0.99s at $N=1000$, a speed-up of $3.0\times$ and $3.1\times$ over Fast-T2T and of $4.8\times$ and $5.3\times$ over NExCO. Raising the budget to $T_s=25$ keeps that lead at $N=500$ and $N=1000$, at 0.23s and 0.52s.
\subsubsection{Standard CVRP}
\begin{table*}[!t]
\centering
\caption{Results on synthetic CVRP problem instances. $^{*}$ marks the reference solution. Gray rows are ours. \textbf{Bold} marks the best learning-based value per column.}
\label{tab:cvrp-standard}
\setlength{\tabcolsep}{3pt}
\small{
\begin{tabular}{@{}l ccc ccc ccc ccc@{}}
\toprule
& \multicolumn{3}{c}{CVRP-50} & \multicolumn{3}{c}{CVRP-100} & \multicolumn{3}{c}{CVRP-200} & \multicolumn{3}{c}{CVRP-500} \\
\cmidrule(lr){2-4} \cmidrule(lr){5-7} \cmidrule(lr){8-10} \cmidrule(lr){11-13}
Algorithm & Length$\downarrow$ & Gap$\downarrow$ & Time & Length$\downarrow$ & Gap$\downarrow$ & Time & Length$\downarrow$ & Gap$\downarrow$ & Time & Length$\downarrow$ & Gap$\downarrow$ & Time \\
\midrule
\multicolumn{13}{@{}l}{\emph{Mathematical Solvers or Heuristics}} \\
\midrule
HGS & 10.37$^{*}$ & -- & 1.01s & 15.56$^{*}$ & -- & 20.03s & 19.63$^{*}$ & -- & 60.02s & 37.15$^{*}$ & -- & 360.38s \\
\midrule
\multicolumn{13}{@{}l}{\emph{Learning-based Solvers}} \\
\midrule
Sym-NCO                         & 10.57 & 1.95\% & 0.09s          & 15.93 & 2.37\% & 0.19s          & 20.19 & 2.86\% & 0.36s          & 38.70 & 4.17\% & 0.88s \\
COExpander ($D_s{=}3, T_s{=}1$) & 10.77 & 3.85\% & \textbf{0.03s} & 16.22 & 4.19\% & \textbf{0.06s} & 20.52 & 4.58\% & 0.20s & 39.12 & 5.34\% & 0.61s \\
NExCO ($D_s{=}5$)               & \textbf{10.46} & \textbf{0.85\%} & 0.06s & \textbf{15.78} & \textbf{1.40\%} & 0.12s & \textbf{20.11} & \textbf{2.45\%} & 0.39s & -- & -- & -- \\
\rowcolor{gray!15} DROVER ($T_s{=}5$)  & 10.62 & 2.92\% & 0.05s & 16.11 & 3.55\% & 0.07s & 20.58 & 4.83\% & \textbf{0.07s} & 39.04 & 5.07\% & \textbf{0.21s} \\ 
\rowcolor{gray!15} DROVER ($T_s{=}7$)  & 10.58 & 2.55\% & 0.06s & 16.02 & 2.95\% & 0.08s & 20.47 & 4.26\% & 0.09s & 38.91 & 4.72\% & \textbf{0.21s} \\ 
\rowcolor{gray!15} DROVER ($T_s{=}25$) & 10.53 & 2.03\% & 0.14s & 15.94 & 2.47\% & 0.21s & 20.42    & 4.00\%     & 0.22s    & \textbf{38.63} & \textbf{3.98\%} & 0.36s \\ 
\bottomrule
\end{tabular}%
}
\end{table*}
Table~\ref{tab:cvrp-standard} reports standard CVRP at $N=50$, $N=100$, $N=200$, and $N=500$ against the HGS reference~\citep{vidalHybridGeneticSearch2022}. We add Sym-NCO~\citep{kimSymNCOLeveragingSymmetricity2022a} and NExCO~\citep{wang2026nexco} to the diffusion baselines of the main results. On solution quality, DROVER falls between COExpander~\citep{maCOExpanderAdaptiveSolution2025} and the two stronger baselines at the three smaller sizes, with one exception noted below, and at $T_s=25$ is ahead of every learning-based baseline at $N=500$. From $T_s=7$ upward its gap is below COExpander's at every size, at $T_s=25$ by 2.03\% vs. 3.85\% at $N=50$ and 3.98\% vs. 5.34\% at $N=500$; the exception is $T_s=5$ at $N=200$, where COExpander's 4.58\% is below DROVER's 4.83\%. NExCO and Sym-NCO remain ahead at the three smaller sizes: at $N=50$ their gaps are 0.85\% and 1.95\% vs. DROVER's 2.03\% at $T_s=25$, and the ordering is unchanged at $N=100$ and $N=200$.
 
\begin{table*}[!t]
\centering
\caption{Results on synthetic MIS problem instances. $^{*}$ marks the reference solution. Gray rows are ours. \textbf{Bold} marks the best learning-based value per column.}
\label{tab:mis-standard}
\setlength{\tabcolsep}{10pt}
\small{
\begin{tabular}{l ccc ccc}
\toprule
& \multicolumn{3}{c}{RB-[200--300]} & \multicolumn{3}{c}{RB-[800--1200]} \\
\cmidrule(lr){2-4} \cmidrule(lr){5-7}
Algorithm & Size$\uparrow$ & Gap$\downarrow$ & Time & Size$\uparrow$ & Gap$\downarrow$ & Time \\
\midrule
\multicolumn{7}{@{}l}{\emph{Mathematical Solvers or Heuristics}} \\
\midrule
KaMIS & 20.10$^{*}$ & -- & 45.81s & 43.00$^{*}$ & -- & 56.97s \\
\midrule
\multicolumn{7}{@{}l}{\emph{Learning-based Solvers with Greedy Decoding}} \\
\midrule
DIFUSCO ($T_s{=}100$)              & 18.52 & 7.81\% & 1.9s  & --    & --     & --    \\
T2T ($T_s{=}50, T_g{=}30$)         & 18.98 & 5.49\% & 2.52s & --    & --     & --    \\
Fast T2T ($T_s{=}5, T_g{=}5$)      & 19.58 & 2.54\% & 0.39s & 39.34 & 8.51\% & 2.76s \\
COExpander ($D_s{=}20, T_s{=}1$)   & 19.60 & 2.39\% & 0.20s & 41.09 & 4.36\% & 2.05s \\
NExCO ($D_s{=}7$)                  & \textbf{19.76} & \textbf{1.66\%} & 0.14s & \textbf{41.25} & \textbf{4.07\%} & 1.00s \\
\rowcolor{gray!15} DROVER ($T_s{=}5$)  & 19.10 & 4.73\% & \textbf{0.02s} & 36.05 & 14.34\% & \textbf{0.08s} \\
\rowcolor{gray!15} DROVER ($T_s{=}7$)  & 19.13 & 4.59\% & \textbf{0.02s} & 36.18 & 13.99\% & 0.10s \\
\rowcolor{gray!15} DROVER ($T_s{=}25$) & 19.12 & 4.66\% & 0.08s          & 36.15 & 14.07\% & 0.34s \\
\bottomrule
\end{tabular}
}
\end{table*}
At $N=500$, for which NExCO reports no result, DROVER at $T_s=25$ has the lowest gap and the shortest routes of any learning-based solver, 3.98\% and 38.63 vs. 4.17\% and 38.70 for Sym-NCO and 5.34\% and 39.12 for COExpander; at $T_s=5$ and $T_s=7$ it still beats COExpander, 5.07\% and 4.72\% vs. 5.34\%, but trails Sym-NCO. It is the fastest solver there at every $T_s$ we report, 0.21s at $T_s=5$ and 0.36s at $T_s=25$ vs. 0.61s for COExpander and 0.88s for Sym-NCO, and the same holds at $N=200$ at $T_s=5$, 0.07s vs. 0.20s and 0.36s. At $N=500$ DROVER is therefore ahead of the remaining learning-based baselines on runtime at every $T_s$ and on gap and length at $T_s=25$, whereas at the three smaller sizes NExCO stays ahead of it by 1.1--1.6 gap points at $T_s=25$.
\subsubsection{Standard MIS}
%
%
%

Standard MIS is where DROVER is weakest. Table~\ref{tab:mis-standard} reports it against KaMIS~\citep{lammFindingNearoptimalIndependent2017} as the reference; we add the diffusion solvers T2T~\citep{liT2TDistributionLearning2023} and NExCO~\citep{wang2026nexco} to the diffusion baselines of the main results. On RB-[200--300] DROVER returns independent sets of 19.10--19.13 nodes at a gap of 4.59--4.73\%, improving only on DIFUSCO~\citep{sunDIFUSCOGraphbasedDiffusion2023a} (7.81\%) and T2T (5.49\%) and trailing Fast-T2T~\citep{liFastT2TOptimization2024} (2.54\%), COExpander~\citep{maCOExpanderAdaptiveSolution2025} (2.39\%) and NExCO (1.66\%). On RB-[800--1200] it is behind every baseline, at 36.05--36.18 nodes and a gap of 13.99--14.34\% vs. 4.07\% for NExCO and 8.51\% for Fast-T2T. The deficit therefore grows with graph size rather than staying flat, and two details of the setup qualify the comparison: DROVER is evaluated on 128 instances where the baseline values are reported over 500, so the two columns are not measured on the same test set, and its gap is computed against a weaker local KaMIS reference than the one in the table header, so on RB-[800--1200] it reads better than a matched comparison would.
 
\begin{table*}[!t]
\centering
\caption{Results on PCond-TSP for real-world TSPLIB instances~\citep{journals/informs/Reinelt91} ($50 \leq N \leq 200$), ordered by number of nodes $N$. We report the penalized gap (Gap) and the success rate (SR), averaged over conditions.}
\label{tab:tsplib}
{\small
\setlength{\tabcolsep}{1mm}
\begin{tabular}{lccccccccc}
\toprule
\multicolumn{2}{c}{TSPLIB} & \multicolumn{2}{c}{DIFUSCO ($T_s=50$)} & \multicolumn{2}{c}{Fast-T2T ($T_s=5$, $T_g=5$)} & \multicolumn{2}{c}{COExpander ($D_s=3$, $T_s=5$)} & \multicolumn{2}{c}{DROVER ($T_s=25$)} \\
\cmidrule(lr){3-4} \cmidrule(lr){5-6} \cmidrule(lr){7-8} \cmidrule(lr){9-10}
Instance & $N$ & Gap$\downarrow$ & SR$\uparrow$ & Gap$\downarrow$ & SR$\uparrow$ & Gap$\downarrow$ & SR$\uparrow$ & Gap$\downarrow$ & SR$\uparrow$ \\
\midrule
eil51 & 51 & 69.22\% & 0.33 & 65.97\% & 0.34 & 67.24\% & 0.33 & \textbf{4.76\%} & \textbf{0.96} \\
berlin52 & 52 & 66.19\% & 0.34 & 66.18\% & 0.34 & 67.43\% & 0.33 & \textbf{2.92\%} & \textbf{0.97} \\
st70 & 70 & 68.92\% & 0.31 & 68.69\% & 0.31 & 68.69\% & 0.31 & \textbf{2.48\%} & \textbf{0.99} \\
eil76 & 76 & 69.21\% & 0.33 & 67.51\% & 0.33 & 68.35\% & 0.33 & \textbf{2.18\%} & \textbf{0.99} \\
pr76 & 76 & 69.09\% & 0.33 & 67.15\% & 0.34 & 67.16\% & 0.34 & \textbf{5.83\%} & \textbf{0.95} \\
gr96 & 96 & 70.20\% & 0.31 & 69.86\% & 0.31 & 70.56\% & 0.31 & \textbf{2.50\%} & \textbf{0.99} \\
rat99 & 99 & 69.13\% & 0.31 & 68.81\% & 0.31 & 69.68\% & 0.33 & \textbf{4.56\%} & \textbf{0.96} \\
kroA100 & 100 & 69.73\% & 0.31 & 69.21\% & 0.31 & 69.03\% & 0.31 & \textbf{1.90\%} & \textbf{0.99} \\
kroB100 & 100 & 71.07\% & 0.33 & 67.69\% & 0.34 & 69.76\% & 0.34 & \textbf{3.12\%} & \textbf{0.97} \\
kroC100 & 100 & 68.95\% & 0.31 & 68.71\% & 0.31 & 68.71\% & 0.31 & \textbf{1.41\%} & \textbf{1.00} \\
kroD100 & 100 & 72.13\% & 0.30 & 70.17\% & 0.30 & 72.35\% & 0.30 & \textbf{2.94\%} & \textbf{0.99} \\
kroE100 & 100 & 74.55\% & 0.28 & 72.87\% & 0.28 & 72.80\% & 0.28 & \textbf{2.16\%} & \textbf{0.99} \\
rd100 & 100 & 67.49\% & 0.34 & 66.22\% & 0.34 & 66.22\% & 0.34 & \textbf{3.27\%} & \textbf{0.97} \\
eil101 & 101 & 69.29\% & 0.33 & 67.56\% & 0.33 & 67.50\% & 0.33 & \textbf{2.99\%} & \textbf{0.97} \\
lin105 & 105 & 65.54\% & 0.36 & 63.74\% & 0.36 & 63.72\% & 0.36 & \textbf{3.26\%} & \textbf{0.97} \\
pr107 & 107 & 71.09\% & 0.31 & 69.29\% & 0.31 & 71.72\% & 0.31 & \textbf{9.36\%} & \textbf{0.96} \\
pr124 & 124 & 72.18\% & 0.30 & 70.59\% & 0.30 & 70.83\% & 0.30 & \textbf{4.89\%} & \textbf{0.97} \\
bier127 & 127 & 69.69\% & 0.33 & 69.15\% & 0.33 & 69.83\% & 0.33 & \textbf{6.20\%} & \textbf{0.96} \\
ch130 & 130 & 71.04\% & 0.31 & 69.10\% & 0.31 & 69.60\% & 0.31 & \textbf{3.45\%} & \textbf{0.97} \\
pr136 & 136 & 70.17\% & 0.31 & 69.82\% & 0.31 & 70.38\% & 0.31 & \textbf{4.94\%} & \textbf{0.97} \\
gr137 & 137 & 73.91\% & 0.30 & 70.68\% & 0.30 & 70.93\% & 0.30 & \textbf{10.06\%} & \textbf{0.96} \\
pr144 & 144 & 73.39\% & 0.31 & 72.15\% & 0.31 & 74.19\% & 0.31 & \textbf{6.02\%} & \textbf{0.97} \\
ch150 & 150 & 71.92\% & 0.30 & 71.55\% & 0.29 & 71.57\% & 0.29 & \textbf{4.08\%} & \textbf{0.97} \\
kroA150 & 150 & 70.64\% & 0.31 & 70.01\% & 0.31 & 70.99\% & 0.31 & \textbf{6.06\%} & \textbf{0.96} \\
kroB150 & 150 & 67.61\% & 0.36 & 65.34\% & 0.35 & 64.77\% & 0.36 & \textbf{1.75\%} & \textbf{1.00} \\
pr152 & 152 & 69.60\% & 0.34 & 67.91\% & 0.34 & 68.89\% & 0.34 & \textbf{9.68\%} & \textbf{0.96} \\
u159 & 159 & 68.54\% & 0.33 & 67.49\% & 0.33 & 67.52\% & 0.33 & \textbf{4.58\%} & \textbf{0.97} \\
rat195 & 195 & 72.63\% & 0.31 & 71.47\% & 0.31 & 71.76\% & 0.31 & \textbf{11.87\%} & \textbf{0.99} \\
d198 & 198 & 70.03\% & 0.36 & 67.92\% & 0.36 & 69.54\% & 0.36 & \textbf{24.05\%} & \textbf{0.94} \\
kroA200 & 200 & 71.93\% & 0.33 & 68.17\% & 0.33 & 68.94\% & 0.33 & \textbf{12.91\%} & \textbf{0.97} \\
kroB200 & 200 & 73.18\% & 0.31 & 69.62\% & 0.31 & 69.97\% & 0.31 & \textbf{7.87\%} & \textbf{0.99} \\
\bottomrule
\end{tabular}
}
\end{table*}
DROVER is nevertheless the fastest method in the table at both graph sizes and at every $T_s$: 0.02s and 0.08s at $T_s=5$ vs. 0.14s and 1.00s for NExCO, the fastest baseline, a speed-up of $7\times$ and $12.5\times$, and still 0.08s and 0.34s at $T_s=25$. Preference adherence, the property the model is trained for, is likewise intact: the same weights satisfy 0.96 and 0.92 of MIS preferences vs. 0.47 and 0.51 for COExpander (Table~\ref{tab:mis-conditional}). What this table isolates is the quality of the reference branch on MIS, not the guidance mechanism. Two differences plausibly account for it: for TSP and CVRP (Tables~\ref{tab:tsp-standard} and~\ref{tab:cvrp-standard}) we feed the network essentially the same instance features as the diffusion baselines, whereas MIS uses degree, random-walk positional and random features of our own (App.~\ref{app:decoder}), adopted because randomly initialized node features trained poorly in our setup.
\subsection{Results on Benchmark Sets}

\begin{figure*}[!t]
    \centering
    \includegraphics[width=\linewidth]{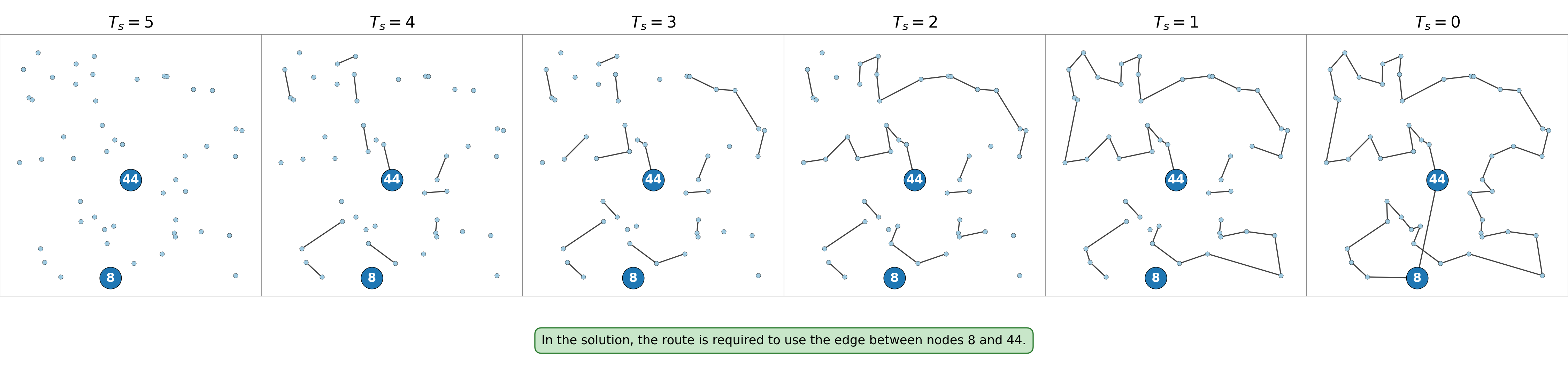}
    \caption{\textbf{TSP Enforced Edge}: The command is listed in green below the plot.}
    \label{fig:tsp_edge_noising}
\end{figure*}
\begin{figure*}[!t]
    \centering
    \includegraphics[width=\linewidth]{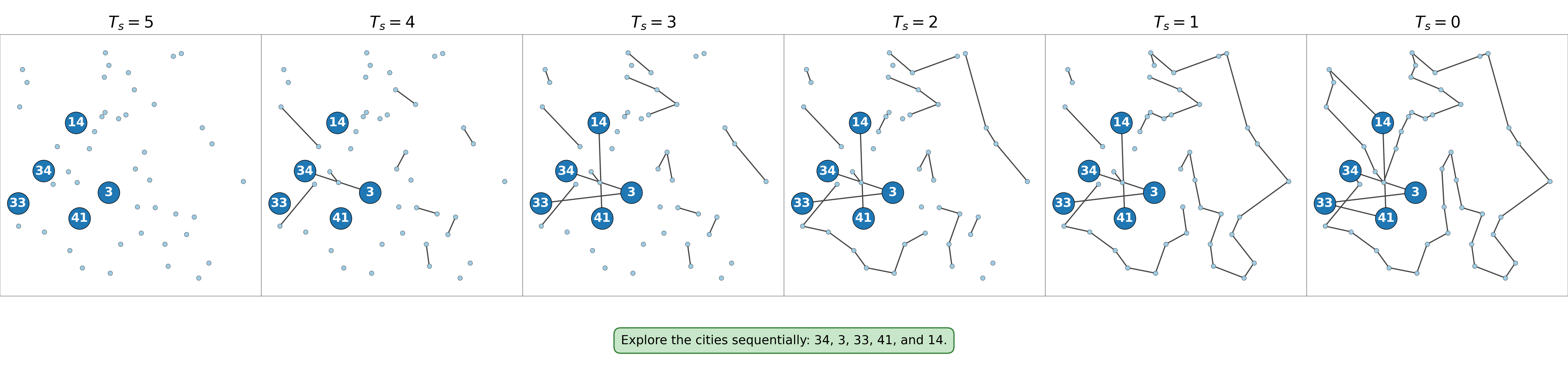}
    \caption{\textbf{TSP Subtour}: The command is listed in green below the plot.}
    \label{fig:tsp_subtour_noising}
\end{figure*}
\begin{figure*}[!t]
    \centering
    \includegraphics[width=\linewidth]{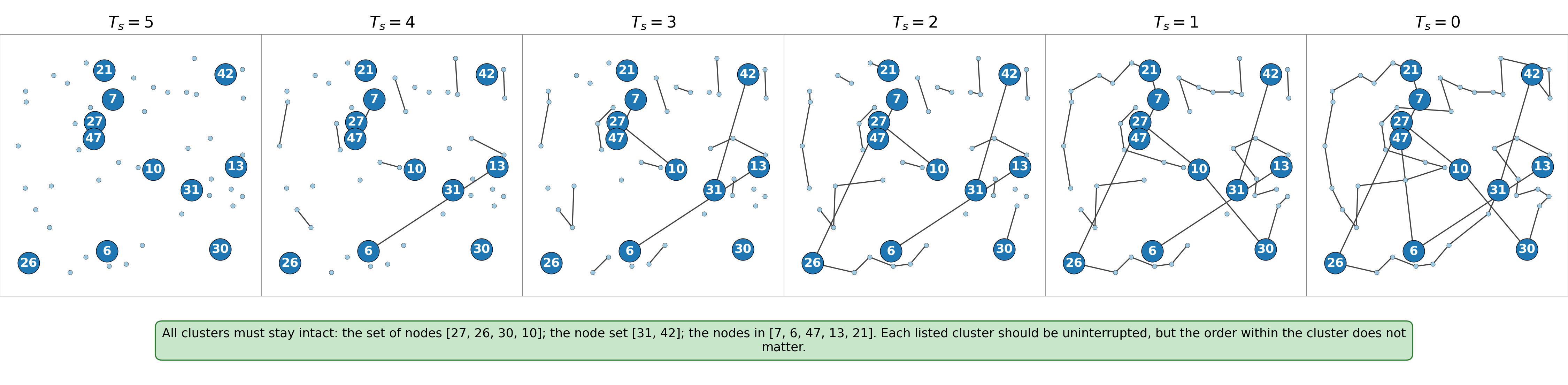}
    \caption{\textbf{TSP Multi-Cluster}: The command is listed in green below the plot.}
    \label{fig:tsp_multi_cluster_noising}
\end{figure*}
Tables~\ref{tab:tsplib}, \ref{tab:tsplib-large}, and~\ref{tab:cvrplib} evaluate DROVER on established TSP and CVRP benchmarks. We construct conditional examples using LKH for TSP and OR-Tools with a 180-second time limit for CVRP. For each instance, we generate eight reference solutions per condition type to evaluate performance across diverse preferences. For both TSPLIB and CVRPLIB, we use the model and baselines trained on $N=100$ for all instances with $N\leq 200$, and on $N=500$ for the remaining instances.

\begin{table*}[!t]
\centering
\caption{Results on PCond-TSP for real-world TSPLIB instances~\citep{journals/informs/Reinelt91} ($200 < N \leq 1000$), ordered by number of nodes $N$. We report the penalized gap (Gap) and the success rate (SR), averaged over conditions. The final row reports the average over all 58 instances in Tables~\ref{tab:tsplib} and~\ref{tab:tsplib-large}.}
\label{tab:tsplib-large}
{\small
\setlength{\tabcolsep}{1mm}
\renewcommand{\arraystretch}{0.8}
\begin{tabular}{lccccccccc}
\toprule
\multicolumn{2}{c}{TSPLIB} & \multicolumn{2}{c}{DIFUSCO ($T_s=50$)} & \multicolumn{2}{c}{Fast-T2T ($T_s=5$, $T_g=5$)} & \multicolumn{2}{c}{COExpander ($D_s=3$, $T_s=5$)} & \multicolumn{2}{c}{DROVER ($T_s=25$)} \\
\cmidrule(lr){3-4} \cmidrule(lr){5-6} \cmidrule(lr){7-8} \cmidrule(lr){9-10}
Instance & $N$ & Gap$\downarrow$ & SR$\uparrow$ & Gap$\downarrow$ & SR$\uparrow$ & Gap$\downarrow$ & SR$\uparrow$ & Gap$\downarrow$ & SR$\uparrow$ \\
\midrule
gr202 & 202 & 73.15\% & 0.31 & 72.65\% & 0.31 & 73.30\% & 0.31 & \textbf{30.33\%} & \textbf{0.78} \\
ts225 & 225 & 69.61\% & 0.34 & 69.14\% & 0.34 & 70.29\% & 0.34 & \textbf{10.87\%} & \textbf{0.99} \\
tsp225 & 225 & 70.17\% & 0.34 & 67.29\% & 0.34 & 68.25\% & 0.34 & \textbf{23.03\%} & \textbf{0.95} \\
pr226 & 226 & 71.09\% & 0.33 & 68.89\% & 0.33 & 68.47\% & 0.34 & \textbf{20.14\%} & \textbf{0.93} \\
gr229 & 229 & 73.56\% & 0.31 & 71.37\% & 0.31 & 71.78\% & 0.31 & \textbf{24.70\%} & \textbf{0.89} \\
gil262 & 262 & 69.59\% & 0.33 & 68.20\% & 0.33 & 68.20\% & 0.33 & \textbf{18.60\%} & \textbf{0.94} \\
pr264 & 264 & 70.16\% & 0.33 & 67.61\% & 0.33 & 69.22\% & 0.33 & \textbf{34.25\%} & \textbf{0.90} \\
a280 & 280 & 72.84\% & 0.33 & 69.15\% & 0.33 & 69.30\% & 0.33 & \textbf{23.42\%} & \textbf{0.93} \\
pr299 & 299 & 73.73\% & 0.33 & 69.65\% & 0.33 & 70.56\% & 0.33 & \textbf{25.09\%} & \textbf{0.94} \\
lin318 & 318 & 72.75\% & 0.33 & 69.30\% & 0.33 & 69.75\% & 0.33 & \textbf{10.58\%} & \textbf{1.00} \\
linhp318 & 318 & 72.41\% & 0.33 & 69.65\% & 0.33 & 70.08\% & 0.33 & \textbf{12.07\%} & \textbf{0.97} \\
rd400 & 400 & 71.86\% & 0.31 & 70.44\% & 0.31 & 69.74\% & 0.31 & \textbf{6.90\%} & \textbf{0.97} \\
fl417 & 417 & 80.71\% & 0.30 & 77.02\% & 0.30 & 84.24\% & 0.30 & \textbf{60.20\%} & \textbf{0.71} \\
gr431 & 431 & 75.16\% & 0.33 & 71.44\% & 0.33 & 73.90\% & 0.33 & \textbf{50.62\%} & \textbf{0.69} \\
pr439 & 439 & 73.09\% & 0.31 & 71.34\% & 0.31 & 73.30\% & 0.31 & \textbf{40.25\%} & \textbf{0.72} \\
pcb442 & 442 & 73.15\% & 0.31 & 69.17\% & 0.33 & 69.35\% & 0.33 & \textbf{7.03\%} & \textbf{0.99} \\
d493 & 493 & 73.46\% & 0.31 & 71.76\% & 0.31 & 73.72\% & 0.31 & \textbf{39.95\%} & \textbf{0.71} \\
att532 & 532 & 73.10\% & 0.33 & 70.76\% & 0.33 & 71.08\% & 0.33 & \textbf{51.77\%} & \textbf{0.64} \\
ali535 & 535 & 75.64\% & 0.34 & 73.42\% & 0.33 & 75.57\% & 0.33 & \textbf{58.55\%} & \textbf{0.62} \\
u574 & 574 & 74.05\% & 0.30 & 72.31\% & 0.30 & 73.03\% & 0.30 & \textbf{7.97\%} & \textbf{0.97} \\
rat575 & 575 & 72.54\% & 0.31 & 71.20\% & 0.31 & 72.40\% & 0.31 & \textbf{5.41\%} & \textbf{1.00} \\
p654 & 654 & 82.36\% & 0.33 & 78.99\% & 0.33 & 87.46\% & 0.33 & \textbf{65.42\%} & \textbf{0.64} \\
d657 & 657 & 73.87\% & 0.31 & 71.75\% & 0.31 & 72.06\% & 0.31 & \textbf{12.28\%} & \textbf{0.94} \\
gr666 & 666 & 75.91\% & 0.31 & 73.48\% & 0.31 & 75.81\% & 0.30 & \textbf{52.86\%} & \textbf{0.64} \\
u724 & 724 & 72.91\% & 0.33 & 70.37\% & 0.33 & 71.15\% & 0.33 & \textbf{6.28\%} & \textbf{1.00} \\
rat783 & 783 & 72.25\% & 0.33 & 69.67\% & 0.33 & 70.91\% & 0.33 & \textbf{6.76\%} & \textbf{1.00} \\
dsj1000 & 1000 & 77.13\% & 0.31 & 75.10\% & 0.31 & 76.09\% & 0.31 & \textbf{21.56\%} & \textbf{0.96} \\
\midrule
\multicolumn{2}{c}{Avg.} & 71.80\% & 0.32 & 69.86\% & 0.32 & 70.86\% & 0.32 & \textbf{15.53\%} & \textbf{0.92} \\
\bottomrule
\end{tabular}
}
\end{table*}
On TSPLIB (Tables~\ref{tab:tsplib} and~\ref{tab:tsplib-large}), DROVER achieves an average success rate of 0.92 and a penalized gap of 15.53\%, compared with 0.32 and gaps of 69.86--71.80\% for the baselines. DROVER achieves near-perfect success rates of 0.95--1.00 on most instances and outperforms all evaluated baselines on both metrics for every instance. Although aggregate performance is below that on PCond-TSP, lower success rates occur on a subset of instances, including \texttt{gr666} and \texttt{att532}. These results demonstrate that DROVER's ability to satisfy language preferences extends to established TSP benchmarks.

\begin{table*}[!t]
\centering
\caption{Results on PCond-CVRP for real-world CVRPLIB instances (Set-X)~\citep{uchoaNewBenchmarkInstances2017} ($N \leq 500$), ordered by number of customers $N$. We report the penalized gap (Gap) and the success rate (SR), averaged over conditions.}
\label{tab:cvrplib}
{\small
\setlength{\tabcolsep}{1mm}
\begin{tabular}{@{}lccccc@{\qquad}lccccc@{}}
\toprule
\multicolumn{2}{c}{Set-X} & \multicolumn{2}{c}{\makecell{COExpander\\$D_s=5$, $T_s=1$}} & \multicolumn{2}{c}{\makecell{DROVER\\$T_s=25$}} & \multicolumn{2}{c}{Set-X} & \multicolumn{2}{c}{\makecell{COExpander\\$D_s=5$, $T_s=1$}} & \multicolumn{2}{c}{\makecell{DROVER\\$T_s=25$}} \\
\cmidrule(lr){3-4} \cmidrule(lr){5-6} \cmidrule(lr){9-10} \cmidrule(lr){11-12}
Instance & $N$ & Gap$\downarrow$ & SR$\uparrow$ & Gap$\downarrow$ & SR$\uparrow$ & Instance & $N$ & Gap$\downarrow$ & SR$\uparrow$ & Gap$\downarrow$ & SR$\uparrow$ \\
\midrule
X-n101-k25 & 100 & 67.07\% & 0.41 & \textbf{30.61\%} & \textbf{0.82} & X-n261-k13 & 260 & 67.72\% & 0.33 & \textbf{35.93\%} & \textbf{0.85} \\
X-n106-k14 & 105 & 54.31\% & 0.46 & \textbf{35.05\%} & \textbf{0.85} & X-n266-k58 & 265 & 57.58\% & 0.43 & \textbf{33.92\%} & \textbf{0.80} \\
X-n110-k13 & 109 & 58.29\% & 0.41 & \textbf{30.65\%} & \textbf{0.82} & X-n270-k35 & 269 & 66.00\% & 0.36 & \textbf{38.52\%} & \textbf{0.76} \\
X-n115-k10 & 114 & 71.81\% & 0.32 & \textbf{33.77\%} & \textbf{0.86} & X-n275-k28 & 274 & 55.69\% & 0.44 & \textbf{34.88\%} & \textbf{0.80} \\
X-n120-k6 & 119 & 73.68\% & 0.27 & \textbf{54.45\%} & \textbf{0.72} & X-n280-k17 & 279 & 83.14\% & 0.22 & \textbf{44.25\%} & \textbf{0.79} \\
X-n125-k30 & 124 & 72.12\% & 0.33 & \textbf{27.53\%} & \textbf{0.86} & X-n284-k15 & 283 & 54.72\% & 0.44 & \textbf{38.21\%} & \textbf{0.81} \\
X-n129-k18 & 128 & 58.22\% & 0.41 & \textbf{37.17\%} & \textbf{0.76} & X-n289-k60 & 288 & 68.54\% & 0.36 & \textbf{34.09\%} & \textbf{0.78} \\
X-n134-k13 & 133 & 65.40\% & 0.35 & \textbf{28.85\%} & \textbf{0.82} & X-n294-k50 & 293 & 63.88\% & 0.39 & \textbf{33.56\%} & \textbf{0.78} \\
X-n139-k10 & 138 & 69.38\% & 0.30 & \textbf{27.93\%} & \textbf{0.83} & X-n298-k31 & 297 & 71.73\% & 0.26 & \textbf{29.63\%} & \textbf{0.81} \\
X-n143-k7 & 142 & 69.75\% & 0.31 & \textbf{42.27\%} & \textbf{0.85} & X-n303-k21 & 302 & 63.34\% & 0.34 & \textbf{38.02\%} & \textbf{0.78} \\
X-n148-k46 & 147 & 62.15\% & 0.44 & \textbf{28.88\%} & \textbf{0.83} & X-n308-k13 & 307 & 71.20\% & 0.29 & \textbf{48.34\%} & \textbf{0.76} \\
X-n153-k22 & 152 & 74.18\% & 0.32 & \textbf{37.86\%} & \textbf{0.79} & X-n313-k71 & 312 & 66.82\% & 0.38 & \textbf{29.34\%} & \textbf{0.79} \\
X-n157-k13 & 156 & 66.70\% & 0.34 & \textbf{39.60\%} & \textbf{0.80} & X-n317-k53 & 316 & 71.91\% & 0.39 & \textbf{38.15\%} & \textbf{0.73} \\
X-n162-k11 & 161 & 69.51\% & 0.31 & \textbf{30.97\%} & \textbf{0.81} & X-n322-k28 & 321 & 60.54\% & 0.38 & \textbf{34.98\%} & \textbf{0.79} \\
X-n167-k10 & 166 & 65.65\% & 0.33 & \textbf{29.20\%} & \textbf{0.85} & X-n327-k20 & 326 & 66.89\% & 0.32 & \textbf{37.01\%} & \textbf{0.82} \\
X-n172-k51 & 171 & 64.30\% & 0.38 & \textbf{28.38\%} & \textbf{0.78} & X-n331-k15 & 330 & 68.59\% & 0.31 & \textbf{48.66\%} & \textbf{0.78} \\
X-n176-k26 & 175 & 70.86\% & 0.35 & \textbf{36.49\%} & \textbf{0.81} & X-n336-k84 & 335 & 70.27\% & 0.36 & \textbf{28.83\%} & \textbf{0.81} \\
X-n181-k23 & 180 & 53.58\% & 0.46 & \textbf{34.80\%} & \textbf{0.77} & X-n344-k43 & 343 & 66.90\% & 0.32 & \textbf{34.25\%} & \textbf{0.79} \\
X-n186-k15 & 185 & 61.72\% & 0.39 & \textbf{37.24\%} & \textbf{0.82} & X-n351-k40 & 350 & 68.98\% & 0.31 & \textbf{34.82\%} & \textbf{0.76} \\
X-n190-k8 & 189 & 64.80\% & 0.34 & \textbf{61.04\%} & \textbf{0.73} & X-n359-k29 & 358 & 65.45\% & 0.34 & \textbf{35.89\%} & \textbf{0.81} \\
X-n195-k51 & 194 & 62.25\% & 0.43 & \textbf{29.75\%} & \textbf{0.75} & X-n367-k17 & 366 & 73.56\% & 0.27 & \textbf{45.02\%} & \textbf{0.77} \\
X-n200-k36 & 199 & 67.51\% & 0.34 & \textbf{33.15\%} & \textbf{0.82} & X-n376-k94 & 375 & 59.92\% & 0.40 & \textbf{25.10\%} & \textbf{0.83} \\
X-n204-k19 & 203 & 70.24\% & 0.29 & \textbf{39.76\%} & \textbf{0.74} & X-n384-k52 & 383 & 66.59\% & 0.36 & \textbf{34.11\%} & \textbf{0.82} \\
X-n209-k16 & 208 & 66.02\% & 0.33 & \textbf{38.22\%} & \textbf{0.86} & X-n393-k38 & 392 & 63.03\% & 0.36 & \textbf{40.08\%} & \textbf{0.74} \\
X-n214-k11 & 213 & 71.37\% & 0.26 & \textbf{29.31\%} & \textbf{0.82} & X-n401-k29 & 400 & 74.88\% & 0.25 & \textbf{46.03\%} & \textbf{0.68} \\
X-n219-k73 & 218 & 77.37\% & 0.44 & \textbf{24.39\%} & \textbf{0.82} & X-n411-k19 & 410 & 69.02\% & 0.31 & \textbf{42.99\%} & \textbf{0.76} \\
X-n223-k34 & 222 & 62.64\% & 0.37 & \textbf{36.69\%} & \textbf{0.77} & X-n420-k130 & 419 & 65.90\% & 0.43 & \textbf{33.58\%} & \textbf{0.76} \\
X-n228-k23 & 227 & 79.48\% & 0.26 & \textbf{37.07\%} & \textbf{0.79} & X-n429-k61 & 428 & 65.52\% & 0.37 & \textbf{33.88\%} & \textbf{0.79} \\
X-n233-k16 & 232 & 74.28\% & 0.26 & \textbf{32.23\%} & \textbf{0.82} & X-n439-k37 & 438 & 71.69\% & 0.30 & \textbf{34.98\%} & \textbf{0.79} \\
X-n237-k14 & 236 & 65.69\% & 0.33 & \textbf{34.14\%} & \textbf{0.83} & X-n449-k29 & 448 & 71.47\% & 0.29 & \textbf{39.33\%} & \textbf{0.76} \\
X-n242-k48 & 241 & 57.32\% & 0.43 & \textbf{36.33\%} & \textbf{0.76} & X-n459-k26 & 458 & 68.13\% & 0.29 & \textbf{30.13\%} & \textbf{0.82} \\
X-n247-k50 & 246 & 71.53\% & 0.34 & \textbf{36.31\%} & \textbf{0.77} & X-n469-k138 & 468 & 64.04\% & 0.42 & \textbf{34.01\%} & \textbf{0.78} \\
X-n251-k28 & 250 & 59.29\% & 0.40 & \textbf{40.38\%} & \textbf{0.76} & X-n480-k70 & 479 & 57.81\% & 0.42 & \textbf{33.63\%} & \textbf{0.81} \\
X-n256-k16 & 255 & 69.76\% & 0.31 & \textbf{34.40\%} & \textbf{0.81} & X-n491-k59 & 490 & 62.79\% & 0.38 & \textbf{30.38\%} & \textbf{0.82} \\
\cmidrule(lr){7-12}
&&&&& & \multicolumn{2}{c}{Avg.} & 66.65\% & 0.35 & \textbf{35.73\%} & \textbf{0.79} \\
\bottomrule
\end{tabular}
}
\end{table*}
On CVRPLIB Set-X~\citep{uchoaNewBenchmarkInstances2017} (Table~\ref{tab:cvrplib}), DROVER achieves an average success rate of 0.79 and a penalized gap of 35.73\%, compared with 0.35 and 66.65\% for COExpander. Its success rate closely matches the 0.80 obtained on PCond-CVRP at $N=500$ (Table~\ref{tab:cvrp-conditional}), although the penalized gap is higher. Across both benchmark sets, DROVER retains a substantial advantage in preference satisfaction and penalized gap, supporting its applicability to routing problems with language-specified preferences beyond the generated evaluation instances.

\begin{figure*}[!t]
    \centering
    \includegraphics[width=\linewidth]{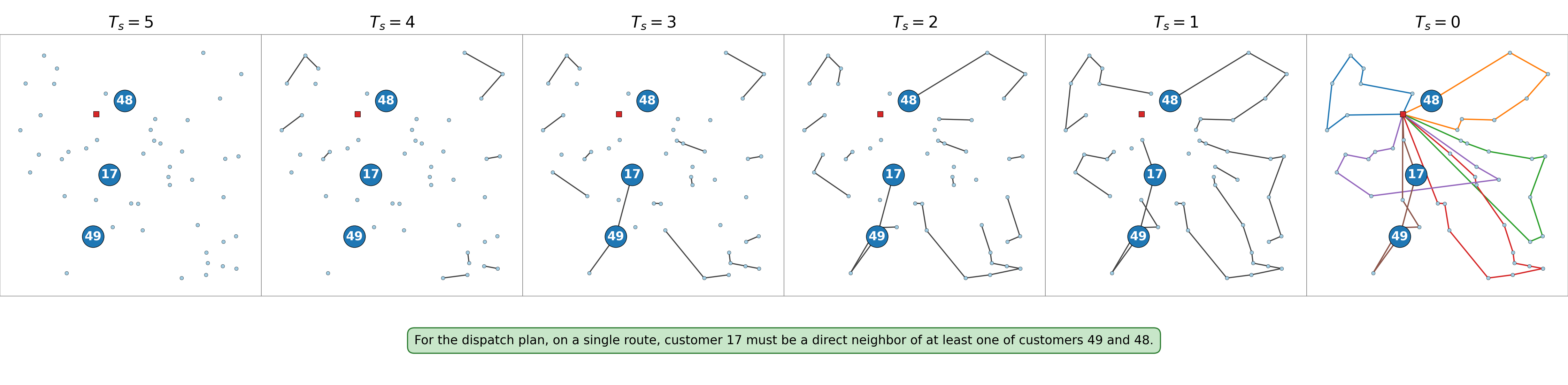}
    \caption{\textbf{CVRP Or}: The command is listed in green below the plot. The depot is the red square.}
    \label{fig:cvrp_or}
\end{figure*}

\begin{figure*}[!t]
    \centering
    \includegraphics[width=\linewidth]{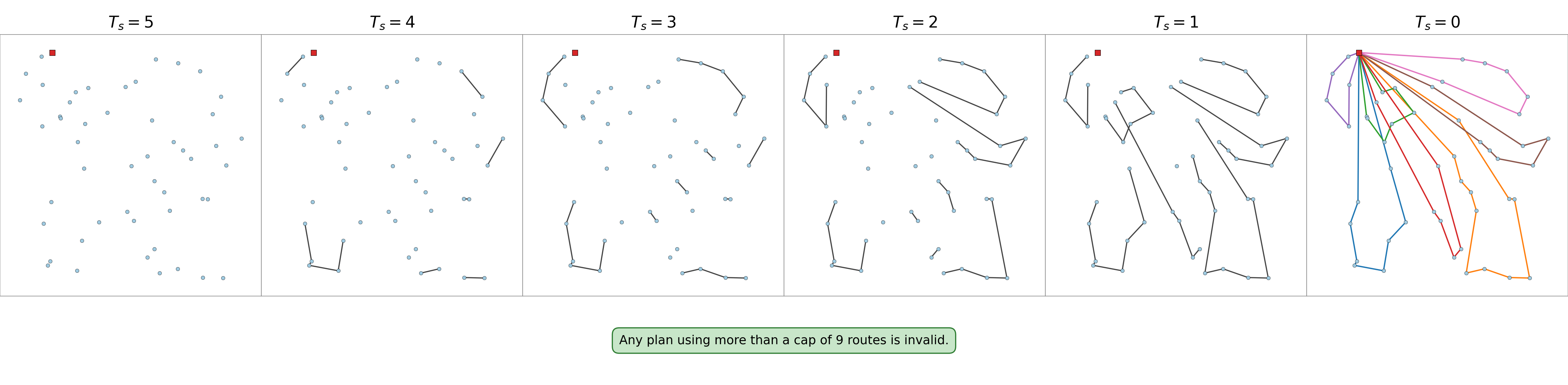}
    \caption{\textbf{CVRP Maximal Routes}: The command is listed in green below the plot. The depot is the red square.}
    \label{fig:cvrp_maximal_routes_noising}
\end{figure*}

\begin{figure*}[!t]
    \centering
    \includegraphics[width=\linewidth]{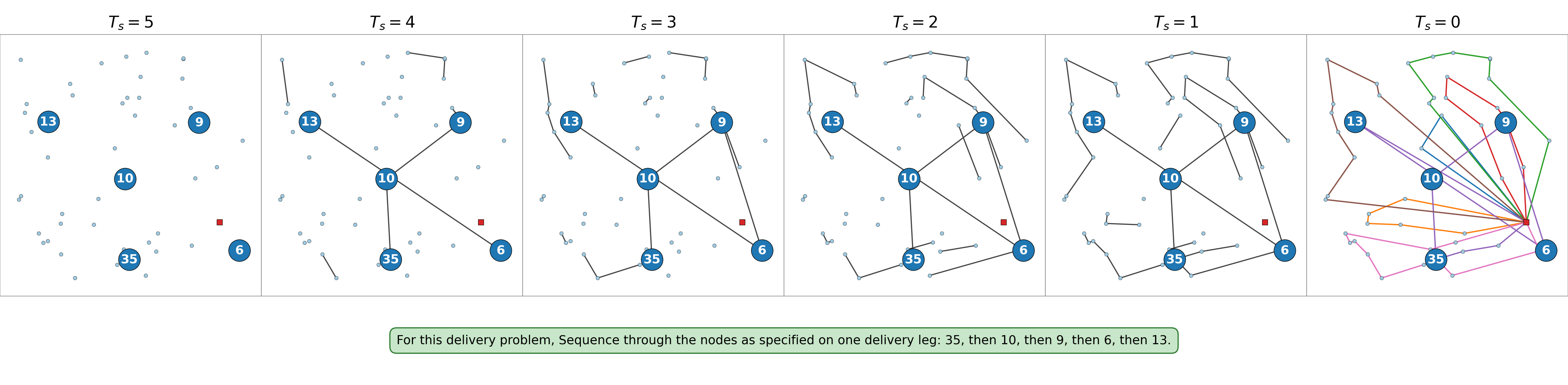}
    \caption{\textbf{CVRP Same Route}: The command is listed in green below the plot. The depot is the red square.}
    \label{fig:cvrp_same_route}
\end{figure*}

\section{Visualization of the Generation}

Figs.~\ref{fig:tsp_edge_noising}, \ref{fig:tsp_subtour_noising}, and \ref{fig:tsp_multi_cluster_noising} each trace a TSP instance through denoising with $T_s=5$, under an \emph{Enforced Edges}, a \emph{Subtour}, and a \emph{Multi-Cluster} preference, respectively, with the preference printed below each plot. The panels run from the partial solution at $T_s=5$ to the completed tour at $T_s=0$. Several edges are committed per step and none is withdrawn later: under the masked forward process of Eq.~\ref{eq:noising_nex} each $\mathbf{x}_t$ is a sub-solution of $\mathbf{x}_0$, so denoising only extends the partial solution. The nodes named in the preference are highlighted, so the sequence shows at which step the preferred structure enters the solution.

\par\vbox{\hsize=\columnwidth
Figs.~\ref{fig:cvrp_or}, \ref{fig:cvrp_maximal_routes_noising}, and \ref{fig:cvrp_same_route} do the same for CVRP, under an \emph{Or}, a \emph{Maximal Routes}, and a \emph{Same Route} preference. In the final panel the edges are colored by route, one color per route, so the route structure that the preference constrains is visible directly.
\par\kern0pt}

\end{document}